%% file: main.tex
\ifx\XeTeXrevision\undefined\pdfoutput=1\fi
\documentclass[10pt]{article}
\usepackage[T1]{fontenc}
\usepackage{lmodern}
\usepackage{amsmath,amssymb,amsthm,mathtools}
\usepackage{booktabs,multirow}
\usepackage{graphicx}
\usepackage{xcolor}
\usepackage{microtype}
\usepackage[margin=0.95in]{geometry}
\usepackage[round,authoryear]{natbib}
\usepackage{algorithm}
\usepackage{algorithmic}
\usepackage[colorlinks=true,linkcolor=blue!70!black,citecolor=blue!70!black,urlcolor=blue!70!black]{hyperref}

\allowdisplaybreaks
\newtheorem{theorem}{Theorem}
\newtheorem{proposition}{Proposition}

\newtheorem{corollary}{Corollary}
\theoremstyle{remark}

\input{appendices/t1/notation}

\title{\textbf{When Entropy Approximations Turn Negative:\\Consistent Information Acquisition under Right Censoring}}

\author{
  Ziqian Bai \qquad Guoxin Xie\thanks{Corresponding author.}\\[4pt]
  Department of Mechanical Engineering, Tsinghua University\\
  \texttt{\{bzq22@mails.,\,xgx2014@\}tsinghua.edu.cn}
}
\date{December 2026}

\begin{document}
\maketitle

\begin{abstract}
Budgeted lifetime optimization (such as fast-charging battery design and surface-coating endurance testing) produces right-censored observations at chosen testing horizons and often relies on inexpensive early-life surrogates whose reliability varies across the design space.
Under right censoring, standard global entropy-search approximations subtract the averaged entropy of an approximate conditional family from the analytic unconstrained marginal entropy.
We prove that whenever this mismatch alters the induced failure probability ($p \neq q$) under a scale-equivariant conditional family, it breaks marginal consistency, destroys the coordinate scale invariance of mutual information ($D(a) = D(1) + (p-q)\log a$), can flip the chosen experiment solely when switching between natural and base-10 logarithms even when both winning scores are strictly positive (defeating clip-zero), and produces strictly negative acquisition scores even in an unconstrained single-candidate ($N=1$) event-relaxed Max-value Entropy Search (MES) example with exact Gaussian noise convolution.
We separate three distinct causes of negative scores in practice (structural conditional mismatch, finite outer Monte Carlo sampling mismatch, and quadrature error) and derive the exact correlated Gaussian disintegration across winning faces.
To avoid intractable high-dimensional orthant probabilities, we construct a shared-sample consistent quantized estimator that unifies Censored MES, Joint Entropy Search (JES), Predictive Entropy Search (PES), and multi-fidelity surrogates on common posterior paths.
The estimator guarantees deterministic pathwise nonnegativity without clamping and cutoff monotonicity on common paths and nested grids, backed by non-asymptotic convergence bounds for fixed partitions.
Across 1,820 synthetic episodes, an audit of 180 commercial MIT/Stanford battery cells, 600 leak-free fast-charging active-censored replay episodes, and 420 derived semi-synthetic four-stage (three-input) battery stress-test episodes, restoring probabilistic consistency eliminates all negative scores and monotonicity violations and yields Holm-verified gains over \texttt{Tobit-EI} across all four synthetic benchmarks.
On low-replication battery benchmarks (1--2 physical cells per protocol), consistent acquisition eliminates all probability violations and parsimonious constant-$\rho$ transfer achieves the lowest mean regret (while small-sample differences over fixed-cutoff \texttt{Tobit-EI} are not Holm-significant and 4-parameter linear gates incur high variance under scarce censored observations).
\end{abstract}

\input{sec1_intro}
\input{sec2_setup_theory}
\input{sec3_method}
\input{sec4_experiments}
\input{sec5_related_limitations}

\bibliographystyle{plainnat}
\bibliography{refs}

\clearpage
\appendix

\section{Complete Proofs for Correlated Disintegration, Counterexamples, and the Shared-Sample Estimator (T2)}
\label{app:t2}
\begingroup
\def\tE{\mathbb E}\def\tR{\mathbb R}\def\tN{\mathcal N}\def\tP{\mathbb P}
\def\td{\,\mathrm d}\def\tK{\operatorname{KL}}\def\tV{\operatorname{Var}}
\def\tc{\operatorname{Cov}}\def\tQ{\overline\Phi}\def\tL{\mathcal L}
\input{appendices/t2/t2_faces}
\input{appendices/t2/t2_estimator}
\input{appendices/t2/t2_transfer}

\endgroup

\clearpage
\section{Foundational Tobit Properties, Scalar Analytical Negativity, and Companion Width-Guarded iCMF-UCB Regret Proof (T1)}
\label{app:t1}
\begingroup
\input{appendices/t1/foundation}
\input{appendices/t1/maximum}
\input{appendices/t1/cost_calibration}
\input{appendices/t1/ucb}
\endgroup

\clearpage
\input{appendices/app_exp_details}

\clearpage
\input{appendices/app_attia_sim}

\end{document}

%% file: appendices/t1/notation.tex
\newcommand{\cX}{\mathcal X}
\newcommand{\cD}{\mathcal D}
\newcommand{\cC}{\mathcal C}
\newcommand{\cN}{\mathcal N}
\newcommand{\E}{\mathbb E}
\newcommand{\R}{\mathbb R}
\newcommand{\KL}{\operatorname{KL}}
\newcommand{\Law}{\mathcal L\!aw}
\newcommand{\Var}{\operatorname{Var}}
\newcommand{\Cov}{\operatorname{Cov}}
\newcommand{\ind}{\mathbf 1}
\newcommand{\dd}{\,\mathrm d}
\newcommand{\zv}{\mathbf z}
\newcommand{\rh}{\boldsymbol\rho}
\newcommand{\Cbar}{\bar C_1}
\newcommand{\Q}{\overline\Phi}
\newcommand{\fmax}{f_1^*}
\newcommand{\fix}{\lambda_{\mathrm{fix}}}
\newcommand{\run}{\lambda_{\mathrm{run}}}
\newcommand{\normm}[2]{\lVert #1\rVert_{#2}}
\newcommand{\prp}[2]{\subsection*{Proposition #1. #2}}

%% file: sec1_intro.tex
\section{Introduction}
\label{sec:intro}

Sequential optimization of physical lifetime arises in fast-charging lithium-ion battery design~\citep{severson2019battery,attia2020battery}, wear-resistant surface coatings, and long-lived structural materials.
Two coupled structural constraints distinguish this setting from standard Gaussian-likelihood Bayesian optimization (BO).
First, lifetime testing is \emph{right-censored}: running an endurance test up to a pre-specified cutoff horizon $c > 0$ yields an exact failure time only if the specimen fails before $c$, and otherwise reveals only that lifetime exceeds $c$~\citep{tobin1958,hutter2013censored,tao2025bayesqo,karlova2026cobalt}.
The most valuable candidates (those with the longest lifetimes) are selectively right-censored, and realized testing cost $\lambda_{\mathrm{fix}} + \lambda_{\mathrm{run}}\min(\exp(Y), c)$ depends stochastically on both the unknown realized lifetime $\exp(Y)$ and the chosen cutoff $c$.
Second, practitioners often have access to inexpensive early-life or low-fidelity surrogates, such as 100-cycle battery degradation metrics or rapid wear screens, whose predictive reliability varies substantially across the design space~\citep{mikkola2023rmfbo,fan2024imfbo}.
Auditing 180 commercial LFP/graphite cells from the MIT/Stanford MATR dataset~\citep{severson2019battery} illustrates both phenomena in published experimental data (Section~\ref{sec:exp_battery}, Figure~\ref{fig:battery}a): seven cells were naturally right-censored prior to reaching 80\% state of health (including two of the longest recorded follow-ups at 2,189 and 2,237 cycles with $0.937$--$0.974$\,Ah remaining), while 100-cycle capacity change $Q_{100}-Q_2$ has near-zero global Spearman correlation ($\rho=-0.069$, $n=172$) yet displays an observed subgroup association reversal across charging rate $C_1$ ($\rho = +0.632$ for $C_1 \le 4.5$C vs.\ $\rho = -0.486$ for $C_1 > 5.5$C).

Information-theoretic acquisition functions are well suited to budgeted active-cutoff and multi-fidelity lifetime optimization.
Predictive Entropy Search (PES)~\citep{hernandezlobato2014pes}, Max-value Entropy Search (MES)~\citep{wang2017mes}, and Joint Entropy Search (JES)~\citep{hvarfner2022jes,tu2022jes} measure value in common units (nats) across both fidelities and cutoff horizons, enabling direct information-per-expected-cost decisions.
Building on this approach, \citet{karlova2026cobalt} introduced COBALT (UAI 2026), deriving a mixed-measure Tobit entropy formula alongside analytical Censored BALD~\citep{houlsby2011bald,huttel2025cbald} and a Thompson-sampled Censored PES acquisition for the optimizer location (their Section~5, Eqs.~10--12).
In uncensored MES, \citet{nguyen2022rmes} (RMES) previously identified marginal inconsistency from finite maximum sampling and proposed replacing the analytic marginal with its mixture counterpart, while \citet{nguyen2021tes} (TES) and \citet{russo2018ids} (SampleIR) grouped posterior samples by maximizer index to form empirical information estimates.

\begin{figure}[t]
  \centering
  \includegraphics[width=\textwidth]{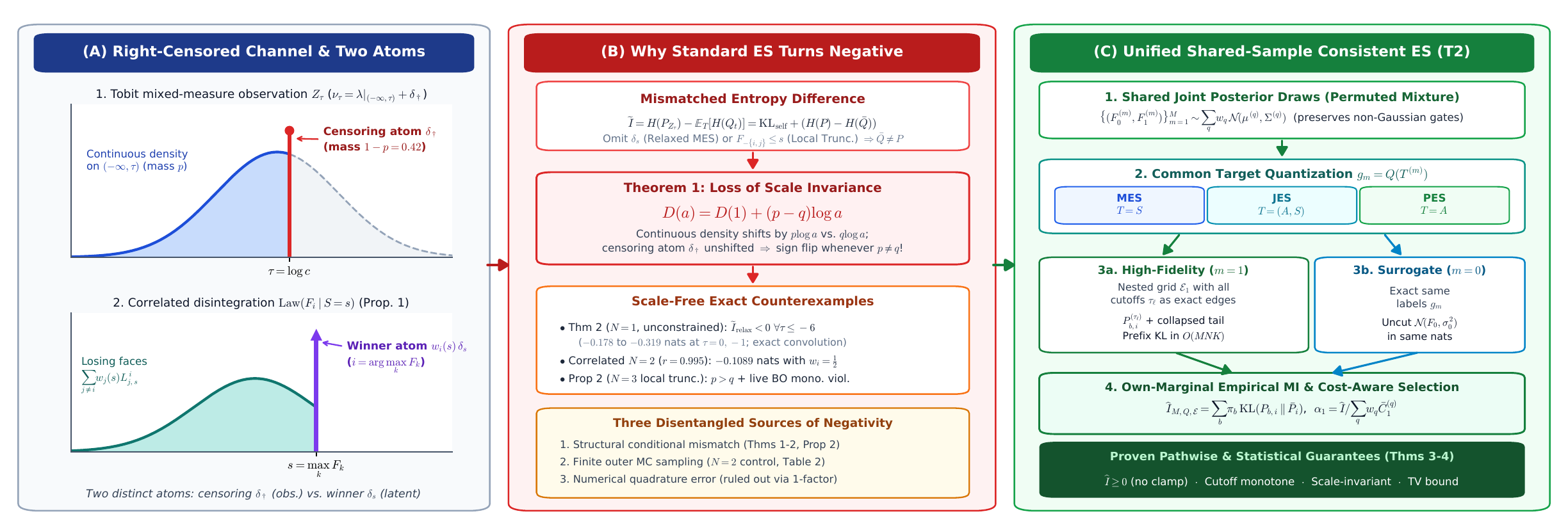}
  \caption{Overview of our theoretical diagnosis and unified acquisition framework. \textbf{(A)}~Right-censored lifetime optimization couples two distinct point masses: the observation censoring atom $\delta_\dagger$ at $\tau=\log c$ and the latent winner atom $w_i(s)\delta_s$ in the correlated winning-face disintegration (Proposition~\ref{prop:disintegration}). \textbf{(B)}~Subtracting an approximate conditional entropy from the analytic marginal breaks marginal consistency ($\bar{Q}\neq P$), destroys coordinate scale invariance ($D(a)=D(1)+(p-q)\log a$, Theorem~\ref{thm:scale}), and yields scale-free exact negative counterexamples (Theorem~\ref{thm:n1_neg}, Proposition~\ref{prop:local_trunc}). \textbf{(C)}~Our shared-sample consistent estimator (Algorithm~\ref{alg:t2_es}) evaluates MES, JES, PES, and multi-fidelity surrogates on common jointly permuted draws and nested grids containing all cutoffs, guaranteeing deterministic nonnegativity and cutoff monotonicity without clamping.}
  \label{fig:overview}
\end{figure}

When adapting global entropy search to right-censored observations, however, standard approximations subtract the averaged entropy of a \emph{locally truncated conditional} (such as the event relaxation $\{f_i \le s\}$ in MES, or local upper truncation at the query point in sampled-optimum PES/JES) from the \emph{analytic unconstrained marginal entropy} $H(Z_\tau)$.
We prove that \textbf{under right censoring, whenever a scale-equivariant conditional approximation biases the induced failure probability ($p \neq q$), subtracting its averaged entropy from the analytic marginal breaks marginal consistency, destroys the coordinate scale invariance of mutual information, can flip the chosen experiment solely when changing logarithm base ($\ln$ vs.\ $\log_{10}$) even when both winning scores are strictly positive, and produces negative acquisition scores even in an unconstrained single-candidate ($N=1$) event-relaxed MES example with exact Gaussian noise convolution.}
In live high-censoring BO trajectories, classical event-relaxed MES turns negative on $63.4\%$--$83.8\%$ of feasible candidate--cutoff evaluations (and $98.1\%$ of posterior-top-1 diagnostic evaluations at the longest feasible cutoff).
COBALT-inspired sampled-optimum local-truncation baselines also exhibit $3.7\%$--$16.9\%$ negative cells and thousands of cutoff monotonicity violations.
Both theory and experiments show that negative scores stem from three distinct mechanisms that must be separated: (i)~structural conditional mismatch, (ii)~finite outer Monte Carlo sampling mismatch, and (iii)~numerical quadrature error.
Figure~\ref{fig:overview} summarizes the channel structure, root-cause pathology, and our unified shared-sample estimator.

\paragraph{Contributions.}
Our theoretical and empirical results center on four contributions:
\begin{enumerate}
  \item \textbf{Root-Cause Analysis, Scale-Dependence Law, and Coordinate Decision Flip (Section~\ref{sec:pathology}).}
  We prove that whenever a scale-equivariant approximate conditional family $\{Q_t\}$ induces a mixture failure probability $q \neq p = \mathbb{P}(Y < \tau)$, simultaneously rescaling latent values, noise, and log-cutoff by $a > 0$ shifts the mismatched entropy difference as $D(a) = D(1) + (p-q)\log a$ (Theorem~\ref{thm:scale}).
  As an immediate decision consequence (Corollary~\ref{cor:decision_flip}), actions with distinct drift slopes $(p_i - q_i)/\bar{C}_i$ reverse order under equivalent coordinate representations: in a 2-candidate example, switching only from $\ln$ to $\log_{10}$ flips event-relaxed MES from a suboptimal action (capturing only $14.2\%$ of optimal true MI per cost) to the true optimum, even though both winning scores are strictly positive (so clip-zero fails to prevent the flip).
  At fixed unit scale, we prove a quadrature-free analytical negative counterexample for unconstrained scalar event-relaxed MES ($N=1$, $\forall\tau \le -6$, Theorem~\ref{thm:n1_neg}), complement it with a high-order quadrature-verified correlated-outer $N=2$ example ($r=0.995, \tau=-2$: $-0.10894$\,nats despite exact $1/2$ winner weights), and construct a 3-candidate local-truncation counterexample (Proposition~\ref{prop:local_trunc}).
  \item \textbf{Correlated Disintegration and Shared-Sample Consistent Estimator (Section~\ref{sec:method}).}
  We derive the exact correlated Gaussian disintegration of $F_i \mid S = s$ across winning faces (Proposition~\ref{prop:disintegration}) and the strict Censored JES information chain $0 < I(Z_\tau; S) < I(Z_\tau; A, S) < I(Z_\tau; F_i)$.
  To bypass intractable $(N-1)$-dimensional orthant CDFs, we construct a \emph{shared-sample consistent quantized estimator} (Algorithm~\ref{alg:t2_es}) unifying Censored MES ($S$), JES ($(A,S)$), PES ($A$), and multi-fidelity alignment on common posterior draws.
  We prove pathwise deterministic nonnegativity without clamping, deterministic cutoff monotonicity on common paths and nested grids, singleton BALD degeneracy, and non-asymptotic fixed-partition TV, bias, and variance bounds (Theorems~\ref{thm:pathwise}--\ref{thm:concentration}).
  \item \textbf{Target-Matched Audits and Controlled Mechanism Disentanglement (Sections~\ref{sec:exp_truth}--\ref{sec:exp_mf}).}
  Using independent 1-factor numerical quadrature gold references for all three targets ($S$, $(A,S)$, and $A$; marginal check $<2\times 10^{-11}$) alongside an $N=2$ negative control, we separate target mismatch, structural conditional error, and finite outer sampling.
  Across 1,820 strictly causal hard-budget synthetic episodes with disjoint pre-specified seeds, we include non-ES baselines (\texttt{Random}, \texttt{Tobit-EI}, \texttt{Tobit-UCB}) and post-hoc clip-zero controls.
  In pure single-fidelity BO, consistent \texttt{T2 MES} beats \texttt{Random} and \texttt{Tobit-EI} after Holm correction ($p_{\mathrm{Holm}} = 0.0406$; 12-comparison family) while performing comparably to independent winner-aware \texttt{Atom-MES} ($p = 0.8779$).
  Across all four synthetic benchmarks, consistent \texttt{T2} policies achieve Holm-significant reductions over fixed-cutoff \texttt{Tobit-EI} (Table~\ref{tab:tobit_ei_family}).
  \item \textbf{Leak-Free Real Battery Replay and Companion UCB Theory (Section~\ref{sec:exp_battery}, Appendices~\ref{app:t1}--\ref{app:attia}).}
  We audit all 180 commercial MATR cells and design a physically constrained fast-charging replay benchmark ($t_{\mathrm{charge}} \le 11.0$\,min, $N=56$ protocols, $98$ cells).
  The benchmark uses an exact identifiable restricted-lifetime objective ($\mathrm{RMST}_{875}$, retaining all naturally censored cells in the pool), fixed a priori physical scales (zero full-pool leakage), and a single shared fresh-specimen inventory (zero cross-fidelity reuse).
  We complement this active right-censored replay with a 420-episode derived semi-synthetic four-stage (three-input) stress test on the \citet{attia2020battery} cycle-life surface (Appendix~\ref{app:attia}) and a companion \emph{Width-Guarded iCMF-UCB} policy with $O(\sqrt{B}\log B)$ finite-budget regret in Appendix~\ref{app:t1}.
\end{enumerate}

%% file: sec2_setup_theory.tex
\section{Problem Formulation and Right-Censored Channel}
\label{sec:setup}

\paragraph{Finite-pool budgeted lifetime optimization.}
Let $\cX = \{x_1, \dots, x_N\} \subset \R^d$ be a finite pool of candidate designs, such as fast-charging protocols or coating recipes.
Each candidate $x_i$ has an unknown true latent log-lifetime $f_1(x_i) \in \R$ (so $\exp(f_1(x_i))$ is its conditional median lifetime, while realized physical lifetime is $\exp(Y)$) and optionally an inexpensive early-life surrogate $f_0(x_i) \in \R$.
Our goal is to identify the global optimum $A := \arg\max_{k \le N} f_1(x_k)$, attaining $S := \max_{k \le N} f_1(x_k)$, within a strict cumulative cost budget $B > 0$.

At each step $t$, the decision maker selects one of two actions:
(i)~a low-fidelity screening action $(x_i, m=0)$ yielding an uncensored Gaussian observation $Y_0 = f_0(x_i) + \varepsilon_0$, $\varepsilon_0 \sim \cN(0, \sigma_0^2)$, at deterministic cost $\lambda_0 > 0$; or
(ii)~a high-fidelity endurance test $(x_i, m=1, c)$ with pre-specified cutoff horizon $c \in \cC \subset (0, \infty)$ ($\tau = \log c$).
The endurance test generates latent noisy log-lifetime $Y = f_1(x_i) + \varepsilon_1$, $\varepsilon_1 \sim \cN(0, \sigma_1^2)$, and returns the right-censored Tobit observation~\citep{tobin1958}
\begin{equation}
  Z_\tau :=
  \begin{cases}
    Y, & \text{if } Y < \tau \quad (\text{observed failure}),\\
    \dagger, & \text{if } Y \ge \tau \quad (\text{right-censored at } \tau),
  \end{cases}
  \label{eq:tobit_channel}
\end{equation}
at realized stochastic cost $C_1(x_i, c) = \lambda_{\mathrm{fix}} + \lambda_{\mathrm{run}}\min(\exp(Y), c)$.
To enforce the hard budget $B$ with zero overshoot, an action $(x_i, 1, c)$ is feasible at remaining budget $B_{\mathrm{rem}}$ iff its worst-case cost satisfies $\lambda_{\mathrm{fix}} + \lambda_{\mathrm{run}} c \le B_{\mathrm{rem}}$.
Under a predictive Gaussian distribution $Y \sim \cN(\mu, \nu^2)$ ($\nu^2 = s^2 + \sigma_1^2$), the expected test cost admits the exact closed form (Proposition~2, Appendix~\ref{app:t1})
\begin{equation}
  \bar{C}_1(\mu, \nu, c)
  = \lambda_{\mathrm{fix}} + \lambda_{\mathrm{run}}\!\left[
      \exp\!\Big(\mu + \tfrac{1}{2}\nu^2\Big)\Phi\!\Big(\frac{\tau - \mu - \nu^2}{\nu}\Big)
      + c\,\Q\!\Big(\frac{\tau - \mu}{\nu}\Big)
    \right],
  \label{eq:expected_cost}
\end{equation}
where $\phi$, $\Phi$, and $\Q = 1 - \Phi$ denote the standard normal PDF, CDF, and survival function.
When outer gate uncertainty is represented as a Gaussian mixture $\{(w_q, \mu^{(q)}, \Sigma^{(q)})\}_{q=1}^Q$, the exact mixture expected cost is $\bar{C}_1(x_i, c) = \sum_{q=1}^Q w_q\,\bar{C}_1(\mu_{1,i}^{(q)}, \nu_{1,i}^{(q)}, c)$, which we evaluate directly in all multi-fidelity experiments.

\paragraph{Mixed-measure entropy and information.}
Because $Z_\tau$ combines a continuous density on $(-\infty, \tau)$ with a discrete point mass at $\dagger$, all densities and differential/discrete entropies use the mixed reference measure $\nu_\tau := \lambda|_{(-\infty,\tau)} + \delta_\dagger$~\citep{karlova2026cobalt}.
Conditional on latent value $u = f_1(x_i)$, the channel kernel $K_\tau(u)$ has density $\phi_{\sigma_1}(y - u)$ on $(-\infty, \tau)$ and atom mass $\Q((\tau - u)/\sigma_1)$ at $\dagger$.
For any Gaussian predictive law $Y \sim \cN(\mu, \nu^2)$, the mixed-measure entropy of $Z_\tau$ in nats has the closed form (Lemma~3.1 of \citet{karlova2026cobalt}; Appendix~\ref{app:t2}):
\begin{equation}
  H(Z_\tau) = \Phi(b)\log(\nu\sqrt{2\pi e}) - \tfrac{1}{2}b\phi(b) - \Q(b)\log\Q(b),
  \qquad b = \frac{\tau - \mu}{\nu}.
  \label{eq:cn_entropy}
\end{equation}
True mutual information $I(Z_\tau; T) = H(Z_\tau) - \E_T[H(Z_\tau \mid T)]$ is strictly nonnegative, invariant to positive scaling of $(Y, \tau)$, and non-decreasing in the cutoff $\tau$ by the data-processing inequality (since coarsening $Z_{\tau_2}$ at $\tau_1 < \tau_2$ is a deterministic map).

\paragraph{Multi-fidelity gated Tobit GP surrogate.}
To accommodate both single-fidelity and input-dependent multi-fidelity settings, we model $f_1(x) = \rho(x) f_0(x) + \delta(x)$ with independent GP priors $f_0 \sim \mathcal{GP}(0, k_0)$, $\delta \sim \mathcal{GP}(0, k_\delta)$, and a low-parameter gate $\rho(x) = \psi(x)^\top \beta$, $\beta \sim \cN(0, \sigma_\beta^2 I_R)$.
We evaluate a three-level fidelity ladder: \texttt{M0} ($\rho \equiv 0$, single-fidelity Tobit GP with matched prior marginal variance $\sigma_{f_0}^2 + \sigma_\delta^2$), \texttt{M1} ($\rho(x) \equiv \beta_0$, constant correlation), and \texttt{M2} (linear gate $\psi(x) = [1, \tilde{x}_1, \dots, \tilde{x}_d]^\top$).
For fixed $\beta$, the joint negative log-posterior in $(f_0, \delta)$ is strictly convex (Proposition~1a, Appendix~\ref{app:t1}), giving a unique MAP estimate via damped Newton--Laplace inference (in practice, outer $\beta$ is box-constrained with numerical Hessian eigenvalue clipping, as convexity applies at fixed $\beta$ rather than globally in $\beta$).
Outer uncertainty over $\beta$ is integrated via Gauss--Hermite quadrature ($R \le 2$) or degree-3 symmetric spherical cubature ($2R+1$ positive-weight nodes for $R \ge 3$).
Retaining the full Gaussian mixture components $\{(w_q, \mu^{(q)}, \Sigma^{(q)})\}_{q=1}^Q$ preserves higher-order dependence that a single moment-matched Gaussian would erase (Section~\ref{sec:method}).

\section{Why Right-Censored Entropy Search Becomes Negative}
\label{sec:pathology}

In standard BO, global entropy search evaluates the mutual information between a prospective observation $Z_\tau(x_i)$ and an optimality target $T \in \{S, A, (A,S)\}$ via $I(Z_\tau; T) = H(P_{Z_\tau}) - \E_T[H(P_{Z_\tau \mid T})]$.
Because exact conditioning on the global maximum $S = \max_k f_k$ is intractable in general, classical MES~\citep{wang2017mes} replaces $\{S = s\}$ with the relaxed inequality $\{f_i \le s\}$.
Thompson-sampled local-truncation acquisitions inspired by Censored PES~\citep{karlova2026cobalt} and JES~\citep{hvarfner2022jes} retain sampled optima $(a^{(k)}, s^{(k)})$ yet enforce only the local constraint $f_i \le s^{(k)}$ at query $i \neq a^{(k)}$.
Both subtract the resulting averaged conditional entropy from the analytic unconstrained marginal~\eqref{eq:cn_entropy}.

\subsection{The Root Cause: Marginal Inconsistency and Loss of Scale Invariance}

Let $P = P_{Z_\tau}$ be the true observation marginal, and let $\{Q_t\}$ be an approximate conditional family mixed against the true target distribution $P_T$, with mixture marginal $\bar{Q} := \int Q_t\,\dd P_T(t)$.
Although Jensen's inequality guarantees $H(\bar{Q}) \ge \E_T[H(Q_t)]$, substituting the true analytic marginal $H(P)$ yields
\begin{equation}
  \widetilde{I} := H(P) - \E_T[H(Q_t)]
  = \underbrace{\Big(H(\bar{Q}) - \E_T[H(Q_t)]\Big)}_{\ge\,0\text{ (self-consistent KL)}}
  + \underbrace{\Big(H(P) - H(\bar{Q})\Big)}_{\text{marginal mismatch } \Delta_{\mathrm{marg}}}.
  \label{eq:mismatch_decomp}
\end{equation}
When $\bar{Q} \neq P$, $\Delta_{\mathrm{marg}}$ can take either sign and overwhelm the nonnegative KL term.
Under right censoring, this mismatch destroys coordinate scale invariance.

\begin{theorem}[Scale-Dependence Sign Test; proof in Appendix~\ref{app:t2}]
\label{thm:scale}
Let $P$ be the true right-censored marginal with finite mixed-measure entropy and failure probability $p := P(Y < \tau)$.
Let $\{Q_t\}$ be any scale-equivariant approximate conditional family with finite averaged entropy $\E_T[H(Q_t)]$ and mixture failure probability $q := \E_T[Q_t(Y < \tau)]$, and set $D(1) := H(P) - \E_T[H(Q_t)]$.
Simultaneously scaling all latent values, observation noise, and log-cutoff by a positive factor $a > 0$ (leaving discrete location index $A$ unscaled and scaling $S \mapsto aS$) yields
\begin{equation}
  D(a) = D(1) + (p - q)\log a.
  \label{eq:scale_law}
\end{equation}
Whenever $p \neq q$, there exists a positive coordinate scale $a > 0$ for which $D(a) < 0$ (for example, $a = \exp((-1 - D(1))/(p - q))$ yields $D(a) = -1$\,nat).
By contrast, true mutual information satisfies $I(aZ_\tau; T_a) = I(Z_\tau; T)$ identically for all $a > 0$.
\end{theorem}

The mechanism follows directly from the mixed reference measure $\nu_\tau$: rescaling by $a > 0$ shifts the continuous differential entropy by $+p\log a$ for $P$ and $+q\log a$ for $\bar{Q}$, while leaving the discrete censoring atom $\dagger$ unchanged.
Changing the units of raw time (such as hours to seconds) only adds a constant shift $\log 3600$ to log-lifetime $Y$ with unit Jacobian, leaving $D$ unchanged.
By contrast, changing the logarithm base (such as $\ln$ to $\log_{10}$) or simultaneously rescaling log-coordinates, noise scale, and log-cutoff by $a > 0$ drives $D(a)$ linearly in $\log a$ whenever $p \neq q$, inevitably flipping its sign at some positive scale.

\begin{corollary}[Coordinate-Induced Decision Flip]
\label{cor:decision_flip}
Let two feasible candidate--cutoff actions $i, j$ have invariant positive expected physical costs $\bar{C}_i, \bar{C}_j > 0$, unit-scale cost-normalized mismatched scores $\alpha_i(1) = D_i(1)/\bar{C}_i$ and $\alpha_j(1) = D_j(1)/\bar{C}_j$, and failure-probability biases $p_i - q_i$ and $p_j - q_j$ under Theorem~\ref{thm:scale}.
Under any positive coordinate scaling $a > 0$ keeping physical costs and information units (nats) fixed,
\begin{equation}
  \alpha_i(a) - \alpha_j(a)
  = \alpha_i(1) - \alpha_j(1)
  + \left(\frac{p_i - q_i}{\bar{C}_i} - \frac{p_j - q_j}{\bar{C}_j}\right)\log a.
  \label{eq:decision_flip}
\end{equation}
Whenever the cost-normalized drift slopes $(p_i - q_i)/\bar{C}_i$ and $(p_j - q_j)/\bar{C}_j$ differ, there exists a positive coordinate scale $a > 0$ that reverses the preference between actions $i$ and $j$.
\end{corollary}

\paragraph{Concrete 2-candidate $\ln$ vs.\ $\log_{10}$ decision flip (where clip-zero fails).}
Consider two independent latent log-lifetimes $F_1 \sim \cN(2.0, 1.5^2)$ and $F_2 \sim \cN(1.5, 0.5^2)$, noise $\sigma_1 = 0.6$, feasible cutoffs $\cC = \{1.5, 3, 6, 10\}$, and physical cost $4 + \min(\exp(Y), c)$ (8 feasible actions).
Table~\ref{tab:coord_flip_2cand} evaluates exact event-relaxed MES ($\{F_i \le s\}$ with exact noise convolution and exact outer integration over $S = \max(F_1, F_2)$) alongside true $I(Z_\tau; S)/\bar{C}_1$ in nats under both natural ($\ln$, $a=1$) and common ($\log_{10}$, $a=1/\ln 10$) log-coordinates, verified across 210- and 340-node Gauss--Legendre quadrature (maximum discrepancy $< 1.8 \times 10^{-12}$; Corollary~\ref{cor:decision_flip} slope identity verified to $6.3 \times 10^{-17}$).
Under $\ln$, relaxed MES selects $(2, c=10)$ ($+0.006308$ vs.\ $-0.004479$ for candidate~1), capturing only \textbf{14.2\%} of the optimal true MI per cost ($0.006104$ vs.\ $0.043024$\,nats/unit).
Merely switching the log base to $\log_{10}$ flips the relaxed winner to $(1, c=10)$ ($+0.018615$ vs.\ $+0.011235$).
Crucially, the winning score is strictly positive in \emph{both} coordinate systems, so clamping negative scores to zero cannot prevent this decision reversal, whereas our shared-sample estimator (Section~\ref{sec:method}) is invariant to machine precision ($< 2 \times 10^{-16}$).

\begin{table}[t]
\centering
\caption{Concrete 2-candidate coordinate decision flip ($F_1 \sim \cN(2, 1.5^2)$, $F_2 \sim \cN(1.5, 0.5^2)$, $\sigma_1=0.6$, $\cC=\{1.5,3,6,10\}$, physical cost $4+\min(\exp(Y),c)$). Changing only the log base from $\ln$ to $\log_{10}$ flips the relaxed MES winner among all 8 actions even though both winning scores are strictly positive.}
\label{tab:coord_flip_2cand}
\footnotesize\setlength{\tabcolsep}{4pt}
\begin{tabular}{@{}lcccc@{}}
\toprule
Log coordinate & Relaxed $(1, c=10)$ & Relaxed $(2, c=10)$ & Relaxed winner (all 8) & True MI winner (all 8) \\
\midrule
$\ln$ ($a=1$) & $-0.004479$ & $+0.006308$ & Cand.\ 2, $c=10$ (14.2\% eff.) & Cand.\ 1, $c=10$ ($0.043024$) \\
$\log_{10}$ ($a=1/\ln 10$) & $+0.018615$ & $+0.011235$ & Cand.\ 1, $c=10$ (100\% eff.) & Cand.\ 1, $c=10$ ($0.043024$) \\
\bottomrule
\end{tabular}
\end{table}

\subsection{Exact Analytical Negative Counterexamples Without Changing Units}

Negativity does not require extreme rescaling or numerical quadrature error.
It arises at unit scale with exact Gaussian noise convolution.

\begin{theorem}[Unconstrained Scalar Analytical Counterexample; proof in Appendix~\ref{app:t1}]
\label{thm:n1_neg}
Consider $N=1$ with $F \sim \cN(0, 1)$, independent $\varepsilon \sim \cN(0, 1)$, $Y = F + \varepsilon$, $S = F$, and right-censored observation $Z_\tau$.
Let $\widetilde{I}_{\mathrm{relax}}(\tau) := H(Z_\tau) - \E_{s \sim S}[H(Z_\tau \mid F \le s)]$ denote the exact event-relaxed MES evaluated with exact noise convolution and exact outer integration over $S$.
Then for every finite $\tau \le -6$,
\[
  \widetilde{I}_{\mathrm{relax}}(\tau) \le P_-\!\left(1 - \frac{d(\tau)}{8}\right) < 0,
\]
where $P_- = \mathbb{P}(Y < \tau)$ and $d(y) = -\log \phi_{\sqrt{2}}(y)$.
Independent high-order SciPy quadrature confirms negativity already at $\tau = 0$ ($-0.17765$\,nats), $\tau = -1$ ($-0.31889$\,nats), $\tau = -2$ ($-0.27127$\,nats), and $\tau = -6$ ($-0.00056$\,nats), whereas true $I(Z_\tau; S)$ is strictly positive throughout.
\end{theorem}

Whereas \citet{takeno2022cmes} (Lemma~4.1) construct a negative example for constrained MES with $C > 5$ black-box constraints, Theorem~\ref{thm:n1_neg} establishes strict negativity in the unconstrained scalar ($N=1$) setting.
Conditioning on $S = \max_k F_k = s$ splits candidate $i$ into two events: it either attains the maximum ($F_i = s$, a conditional point-mass atom $\delta_s$) or loses ($F_i < s$).
Dropping $\delta_s$ pushes $F_i$ strictly downward and inflates the conditional failure probability ($q > p$), even in an independent pool.

\subsection{Correlated Winning-Face Disintegration and Why Local-Only Truncation Still Fails}

For a realistic GP posterior $F \sim \cN(\mu, \Sigma)$ with positive definite covariance $\Sigma \succ 0$, the exact conditional distribution disintegrates across winning faces.

\begin{proposition}[Correlated Winning-Face Disintegration; proof in Appendix~\ref{app:t2}]
\label{prop:disintegration}
Let $F \sim \cN(\mu, \Sigma)$ with $\Sigma \succ 0$, marginal density $g_j$ for $F_j$, Schur conditional mean $m_j(s) = \mu_{-j} + \Sigma_{-j,j}(s - \mu_j)/\Sigma_{jj}$, Schur covariance $V_j = \Sigma_{-j,-j} - \Sigma_{-j,j}\Sigma_{j,-j}/\Sigma_{jj}$, and orthant probability $C_j(s) = \Phi_{N-1}(s\mathbf{1} - m_j(s); V_j)$.
Define $d_j(s) = g_j(s)C_j(s)$. Then $p_S(s) = \sum_{j=1}^N d_j(s)$, the conditional winner probability is $w_j(s) = \mathbb{P}(A = j \mid S = s) = d_j(s)/p_S(s)$, and a regular conditional law of $F_i$ given $S = s$ is
\begin{equation}
  \Law(F_i \mid S = s) = w_i(s)\,\delta_s + \sum_{j \neq i} w_j(s)\,L_{j,s}^i,
  \label{eq:corr_disint}
\end{equation}
where $L_{j,s}^i$ is coordinate $i$ of $\cN(m_j(s), V_j)$ truncated to $(-\infty, s]^{N-1}$.
Applying the channel $K_\tau$ component-wise and integrating against $p_S$ recovers $P_{Z_\tau}$ identically.
\end{proposition}

Two subtleties follow directly (proved in Appendix~\ref{app:t2}):
\begin{itemize}
  \item \textbf{Exact winner weights alone do not fix correlation mismatch (Counterexample~T2.1a).}
  For standard normal $(F_1, F_2)$ with correlation $r \in (0, 1)$, both true and independent weights equal $1/2$.
  Applying the independent truncated loser kernel to the correlated maximum $S_r$ still yields $q > p$ (proved quadrature-free for $\tau \le -10$ and $r$ sufficiently close to $1$ in Appendix~\ref{app:t2}).
  At $r=0.995, \tau=-2, \sigma_1=1$ (unit scale $a=1$, verified by 170- and 280-node quadrature agreeing to $10^{-9}$), the mismatched entropy difference is \textbf{$-0.10894$\,nats} (failure excess $+0.05865$).
  Replacing $P$ with its own mixture marginal $\bar{Q}$ (as in RMES~\citep{nguyen2022rmes}) produces a nonnegative self-consistent KL of $+0.06317$\,nats, which still does not equal the true correlated MI.
  Probabilistic self-consistency and model correctness are distinct properties.
  \item \textbf{Local-only truncation in sampled-optimum PES/JES still breaks marginal consistency (Proposition~\ref{prop:local_trunc}).}
\end{itemize}

\begin{proposition}[Censored JES Information Chain and 3-Candidate Local-Truncation Counterexample]
\label{prop:local_trunc}
For any finite $\tau$, independent noise $\sigma_1 > 0$, and $\Sigma \succ 0$ with $N > 1$,
\begin{equation}
  0 < I(Z_\tau; S) < I(Z_\tau; A, S) < I(Z_\tau; F) = I(Z_\tau; F_i).
  \label{eq:jes_chain}
\end{equation}
Even when retaining exact $(A, S)$ samples and conditioning $F_i \mid F_j = s$, enforcing only the local constraint $F_i \le s$ (omitting $F_{-\{i,j\}} \le s$, as in local-truncation JES and COBALT-inspired sampled-optimum PES) strictly underestimates the true failure probability ($p > q$) on a correlated 3-candidate pool (pair $(1,3)$ correlated by $r \in (0,1)$, query $i=1$, face $j=2$).
By Theorem~\ref{thm:scale}, this bias induces a nonzero $\log a$ drift and yields a negative score at some positive coordinate scale $a > 0$ (without implying negativity at every fixed scale such as $a=1$).
\end{proposition}

%% file: sec3_method.tex
\section{Unified Shared-Sample Consistent Acquisition}
\label{sec:method}

Evaluating Proposition~\ref{prop:disintegration} directly requires $(N-1)$-dimensional Gaussian orthant CDFs $C_j(s)$ and non-Gaussian losing-face densities $L_{j,s}^i$, which become intractable for $N \gtrsim 5$.
We instead construct a single, tractable \emph{common empirical experiment} (Appendix~\ref{app:t2}, T2.3--T2.4) that avoids high-dimensional CDFs completely while preserving exact probabilistic consistency across all optimality targets, all cutoffs, and both fidelities.

\subsection{Construction: Rao--Blackwellized Shared-Sample Quantized MI}

Let $T \in \{S, A, (A, S)\}$ denote the optimality target (corresponding to Censored MES, Censored PES, and Censored JES), and let $G = Q(T)$ map $T$ into at most $B$ discrete labels ($B$ equal-rank quantile bins of $S$ for MES; winner index $A$ for PES; winner index crossed with within-winner quantile sub-bins of $S$ for JES).
We draw $M$ correlated joint paths $\{(F_0^{(m)}, F_1^{(m)})\}_{m=1}^M$ from the posterior, stratified across outer gate mixture components $\{(w_q, \mu^{(q)}, \Sigma^{(q)})\}$ when marginalizing $\beta$.
We compute $T^{(m)}$ and $g_m = Q(T^{(m)})$ once per draw, recording occupied bin counts $n_b = \#\{m : g_m = b\}$ and weights $\pi_b = n_b / M$.

Rather than resampling noisy outputs $Z_\tau$, we integrate observation noise analytically on a common fine output partition $\mathcal{E}_1 = \{e_0 < e_1 < \dots < e_{K-1}\}$ that includes every feasible log-cutoff $\tau_\ell \in \{\log c : c \in \cC\}$ as an exact grid boundary, defining the quantized observation channel $R_{\mathcal{E}_1, \tau_\ell}(Z_{\tau_\ell})$.
For each candidate $i$, each bin $b$, and each cutoff $\tau_\ell$, the empirical conditional output law and its own mixture marginal on the quantized partition are
\begin{equation}
  P_{b, i}^{(\tau_\ell)} := \frac{1}{n_b}\sum_{m : g_m = b} R_{\mathcal{E}_1,\tau_\ell}\!\big(K_{\tau_\ell}(F_{1, i}^{(m)})\big),
  \qquad
  \bar{P}_i^{(\tau_\ell)} := \frac{1}{M}\sum_{m=1}^M R_{\mathcal{E}_1,\tau_\ell}\!\big(K_{\tau_\ell}(F_{1, i}^{(m)})\big)
  = \sum_{b} \pi_b P_{b, i}^{(\tau_\ell)}.
  \label{eq:emp_laws}
\end{equation}
Our unified acquisition score is the exact mutual information of this quantized empirical channel:
\begin{equation}
  \widehat{I}_{M, Q, \mathcal{E}_1}(x_i, \tau_\ell)
  := I\big(g_J;\, R_{\mathcal{E}_1, \tau_\ell}(Z_{\tau_\ell})\big)
  = \sum_{b} \pi_b\,\KL\!\Big(P_{b, i}^{(\tau_\ell)} \;\Big\Vert\; \bar{P}_i^{(\tau_\ell)}\Big)
  = H\!\big(\bar{P}_i^{(\tau_\ell)}\big) - \sum_b \pi_b\,H\!\big(P_{b, i}^{(\tau_\ell)}\big).
  \label{eq:t2_estimator}
\end{equation}
Because every $\tau_\ell = e_{r_\ell}$ lies on an exact grid edge, all $N$ candidates and all $L$ cutoffs can be scored simultaneously.
We compute the cell probability tensor once via a tail-stable survival pass $\Phi(-|z|)$, accumulate bucket means by visiting each of the $M$ paths once, and evaluate prefix sums of cell KL contributions plus one collapsed right-tail censoring symbol $\sum_{j > r_\ell} P_{b, i}[j]$.
This takes $O(MNK + NB(K + L))$ arithmetic after posterior Cholesky sampling ($O(Q N^3 + M N^2)$) and target sorting ($O(M\log M)$).
For low-fidelity screening ($m=0$), the identical target labels $g_m$ and weights $\pi_b$ are paired with the uncensored channel $\cN(F_{0, i}^{(m)}, \sigma_0^2)$ on a shared grid $\mathcal{E}_0$.
Both fidelities therefore report information $\widehat{I}_{M, Q, \mathcal{E}_0}^{(0)}(x_i)$ and $\widehat{I}_{M, Q, \mathcal{E}_1}(x_i, \tau_\ell)$ in the same nats about the same global target $G = Q(T)$ (Algorithm~\ref{alg:t2_es}).
For the discrete optimizer-location target $T = A$ (Censored PES), grouping posterior paths by maximizer index $A^{(m)}$ and forming the conditional and mixture output laws from the same empirical frequencies recovers the sample-grouped PES construction of \citet{nguyen2021tes} (TES, \S4.1, when the trusted set is the full finite pool) and the empirical information-gain grouping of \citet{russo2018ids} (SampleIR, Algorithm~4) specialized to our quantized censored channel.
Our contribution builds on this principle by diagnosing right-censored scale dependence and coordinate decision flips, extending sample-consistent estimation across continuous max-value targets ($S$ and $(A,S)$ with mandatory binning to avoid BALD collapse), and enforcing deterministic pathwise cutoff monotonicity via a single nested output partition containing all feasible cutoffs.

\begin{algorithm}[t]
\caption{Shared-Sample Consistent Censored Entropy Search (T2 Unified MES / JES / PES)}
\label{alg:t2_es}
\begin{algorithmic}[1]
\REQUIRE Posterior mixture $\{(w_q, \mu^{(q)}, \Sigma^{(q)})\}_{q=1}^Q$, remaining budget $B_{\mathrm{rem}}$, cutoffs $\cC$, cost $(\lambda_0, \lambda_{\mathrm{fix}}, \lambda_{\mathrm{run}})$, noise $(\sigma_0, \sigma_1)$, target $T \in \{S, (A,S), A\}$, samples $M$, bins $B$, grid size $K$.
\STATE Determine feasible actions: $\mathrm{short\_ok} \leftarrow (\lambda_0 \le B_{\mathrm{rem}})$ and $\cC_{\mathrm{feas}} \leftarrow \{c \in \cC : \lambda_{\mathrm{fix}} + \lambda_{\mathrm{run}} c \le B_{\mathrm{rem}}\}$.
\STATE Draw $M$ correlated joint paths $\{(F_0^{(m)}, F_1^{(m)})\}_{m=1}^M$ stratified by mixture weights $w_q$ and jointly permuted across components.
\STATE Compute $A^{(m)} = \arg\max_k F_{1,k}^{(m)}$, $S^{(m)} = F_{1, A^{(m)}}^{(m)}$, and bin labels $g_m = Q(T^{(m)})$ with counts $n_b$, $\pi_b = n_b / M$.
\STATE Build common sorted grid $\mathcal{E}_1$ inserting all $\tau_\ell = \log c_\ell$ ($c_\ell \in \cC_{\mathrm{feas}}$) as exact boundaries; compute tail-stable cell probabilities $C^{(1)} \in [0,1]^{M \times N \times (|\mathcal{E}_1|+1)}$ via a single $\Phi(-|z|)$ pass.
\STATE Accumulate bucket means $P_{b,i}$ in $O(MNK)$ time and $\bar{P}_i = \sum_b \pi_b P_{b,i}$; obtain $\widehat{I}_{M,Q,\mathcal{E}_1}(x_i, \tau_\ell)$ for all $(i,\ell)$ simultaneously via prefix KL sums plus collapsed tail cell above $\tau_\ell$.
\STATE Compute exact mixture expected cost $\bar{C}_1(x_i, c_\ell) = \sum_q w_q \bar{C}_1(\mu_{1,i}^{(q)}, \nu_{1,i}^{(q)}, c_\ell)$ via~\eqref{eq:expected_cost} and ratios $\alpha_1(i, \ell) = \widehat{I}_{M,Q,\mathcal{E}_1}(x_i, \tau_\ell) / \bar{C}_1(x_i, c_\ell)$.
\STATE If $\mathrm{short\_ok}$ and multi-fidelity enabled: evaluate uncensored $\widehat{I}_{M,Q,\mathcal{E}_0}^{(0)}(x_i)$ using the \emph{same} labels $g_m$ on $\mathcal{E}_0$ and compute $\alpha_0(i) = \widehat{I}_{M,Q,\mathcal{E}_0}^{(0)}(x_i) / \lambda_0$.
\RETURN Best feasible action maximizing $\alpha_0(i)$ or $\alpha_1(i, \ell)$.
\end{algorithmic}
\end{algorithm}

\subsection{Theoretical Guarantees and Scope}

Our analysis separates three layers: (i)~exact pathwise invariants of the discrete score (Theorem~\ref{thm:pathwise}); (ii)~non-asymptotic convergence of the i.i.d.\ fixed-partition estimator (Theorem~\ref{thm:concentration}); and (iii)~finite-sample accuracy of our online configuration ($B=16$, $K=40$, equal-rank binning, and sample-range grids), verified directly against quadrature in Section~\ref{sec:exp_truth}.

\begin{theorem}[Pathwise Invariants and Singleton BALD Degeneracy; Appendix~\ref{app:t2}, T2.3a]
\label{thm:pathwise}
For arbitrary cross-candidate dependence (including non-Gaussian posteriors) and any single realization of $M \ge 1$ paths, fixed target labels $g_m$, and common output grid $\mathcal{E}_1$ containing the cutoffs:
\begin{enumerate}
  \item \textbf{Deterministic nonnegativity and upper bound:} $0 \le \widehat{I}_{M,Q,\mathcal{E}_1}(x_i, \tau) \le \min\{H(g_J),\, I(u_J; R_{\mathcal{E}_1,\tau}(Z_\tau))\}$ without post-hoc clamping, where $J \sim \mathrm{Unif}\{1,\dots,M\}$ and $u_J = F_{1,i}^{(J)}$.
  \item \textbf{Deterministic cutoff and refinement monotonicity:} For any $\tau_1 < \tau_2$ evaluated on the same paths, target labels, and nested output grid, $\widehat{I}_{M,Q,\mathcal{E}_1}(x_i, \tau_1) \le \widehat{I}_{M,Q,\mathcal{E}_1}(x_i, \tau_2)$ (cost-normalized ratios $\widehat{I}/\bar{C}_1$ remain non-monotone so interior optimal cutoffs can be selected). Refining $Q$ or $\mathcal{E}_1$ never decreases the score.
  \item \textbf{Why target binning is mandatory:} With the same quantized output on both sides, $I(u_J; R_{\mathcal{E}_1,\tau}(Z_\tau)) - \widehat{I}_{M,Q,\mathcal{E}_1}(x_i, \tau) = I(u_J; R_{\mathcal{E}_1,\tau}(Z_\tau) \mid g_J)$, which vanishes iff $u_m$ is constant within every occupied bin. Using raw continuous values $S^{(m)}$ without tie-preserving binning creates singleton bins almost surely and collapses this empirical MES estimator into empirical local BALD $I(u_J; R_{\mathcal{E}_1,\tau}(Z_\tau))$, erasing the global optimality target.
\end{enumerate}
\end{theorem}

\begin{theorem}[Non-Asymptotic Sampling Error and Consistency; Appendix~\ref{app:t2}, T2.3b]
\label{thm:concentration}
Assume i.i.d.\ posterior draws, a fixed measurable target partition $Q$ with $B \ge 2$ bins, and a channel density $k_u(z) = \dd K_\tau(u)/\dd \nu_\tau(z)$ (or a fixed $K$-cell quantized output channel) satisfying $C := \int \sqrt{\E[k_U(z)^2]}\,\dd\nu_\tau(z) < \infty$.
Define $a_M := \frac{1}{2}C\sqrt{B/M}$, $d_\delta := a_M + \sqrt{\log(1/\delta)/(2M)}$, and $L_B(d) := d\log B + h_2(d)$ (binary entropy $h_2$ in nats).
For a Gaussian coordinate $U \sim \cN(\mu, v)$, $C \le 1 + (1 + 2v/\sigma_1^2)^{1/4}$ (and $C \le \sqrt{K}$ on any fixed $K$-cell output grid).
Whenever $d_\delta \le 1/2$, the fixed-partition estimator satisfies
\begin{align}
  \mathbb{P}\!\big(|\widehat{I}_{M,Q} - I(G; Z_\tau)| > 2 L_B(d_\delta)\big) &\le \delta,
  \qquad
  |\E[\widehat{I}_{M,Q}] - I(G; Z_\tau)| \le 2 L_B(a_M), \label{eq:t2_bounds}\\
  \Var(\widehat{I}_{M,Q}) &\le \min\!\big\{4 L_B(d_\delta)^2 + \delta\log^2 B,\; 2M L_B(1/M)^2\big\}.
\end{align}
Along nested generating partitions with $B_M \log^2(e B_M) = o(M)$ (for example, dyadic $B_M \asymp M^{1/3}$), $\widehat{I}_{M, Q_M} \to I(T; Z_\tau)$ almost surely.
\end{theorem}

Theorem~\ref{thm:concentration} analyzes the i.i.d.\ fixed-partition estimator (and its fixed-$K$ quantized counterpart relative to $I(G; R_{\mathcal{E}}(Z_\tau))$).
In our online BO loop, we use stratified mixture draws, data-adaptive equal-rank quantile boundaries ($B=16$), per-winner sub-binning for JES, and sample-range output grids ($K=40$).
Because the generic $\sqrt{K}$ constant is conservative at $M=256$, we verify the finite-sample accuracy of this online implementation directly against independent 1-factor quadrature in Section~\ref{sec:exp_truth}.

\begin{proposition}[Unified Multi-Fidelity Alignment and Zero-Covariance Example; Appendix~\ref{app:t2}, T2.4]
\label{prop:mf_transfer}
Using the same joint draws $(F_0^{(m)}, F_1^{(m)})$ and labels $g_m$ places low- and high-fidelity acquisitions on the exact same optimality target $G = Q(T)$ in nats, avoiding the target distortion of pairwise proxies $\sum_k \mathbb{P}(A=k)I(Y_0; F_{1,k})$.
In a one-point pool ($S = H = R X + \Delta$, $Y_0 = X + \varepsilon_0$) where $X \sim \cN(0, v)$, $R \sim \cN(0, r^2)$, $\Delta \sim \cN(0, d^2)$, and $\varepsilon_0 \sim \cN(0, e^2)$ are mutually independent, centered, non-degenerate Gaussians, we have $\E[H \mid Y_0] = 0$ and $\Cov(Y_0, H) = 0$, yet $\Cov(Y_0^2, H^2) = 2 r^2 v^2 > 0$ and $I(Y_0; S) > 0$ (and $I(Y_0; \ind\{H \le t\}) > 0$ for every $t \neq 0$, though zero at $t=0$).
Sampling from the outer gate mixture $\{(w_q, \mu^{(q)}, \Sigma^{(q)})\}$ therefore retains higher-order dependence that a moment-matched Gaussian approximation erases.
\end{proposition}

\paragraph{Companion worst-case regret analysis.}
To complement the information-score invariants of Theorems~\ref{thm:pathwise}--\ref{thm:concentration} with a finite-budget regret analysis, Appendix~\ref{app:t1} (Proposition~3b) develops a companion policy, \emph{Width-Guarded iCMF-UCB}, under known linear features, bounded truth, constrained Tobit estimation, an observable pre-query certificate rule, and an adaptive width guard $W_{t-1}(k_t) \le G\|X_t\|_{V_{t-1}^{-1}}$.
That analysis quantifies how worst-case Tobit curvature $\kappa_{\min}(\tau) = \sigma_1^{-2} h'((\tau-M)/\sigma_1)$ decays exponentially as $\sigma_1^2\kappa_{\min}(\tau_{\max}) \sim (b/\sqrt{2\pi})e^{-b^2/2}$ when $b = (M - \tau_{\max})/\sigma_1 \to \infty$, and establishes $R_{T(B)} = O(\sqrt{B}\log B)$ and $r_B = O(\log B / \sqrt{B})$ for the companion policy.
Its mathematical invariants are unit-tested, while our empirical evaluation in Section~\ref{sec:exp} focuses on information-theoretic acquisitions and standard \texttt{Tobit-EI/UCB} baselines.

%% file: sec4_experiments.tex
\section{Experiments}
\label{sec:exp}

We evaluate our theoretical findings and unified estimator across four layers:
(1)~independent 1-factor quadrature target audits, coordinate-scaling tests, and an $N=2$ negative control (\S\ref{sec:exp_truth});
(2)~a pure single-fidelity active-cutoff mechanism benchmark with non-ES baselines and clip-zero controls (\S\ref{sec:exp_sf});
(3)~unbiased multi-fidelity reversal benchmarks on disjoint seeds (\S\ref{sec:exp_mf}); and
(4)~a leak-free active right-censored replay on real MIT/Stanford MATR battery lifetime data with a shared fresh-specimen inventory (\S\ref{sec:exp_battery}), complemented by a derived semi-synthetic four-stage (three-input) stress test in Appendix~\ref{app:attia}.

\paragraph{Experimental protocol and statistical testing.}
All sequential benchmarks enforce hard cumulative budgets with zero overshoot and decouple task generation, observation noise, and acquisition streams via \texttt{np.random.SeedSequence} across disjoint seed blocks (Exp~1: \texttt{1000--1039}; Exp~2: \texttt{2000--2029}; MATR: \texttt{3000--3019}; Attia: \texttt{4000--4014}).
Anytime regret curves are strictly causal (deterministic prior recommendation at $B=0$, zero future backfilling).
Query counts report total (initial $+$ adaptive) evaluations, and negativity/monotonicity counts cover feasible actions only (tolerance $-10^{-9}$).
Single-fidelity \texttt{M0} policies incur zero unused initial short runs (\texttt{init\_include\_short=False}).
We reserve ``statistically significant'' for two-sided paired Wilcoxon tests achieving Holm--Bonferroni $p_{\mathrm{Holm}} < 0.05$ within one pre-specified comparison family.
All tables are generated automatically from saved JSON outputs, and all 42 unit tests pass with zero numerical failures across all 2,840 episodes.

\subsection{Target-Matched 1-Factor Gold Audit, Scale Dependence, and $N=2$ Negative Control}
\label{sec:exp_truth}

\begin{figure}[t]
  \centering
  \includegraphics[width=\textwidth]{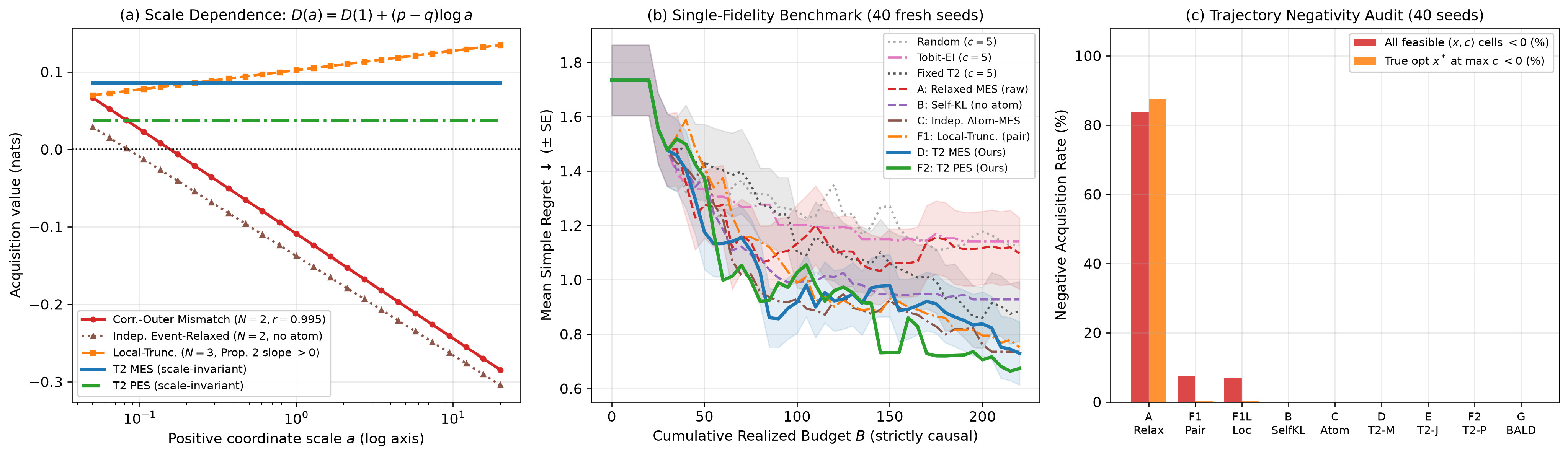}
  \caption{\textbf{(a)}~Empirical verification of Theorem~\ref{thm:scale}: correlated-outer $N=2$ mismatch ($r=0.995$, $-0.10894$\,nats at $a=1$), independent event-relaxed MES ($-0.13761$ at $a=1$), and 3-candidate local truncation ($p>q$ positive slope) all drift linearly in $\log a$, whereas \texttt{T2 MES/PES} are invariant.
  \textbf{(b)}~Strictly causal anytime simple regret ($\pm$ SE bands) in pure single-fidelity BO (40 disjoint seeds, $N=30$, $L^* > c_{\max}=10$).
  \textbf{(c)}~Feasible-cell and true-optimum negativity audit across all 40 seeds.}
  \label{fig:sf_showdown}
\end{figure}

Figure~\ref{fig:sf_showdown}(a) verifies Theorem~\ref{thm:scale} across a $400\times$ positive coordinate rescaling $a \in [0.05, 20]$.
The correlated-outer $N=2$ mismatch ($r=0.995$, $\tau=-2$, $\sigma_1=1$, retaining the exact $1/2$ winner atom) hits $-0.10894$\,nats at $a=1$ and drifts linearly in $\log a$ with slope $p - q = -0.05865$.
Independent event-relaxed MES ($N=2$, no winner atom) drifts lower still ($-0.13761$\,nats at $a=1$).
The 3-candidate local-truncation instance (Proposition~\ref{prop:local_trunc}, $r=0.98, \tau=-1.5$) exhibits the opposite positive slope $p - q > 0$ (remaining positive on $[0.05, 20]$ while inevitably turning negative at sufficiently small $a$).
Both \texttt{T2 MES} and \texttt{T2 PES} stay invariant across all $a$.

Table~\ref{tab:exp3_truth} audits estimation accuracy on an equicorrelated $N=4$ pool ($\mu = [1.2, 1.0, 0.7, 0.3], \tau=0.8, \sigma_1=0.6$) against independent 1-factor numerical quadrature references for all three targets ($S$, $(A,S)$, and $A$; marginal censoring error $< 2\times 10^{-11}$), using equal $M=256$ posterior draws across 20 repetitions.
Comparing each estimator against its own target yields two key results:
(i)~On target $S$ (MES), independent-pool \texttt{A/B/C} degrade sharply as $r \to 1$ ($\mathrm{MAE} = 0.43$--$0.53$\,nats at $r=0.98$, top-1 agreement drops to $0\%$ for \texttt{C}).
By contrast, \texttt{D: T2 MES} stays at $0.022$--$0.036$\,nats ($14\times$--$19\times$ more accurate for $r \ge 0.85$, with $100\%$ decision agreement at $r=0.98$).
(ii)~Our pair-averaged local-truncation baseline \texttt{F1} (which averages $H(Q_{a,s})$ per $(a,s)$ draw) targets the joint quantity $(A,S)$ rather than pure location $A$.
Its large discrepancy against $A$ ($0.235$--$0.464$\,nats for $r \ge 0.5$) is predominantly target mismatch $I(Z_\tau; S \mid A) \ge 0$, whereas against $(A,S)$ it attains $0.018$--$0.036$\,nats (outperforming 4-sub-bin \texttt{E: T2 JES} at $r \ge 0.85$, where coarse sub-binning adds discretization bias).
When properly marginalized over $S \mid A$ to target location $A$, \texttt{F1}$_{\text{loc}}$ reduces error to $0.035$--$0.049$\,nats, while \texttt{F2: T2 PES} achieves $0.004$--$0.014$\,nats ($4\times$--$9\times$ lower MAE than \texttt{F1}$_{\text{loc}}$ for $r \ge 0.5$).

\input{tables/tab_exp3_truth}

\paragraph{Separating finite Monte Carlo mismatch from structural mismatch ($N=2$ negative control).}
Table~\ref{tab:n2_control} evaluates an $N=2$ correlated pool ($\mu=(0,0), r=0.8, \sigma_1=1$) where no omitted third-candidate constraint exists, removing the structural mechanism of Proposition~\ref{prop:local_trunc}.
At $K=64$ Thompson draws, pair-averaged \texttt{F1} still produces $12.0\%$ negative scores at $\tau=-4$ (decaying to $0.0\%$ at $K=1{,}024$).
Location-mixed \texttt{F1}$_{\text{loc}}$ remains $31\%$--$44\%$ negative across $K \le 1{,}024$ because its outer sample variance in $H(\bar{Q}_a)$ exceeds the small true $I(Z_\tau; A)$ under deep censoring.
\texttt{T2 PES} produces exactly $0.0\%$ negative scores even at $K=64$.
Empirical negativity in sampled-optimum local-truncation baselines therefore reflects both structural conditional mismatch (for $N \ge 3$) and finite outer sampling mismatch (even for $N=2$).

\input{tables/tab_n2_control}

\subsection{Pure Single-Fidelity Mechanism Disentanglement (\texttt{A}--\texttt{G} and Non-ES Baselines)}
\label{sec:exp_sf}

To isolate single-fidelity acquisition mechanisms without multi-fidelity confounders, Table~\ref{tab:exp1_sf} and Figure~\ref{fig:sf_showdown}(b--c) compare 14 policies on identical \texttt{M0} Tobit GP surrogates ($N=30$, $d=2$, hard budget $B=220$, active cutoffs $\cC = \{1.5, 3.0, 6.0, 10.0\}$, fixed $c=5$, 40 fresh seeds \texttt{1000--1039}, 560 episodes, 0 failures), including cutoff-blind non-ES baselines (\texttt{Random}, \texttt{Tobit-EI}, \texttt{Tobit-UCB}) and post-hoc clipped \texttt{A\_relaxed\_clip0}.

\input{tables/tab_exp1_sf}

Four empirical findings emerge:
\begin{enumerate}
  \item \textbf{Consistent entropy search beats cutoff-blind non-ES baselines.}
  Within the pre-specified 12-comparison Holm family against \texttt{D: T2 MES} ($0.7296 \pm 0.1164$, highest Top-1 $17.5\%$, $0\%$ negatives, $0$ monotonicity violations; excluding clip-0, which matches raw \texttt{A} identically on all 40 seeds and is reported as a decision-equivalence check), \texttt{D} achieves Holm-significant reductions over \texttt{Random} ($1.1273$, $p_{\mathrm{Holm}}=0.0406$) and \texttt{Tobit-EI} ($1.1414$, $p_{\mathrm{Holm}}=0.0406$), and lowers mean regret relative to \texttt{Tobit-UCB} ($1.0733$, $p_{\mathrm{raw}}=0.0050$, $p_{\mathrm{Holm}}=0.0503$).
  Relative to the same \texttt{T2 MES} policy at a fixed cutoff (\texttt{M0\_fixed}, $0.8847$), active cutoff selection gives a directional reduction ($\Delta = -0.1552$, $p_{\mathrm{raw}}=0.1438$, $p_{\mathrm{Holm}}=1.000$).
  Most of the improvement over \texttt{Tobit-EI} comes from replacing EI with \texttt{T2 MES} even at a fixed cutoff (\texttt{M0\_fixed} minus \texttt{Tobit-EI} $= -0.2567$, $p_{\mathrm{raw}}=0.0293$, post hoc; in the \texttt{Tobit-EI} reference family of Table~\ref{tab:tobit_ei_family}, all four \texttt{T2} single-fidelity variants achieve $p_{\mathrm{Holm}} \le 0.0293$).
  \texttt{F2: T2 PES} attains the lowest mean regret overall ($0.6738 \pm 0.1079$, $0\%$ negatives, $0$ violations).
  \item \textbf{Post-hoc clamping to zero fails to improve final regret.}
  \texttt{A: Relaxed MES} turns negative on $83.8\%$ of feasible $(x,c)$ cells, $87.6\%$ of true-optimum evaluations, and $98.1\%$ of posterior-top-1 diagnostic evaluations at the longest feasible cutoff, with $42{,}453$ monotonicity violations.
  Clamping negative scores to zero (\texttt{A\_relaxed\_clip0}) produced the exact same final regret on all 40/40 seeds ($1.0969 \pm 0.1309$).
  \item \textbf{Mechanism steps (\texttt{A$\to$B$\to$C}) and single-fidelity \texttt{D} vs.\ \texttt{C} parity.}
  On identical $40\times 48$ grids, adding self-KL (\texttt{A$\to$B}: $1.0969 \to 0.9277$, $p_{\mathrm{raw}}=0.0696$) and adding the winner atom (\texttt{B$\to$C}: $0.9277 \to 0.7356$, $p_{\mathrm{raw}}=0.0479$) both reduce mean regret directionally (2-step Holm $p_{\mathrm{Holm}}=0.0958$).
  Correlated \texttt{D: T2 MES} ($0.7296$) and independent winner-aware \texttt{C: Indep.\ Atom} ($0.7356$) perform equivalently in single-fidelity BO ($\Delta = +0.0060$, 95\% CI $[-0.246, +0.246]$, 19W/5T/16L, $p=0.8779$).
  \item \textbf{Consistent-Gaussian local-truncation baselines still exhibit trajectory violations.}
  Both \texttt{F1} (pair-averaged, $0.7517$) and \texttt{F1}$_{\text{loc}}$ (location-mixed, $0.7580$) attain competitive single-fidelity regret while still producing $6.9\%$--$7.4\%$ negative cells ($\min = -0.0922$\,nats) and $7{,}828$--$11{,}063$ monotonicity violations.
\end{enumerate}

\subsection{Multi-Fidelity Unbiased Reversals (Disjoint Seeds and Exact Mixture Cost)}
\label{sec:exp_mf}

\begin{figure}[t]
  \centering
  \includegraphics[width=\textwidth]{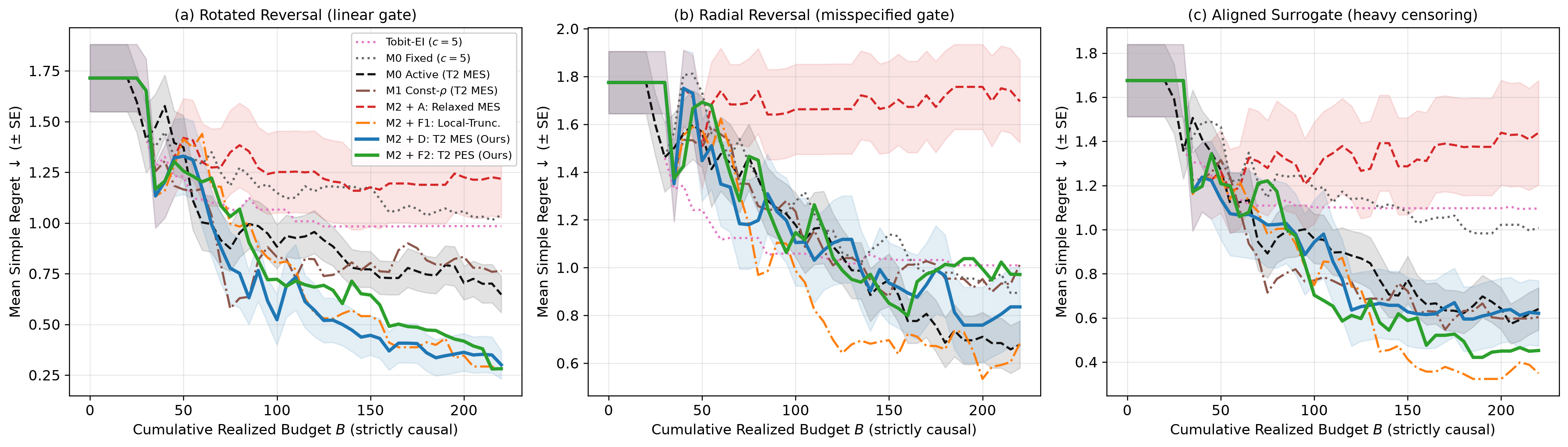}
  \caption{Strictly causal multi-fidelity anytime regret ($\pm$ SE bands) across three heavy-censoring scenarios on 30 disjoint fresh seeds (\texttt{2000--2029}, blind \texttt{linear\_all} gate). Unified \texttt{T2} delivers strong Holm-verified gains on \texttt{rotated\_reversal} while delineating the linear-gate misspecification boundary on nonlinear \texttt{radial\_reversal}.}
  \label{fig:mf_reversals}
\end{figure}

Table~\ref{tab:exp2_mf} and Figure~\ref{fig:mf_reversals} evaluate 14 policies across 30 disjoint fresh seeds (\texttt{2000--2029}, 1,260 episodes, 0 failures) on three heavy-censoring scenarios using the unbiased \texttt{linear\_all} gate basis, exact mixture expected cost, zero unused short runs for \texttt{M0}, and consistent-Gaussian \texttt{F1} baselines.

\input{tables/tab_exp2_mf}

Three multi-fidelity findings stand out:
\begin{itemize}
  \item \textbf{Independent-pool \texttt{M2+A/B/C} collapse in multi-fidelity BO.}
  Even with identical \texttt{T2.4} short-run scores, misestimating correlated $m=1$ information causes \texttt{M2+A/B/C} to spend nearly the entire budget on short runs ($S_{\mathrm{tot}} \approx 73$--$77$, adaptive $L \le 1.0$).
  This yields severe regret ($0.83$--$1.75$) and $71.8\%$--$72.8\%$ negative cells for \texttt{M2+A} ($192{,}003$ monotonicity violations).
  \item \textbf{Strong Holm-verified gains on \texttt{rotated\_reversal}.}
  When the linear gate captures the random-angle reversal boundary, \texttt{M2+D: T2 MES} ($0.3008 \pm 0.0697$) achieves \textbf{Holm-adjusted significance against all eight non-ES, single-fidelity, constant-$\rho$, and independent-pool baselines}: \texttt{Random} ($1.1017, p_{\mathrm{Holm}}=0.0001$), \texttt{Tobit-EI} ($0.9844, p_{\mathrm{Holm}}=0.0001$), \texttt{M0\_fixed} ($1.0400, p_{\mathrm{Holm}}=0.0001$), \texttt{M0\_active} ($0.6471, p_{\mathrm{Holm}}=0.0234$), \texttt{M1\_active} ($0.7635, p_{\mathrm{Holm}}=0.0169$), \texttt{M2+A} ($1.2176, p_{\mathrm{Holm}}=0.0001$), \texttt{M2+B} ($1.1896, p_{\mathrm{Holm}}=0.0001$), and \texttt{M2+C} ($0.8328, p_{\mathrm{Holm}}=0.0105$).
  Consistent \texttt{M2+E} ($0.2956$), \texttt{M2+F2} ($0.2815$), and fixed-Gaussian \texttt{M2+F1} ($0.2775$; $6.8\%$ negative cells and $17{,}282$ violations here, $6.5\%$ and $50{,}851$ pooled over all three scenarios) perform comparably.
  In the cross-setting \texttt{Tobit-EI} reference family (Table~\ref{tab:tobit_ei_family}), every synthetic scenario shows Holm-significant \texttt{T2} gains over \texttt{Tobit-EI}: \texttt{M2+D/E/F2} on \texttt{rotated\_reversal} ($p_{\mathrm{Holm}}<0.0001$), \texttt{M0\_active} on \texttt{radial\_reversal} ($p_{\mathrm{Holm}}=0.0480$), and all five \texttt{T2} policies on \texttt{aligned\_hc} ($p_{\mathrm{Holm}} \le 0.0187$).
  \item \textbf{Gate misspecification boundary and aligned-regime gains.}
  On nonlinear \texttt{radial\_reversal}, single-fidelity \texttt{M0\_active} ($0.6780$) achieves the lowest regret because the linear gate is misspecified for a radial boundary; \texttt{M2+D} ($0.8356$) still Holm-significantly outperforms \texttt{M2+A/B} ($p_{\mathrm{Holm}} \le 0.0036$) and performs comparably to \texttt{M2+F1} ($0.6839, p=0.7285$).
  On \texttt{aligned\_hc}, \texttt{M2+E: T2 JES} ($0.3083 \pm 0.0940$) achieves the lowest mean regret overall with $0\%$ negatives, while \texttt{M2+D} ($0.6207$) Holm-significantly beats \texttt{M2+A} ($1.4392, p_{\mathrm{Holm}}=0.0122$).
\end{itemize}

\subsection{Real Commercial Battery Audit and Leak-Free Fast-Charging Replay}
\label{sec:exp_battery}

\begin{figure}[t]
  \centering
  \includegraphics[width=\textwidth]{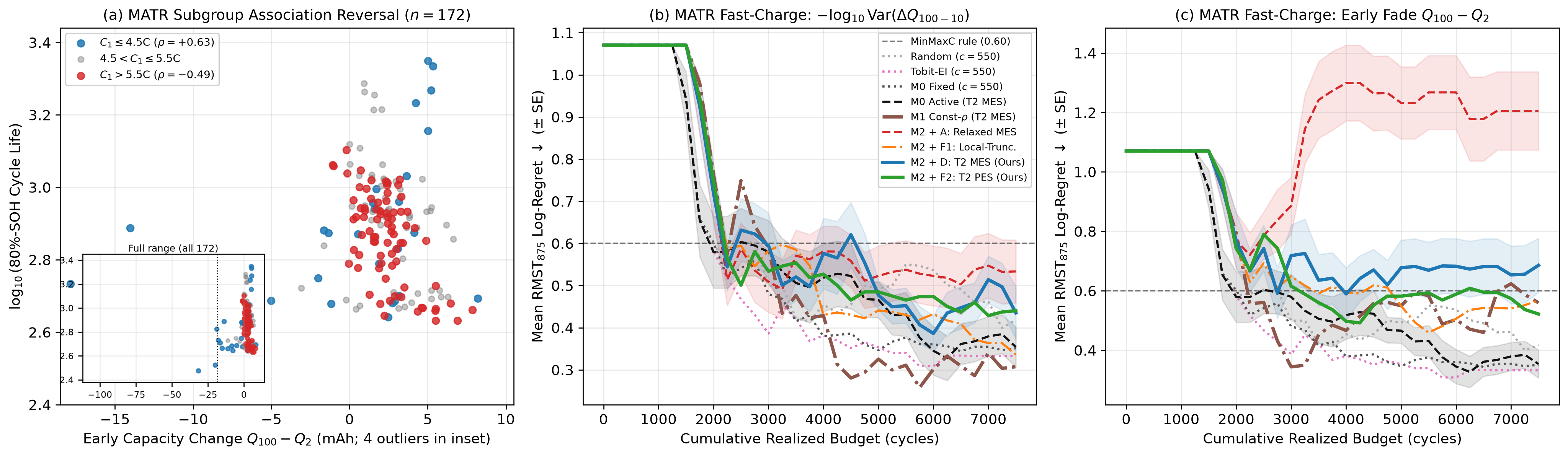}
  \caption{\textbf{(a)}~Observed subgroup association reversal in $Q_{100}-Q_2$ across $n=172$ finished MATR cells, with full-range inset displaying all 4 low-fade outliers ($-103.7, -31.6, -20.1, -18.8$\,mAh).
  \textbf{(b--c)}~Leak-free fast-charging replay ($t_{\mathrm{charge}} \le 11.0$\,min, $N=56$, $98$ cells, single shared fresh-specimen inventory, exact $\mathrm{RMST}_{875}$ regret $\pm$ SE, 20 seeds). Dashed line marks zero-experiment \texttt{MinMaxC} ($0.6004$).}
  \label{fig:battery}
\end{figure}

We audited all 180 commercial LFP/graphite 18650 cells across the four public MIT/Stanford MATR HDF5 batches~\citep{severson2019battery,attia2020battery} ($10.37$\,GiB).
We stitched the 5 documented Batch~1$\to$2 continuation cells, excluded 1 documented faulty channel (\texttt{2018-04-12\_c37}), and verified policy strings against raw cycle current traces (correcting the missing unit in \texttt{2017-06-30\_c12}, \texttt{4C(31\%)-5}, to $C_2 = 5.0$\,C).
Two empirical observations motivate right-censored multi-fidelity modeling:
\begin{enumerate}
  \item \textbf{Natural right-censoring in recorded endurance tests.}
  Under the Arbin 80\%-SOH stop criterion ($Q_{\mathrm{end}} \le 0.885$\,Ah; 84 of the 172 finished cells across all four batches---and 56 of the 98 cells in the fast-charging replay pool, 31 stopping before 875 cycles---follow the \texttt{LoadData.m} $\mathrm{max\_cycle}+1$ stop convention when halting just above $0.880$\,Ah), we identify \textbf{7 naturally right-censored cells} ($Q_{\mathrm{end}} > 0.885$\,Ah; documented as removable in \texttt{severson\_LoadData.m}).
  All seven have follow-up $\ge 878$ cycles, including two of the longest recorded follow-ups in the dataset (\texttt{2018-04-12\_c23/c32}, \texttt{4.8C(80\%)-4.8C}, halting at $2{,}189$ and $2{,}237$ cycles with $0.937$--$0.974$\,Ah remaining).
  \item \textbf{Observed subgroup association reversal in early capacity fade.}
  Across all $n=172$ finished cells across four batches, $-\log_{10}\Var(\Delta Q_{100-10})$ exhibits strong positive Spearman correlation ($\rho = +0.853$; $+0.908$ across Batches~1--3, $n=127$).
  By contrast, early capacity change $Q_{100}-Q_2$ shows near-zero global correlation ($\rho = -0.069$) yet opposite subgroup associations across $C_1$ (Figure~\ref{fig:battery}a): $\rho = +0.632$ for $C_1 \le 4.5$C ($n=35$) versus $\rho = -0.486$ for $C_1 > 5.5$C ($n=80$; $+0.614$ vs.\ $-0.613$ on Batches~1--3, $n=127$).
  Because batch structure and protocol replication may confound subgroup associations, this constitutes an observed association reversal rather than proof of a universal physical law.
\end{enumerate}

\paragraph{Leak-free fast-charging benchmark design.}
On the unconstrained 69-protocol Batches~1--3 pool, a zero-experiment heuristic $\arg\min_i \max(C_{1,i}, C_{2,i})$ trivially selects the slowest charging protocol (\texttt{3.6C(80\%)-3.6C}, $13.34$\,min charge time).
We therefore impose the physical 10-minute fast-charging specification ($t_{\mathrm{charge}} \le 11.0$\,min), yielding $N=56$ protocols backed by $98$ physical cells (39 protocols with $n=1$ cell, 11 with $n=2$, 6 with $n \ge 3$).
To avoid complete-case bias and retain the two naturally censored cells inside this 98-cell fast-charging pool (both in protocol \texttt{5.4C(50\%)-3.6C}, censored at 901 and 896 cycles), we evaluate every policy on the exact identifiable Restricted Mean Log-Lifetime up to $T_{\mathrm{eval}} = 875$ cycles,
$\mathrm{RMST}_{875}(x) := n_x^{-1}\sum_{j=1}^{n_x} \log\min(L_{x,j}, 875)$,
which is known exactly for every cell with zero censoring ambiguity (reported cycle gaps measure geometric-mean differences $\exp(\mathrm{RMST}_{875}^*) - \exp(\mathrm{RMST}_{875}(\hat{x}))$; within the active replay itself, censoring is driven predominantly by chosen cutoffs rather than natural stops).
All inputs, log-lifetimes (centered at fixed a priori $\log 500$), and early surrogates use fixed a priori physical scales (zero full-pool peeking).
Every physical cell is drawn from a single shared fresh-specimen inventory and consumed at most once across both $m=0$ and $m=1$ (asserted zero cross-fidelity reuse), under hard budget $B = 7{,}500$ cycles, cutoffs $\{250, 450, 750, 1100\}$ cycles (fixed $550$), $\lambda_0=100$, $\lambda_{\mathrm{fix}}=50$, $\lambda_{\mathrm{run}}=1$, and 20 seeds (\texttt{3000--3019}, 600 episodes, 0 failures).

\input{tables/tab_exp4_battery}

Table~\ref{tab:exp4_battery} and Figure~\ref{fig:battery}(b--c) provide a real-world stress test:
\begin{itemize}
  \item \textbf{Fast-charging constraint defeats \texttt{MinMaxC}, and real-data negativity persists.}
  Under $t_{\mathrm{charge}} \le 11.0$\,min, zero-experiment \texttt{MinMaxC} selects \texttt{3.6C(2\%)-4.85C} ($\mathrm{RMST}_{875} = 480.0$ vs.\ $875.0$ cycles; regret $0.6004$, $0\%$ Top-5), which every single-fidelity and parsimonious multi-fidelity BO policy outperforms.
  On real battery curves, \texttt{M2+A: Relaxed MES} still produces $63.4\%$--$66.6\%$ negative cells ($>25{,}000$ monotonicity violations), and consistent-Gaussian \texttt{M2+F1} and \texttt{M2+F1}$_{\text{loc}}$ still produce $3.7\%$--$6.0\%$ negative cells ($12{,}355$--$17{,}496$ violations).
  All \texttt{T2} variants achieve $0.0\%$ negatives and $0$ violations.
  \item \textbf{Parsimonious constant-$\rho$ transfer leads on \texttt{dQVar}, while 4-parameter gates incur scarce-sample variance.}
  On \texttt{MATR\_FastCharge\_dQVar}, parsimonious \texttt{M1\_active + T2 MES} achieves the lowest mean regret ($0.3074 \pm 0.0583$, $210.9$\,cycle gap, $30.1$ total short / $7.8$ total long fresh cells), ahead of \texttt{Tobit-EI} ($0.3329$, $p_{\mathrm{raw}}=0.42$), \texttt{Tobit-UCB} ($0.3498$), \texttt{M0} ($0.351$--$0.354$), and \texttt{Random} ($0.4180$).
  Across all four battery settings (both MATR surrogates here and both Attia regimes in Appendix~\ref{app:attia}; Table~\ref{tab:tobit_ei_family}), 20 MATR seeds and 15 Attia seeds leave head-to-head differences between top \texttt{T2} policies and fixed-cutoff \texttt{Tobit-EI} underpowered for Holm significance.
  On noisy \texttt{EarlyFade}, because 39/56 protocols have only one physical cell in the shared inventory and fitting a 4-parameter linear gate (\texttt{M2}) from $\approx 9.8$ censored long runs introduces high estimation variance, \texttt{M2} exhibits negative search return: \texttt{M2+D} and \texttt{M2+F2} stay above \texttt{Random} at \textbf{100\%} of second-half budget checkpoints (second-half mean regret $0.662$ and $0.563$ vs.\ \texttt{Random} $0.476$ and \texttt{Tobit-EI} $0.343$).
  In that regime, \texttt{Tobit-EI} significantly beats \texttt{M2+D} ($p_{\mathrm{Holm}}=0.0035$ in the \texttt{M2+D} family; $p_{\mathrm{Holm}}=0.0012$ in the \texttt{Tobit-EI} family), while \texttt{M2+D} ($0.6861$) still significantly beats independent-pool \texttt{M2+A/B/C} ($1.206$--$1.229$, $p_{\mathrm{Holm}}=0.0477$).
  Appendix~\ref{app:attia} reports the same pattern on the derived semi-synthetic four-stage (three-input) \citet{attia2020battery} response surface, where \texttt{M1\_active + T2 MES} again achieves the lowest mean regret across both regimes ($86.7\%$ and $53.3\%$ Top-5) while 4-parameter \texttt{M2} gates incur higher variance than \texttt{Random}.
\end{itemize}

%% file: tables/tab_exp3_truth.tex
\begin{table}[t]
\centering
\caption{Target-matched small-pool ($N=4$, $\tau=0.8$, $\sigma_1=0.6$) MAE (nats) relative to independent 1-factor numerical quadrature gold references for all three targets ($S$, $(A,S)$, and $A$; marginal check error $<2\times 10^{-11}$). All sample-based methods use equal $M=256$ paths across $20$ independent repetitions (mean $\pm$ SD). Comparing each estimator strictly against its \emph{own} target separates target mismatch from approximation error: pair-averaged \texttt{F1} incurs large error against $A$ ($0.235$--$0.464$\,nats at $r\ge 0.5$) largely because it targets $(A,S)$, while location-mixed \texttt{F1}$_{\text{loc}}$ still incurs residual local-truncation error as $r\to 1$.}
\label{tab:exp3_truth}
\scriptsize\setlength{\tabcolsep}{3.0pt}
\begin{tabular}{@{}rcccc|cc|cc@{}}
\toprule
& \multicolumn{4}{c|}{Target $S$ (MES)} & \multicolumn{2}{c|}{Target $(A,S)$ (JES)} & \multicolumn{2}{c@{}}{Target $A$ (PES)} \\
Corr.\ $r$ & \texttt{A} Relax & \texttt{B} SelfKL & \texttt{C} Atom & \textbf{\texttt{D} T2-MES} & \texttt{F1} Pair & \textbf{\texttt{E} T2-JES} & \texttt{F1}$_{\text{loc}}$ & \textbf{\texttt{F2} T2-PES} \\
\midrule
0.00 & 0.1026 & 0.0060 & 0.0000 & 0.0361$\pm$0.0057 & 0.0211$\pm$0.0094 & 0.0172$\pm$0.0065 & 0.0224$\pm$0.0086 & 0.0144$\pm$0.0056 \\
0.50 & 0.2391 & 0.1410 & 0.1365 & 0.0231$\pm$0.0103 & 0.0357$\pm$0.0113 & 0.0289$\pm$0.0105 & 0.0485$\pm$0.0177 & 0.0107$\pm$0.0039 \\
0.85 & 0.4215 & 0.3234 & 0.3188 & 0.0224$\pm$0.0116 & 0.0228$\pm$0.0099 & 0.0642$\pm$0.0210 & 0.0399$\pm$0.0200 & 0.0080$\pm$0.0037 \\
0.98 & 0.5333 & 0.4351 & 0.4306 & 0.0284$\pm$0.0200 & 0.0177$\pm$0.0112 & 0.0927$\pm$0.0210 & 0.0348$\pm$0.0241 & 0.0040$\pm$0.0027 \\
\bottomrule
\end{tabular}
\end{table}

%% file: tables/tab_n2_control.tex
\begin{table}[t]
\centering
\caption{Negative control ($N=2$, $\mu=(0,0)$, $r=0.8$, $\sigma_1=1.0$, 150 repetitions $\times$ 2 queries $= 300$ evaluations per row). With $N=2$ there is \emph{no} omitted third-candidate constraint, isolating finite outer Monte Carlo sampling mismatch from structural conditional mismatch. Both \texttt{F1} variants still produce negative scores at $K=64$: for the pair-averaged variant both the rate and the magnitude fade as $K$ grows, whereas for the location-mixed variant the rate persists while the magnitude shrinks as $K^{-1/2}$, consistent with residual outer-sampling variance; \texttt{T2} remains $0.0\%$ negative even at $K=64$.}
\label{tab:n2_control}
\footnotesize\setlength{\tabcolsep}{5pt}
\begin{tabular}{@{}rrcccccc@{}}
\toprule
$\tau$ & $K$ & \texttt{F1} Pair Neg.\% & \texttt{F1} Pair $\min$ & \texttt{F1}$_{\text{loc}}$ Neg.\% & \texttt{F1}$_{\text{loc}}$ $\min$ & \textbf{\texttt{T2} PES Neg.\%} & \textbf{\texttt{T2} PES $\min$} \\
\midrule
-4.0 & 64 & 12.0\% & -0.0163 & 31.3\% & -0.0351 & \textbf{0.0\%} & +0.0000 \\
-4.0 & 256 & 2.3\% & -0.0045 & 39.0\% & -0.0178 & \textbf{0.0\%} & +0.0000 \\
-4.0 & 1024 & 0.0\% & +0.0010 & 41.3\% & -0.0066 & \textbf{0.0\%} & +0.0000 \\
-3.0 & 64 & 3.7\% & -0.0286 & 33.7\% & -0.0870 & \textbf{0.0\%} & +0.0000 \\
-3.0 & 256 & 0.3\% & -0.0000 & 43.7\% & -0.0370 & \textbf{0.0\%} & +0.0000 \\
-3.0 & 1024 & 0.0\% & +0.0159 & 36.0\% & -0.0180 & \textbf{0.0\%} & +0.0003 \\
\bottomrule
\end{tabular}
\end{table}

%% file: tables/tab_exp1_sf.tex
\begin{table}[t]
\centering
\caption{Pure single-fidelity active-cutoff benchmark (\texttt{M0}, 40 fresh seeds \texttt{1000--1039}, heavy censoring $L^*>c_{\max}=10$, zero $m=0$ runs, 0 failures). All ES methods share identical posteriors, budgets, and costs; \texttt{A/B/C} share identical $40\times 48$ grids. $L_{\text{tot}}$ includes 3 initial long runs. Paired Wilcoxon $p_{\text{raw}}$ and Holm-adjusted $p_{\text{Holm}}$ are computed within the single pre-specified 12-comparison family against \texttt{D: T2 MES} ($^\dagger$\texttt{A} clip-0 reproduces raw \texttt{A} identically on all 40/40 seeds and is reported as a decision-equivalence check rather than counted in the Holm family).}
\label{tab:exp1_sf}
\scriptsize\setlength{\tabcolsep}{3.4pt}
\begin{tabular}{@{}lrrrrrrrr@{}}
\toprule
Method (identical \texttt{M0} GP) & Mean $\pm$ SE $\downarrow$ & Med.\ $\downarrow$ & Top-1 & $L_{\text{tot}}$ & Neg.\ Cells & Mono.\ Viol.\ & $p_{\text{raw}}$ & $p_{\text{Holm}}$ \\
\midrule
\texttt{Random} ($c=5$) & $1.1273 \pm 0.1302$ & 1.1072 & 5.0\% & 24.6 & 0.0\% & 0 & 0.0034 & \textbf{0.0406} \\
\texttt{Tobit-EI} ($c=5$) & $1.1414 \pm 0.1216$ & 1.1314 & 7.5\% & 24.0 & 0.0\% & 0 & 0.0037 & \textbf{0.0406} \\
\texttt{Tobit-UCB} ($c=5$) & $1.0733 \pm 0.1103$ & 1.0505 & 2.5\% & 24.1 & 0.0\% & 0 & 0.0050 & 0.0503 \\
\texttt{M0\_fixed} (T2, $c=5$) & $0.8847 \pm 0.1100$ & 0.8351 & 10.0\% & 24.4 & 0.0\% & 0 & 0.1438 & 1.0000 \\
\texttt{A}: Relaxed MES (raw) & $1.0969 \pm 0.1309$ & 0.9791 & 5.0\% & 21.1 & \textbf{83.8\%} & \textbf{42,453} & 0.0169 & 0.1523 \\
\texttt{A}: Relaxed MES (clip-0)$^\dagger$ & $1.0969 \pm 0.1309$ & 0.9791 & 5.0\% & 21.1 & \textbf{83.8\%} & \textbf{42,453} & equiv. & --- \\
\texttt{B}: Self-KL (no atom) & $0.9277 \pm 0.1064$ & 0.8023 & 2.5\% & 17.2 & 0.0\% & 0 & 0.1736 & 1.0000 \\
\texttt{C}: Indep.\ Atom-MES & $0.7356 \pm 0.1035$ & 0.6662 & 12.5\% & 17.6 & 0.0\% & 0 & 0.8779 & 1.0000 \\
\textbf{\texttt{D}: T2 MES ($S$)} & $0.7296 \pm 0.1164$ & 0.4590 & 17.5\% & 19.1 & 0.0\% & 0 & --- & --- \\
\texttt{E}: T2 JES ($(A,S)$) & $0.7370 \pm 0.1263$ & 0.4693 & 15.0\% & 18.9 & 0.0\% & 0 & 0.9321 & 1.0000 \\
\texttt{F1}: Local-Trunc.\ (pair) & $0.7517 \pm 0.1137$ & 0.5607 & 10.0\% & 20.5 & \textbf{7.4\%} & \textbf{7,828} & 0.7457 & 1.0000 \\
\texttt{F1}$_{\text{loc}}$: Local-Trunc.\ ($A$) & $0.7580 \pm 0.1021$ & 0.5800 & 7.5\% & 22.2 & \textbf{6.9\%} & \textbf{11,063} & 0.8544 & 1.0000 \\
\texttt{F2}: T2 PES ($A$) & $\mathbf{0.6738 \pm 0.1079}$ & 0.4570 & 7.5\% & 18.8 & 0.0\% & 0 & 0.6710 & 1.0000 \\
\texttt{G}: Censored BALD ($f_i$) & $0.8502 \pm 0.1232$ & 0.5505 & 15.0\% & 21.2 & 0.0\% & 0 & 0.2914 & 1.0000 \\
\bottomrule
\end{tabular}
\end{table}

%% file: tables/tab_exp2_mf.tex
\begin{table}[t]
\centering
\caption{Multi-fidelity heavy-censoring benchmarks (30 completely disjoint fresh seeds \texttt{2000--2029} $\times$ 3 scenarios, blind \texttt{linear\_all} gate, exact mixture expected cost, zero wasted initial short runs for \texttt{M0}, 0 failures). Mean final simple regret $\pm$ SE ($\downarrow$), total (initial $+$ adaptive) query counts $S_{\text{tot}}/L_{\text{tot}}$, pooled feasible negative-cell rate, and total monotonicity violations across all 3 scenarios.}
\label{tab:exp2_mf}
\scriptsize\setlength{\tabcolsep}{3.0pt}
\begin{tabular}{@{}lcccccc@{}}
\toprule
Method & \texttt{rotated\_rev.} & \texttt{radial\_rev.} & \texttt{aligned\_hc} & Total $S/L$ & Neg.\ Cells & Mono.\ Viol.\ \\
\midrule
\texttt{Random} ($c=5$) & $1.1017 \pm 0.1209$ & $1.1930 \pm 0.1422$ & $1.0686 \pm 0.1423$ & 0.0 / 24.6 & 0.0\% & 0 \\
\texttt{Tobit-EI} ($c=5$) & $0.9844 \pm 0.1127$ & $1.0094 \pm 0.1013$ & $1.0949 \pm 0.1242$ & 0.0 / 24.0 & 0.0\% & 0 \\
\texttt{M0\_fixed} ($c=5$) & $1.0400 \pm 0.1237$ & $0.8941 \pm 0.1201$ & $1.0078 \pm 0.1061$ & 0.0 / 24.4 & 0.0\% & 0 \\
\texttt{M0\_active} (T2 MES) & $0.6471 \pm 0.0893$ & $\mathbf{0.6780 \pm 0.0989}$ & $0.6406 \pm 0.0954$ & 0.0 / 19.3 & 0.0\% & 0 \\
\texttt{M1\_active} (T2 MES) & $0.7635 \pm 0.1265$ & $1.0140 \pm 0.1522$ & $0.6033 \pm 0.0972$ & 39.3 / 10.9 & 0.0\% & 0 \\
\midrule
\texttt{M2+A}: Relaxed MES & $1.2176 \pm 0.1911$ & $1.6958 \pm 0.1734$ & $1.4392 \pm 0.2363$ & 76.7 / 3.1 & \textbf{72.5\%} & \textbf{192,003} \\
\texttt{M2+B}: Self-KL & $1.1896 \pm 0.1898$ & $1.7459 \pm 0.1773$ & $1.2804 \pm 0.2229$ & 76.7 / 3.1 & 0.0\% & 0 \\
\texttt{M2+C}: Indep.\ Atom & $0.8328 \pm 0.1772$ & $1.1086 \pm 0.1602$ & $0.9475 \pm 0.1957$ & 73.2 / 3.8 & 0.0\% & 0 \\
\textbf{\texttt{M2+D}: T2 MES} & $0.3008 \pm 0.0697$ & $0.8356 \pm 0.1647$ & $0.6207 \pm 0.1481$ & 36.6 / 12.1 & 0.0\% & 0 \\
\textbf{\texttt{M2+E}: T2 JES} & $0.2956 \pm 0.0787$ & $0.9054 \pm 0.1700$ & $\mathbf{0.3083 \pm 0.0940}$ & 35.1 / 12.5 & 0.0\% & 0 \\
\texttt{M2+F1}: Local-Trunc.\ (pair) & $\mathbf{0.2775 \pm 0.0776}$ & $0.6839 \pm 0.1697$ & $0.3492 \pm 0.1059$ & 28.8 / 14.6 & \textbf{6.5\%} & \textbf{50,851} \\
\texttt{M2+F1}$_{\text{loc}}$: Local-Trunc.\ ($A$) & $0.3493 \pm 0.1005$ & $0.6990 \pm 0.1644$ & $0.4241 \pm 0.1464$ & 23.6 / 17.1 & \textbf{8.2\%} & \textbf{57,919} \\
\textbf{\texttt{M2+F2}: T2 PES} & $0.2815 \pm 0.0723$ & $0.9711 \pm 0.1688$ & $0.4523 \pm 0.1113$ & 32.4 / 13.0 & 0.0\% & 0 \\
\texttt{M2+G}: C-BALD & $0.3995 \pm 0.1218$ & $0.8889 \pm 0.1641$ & $0.4461 \pm 0.1072$ & 8.4 / 20.3 & 0.0\% & 0 \\
\bottomrule
\end{tabular}
\end{table}

%% file: tables/tab_exp4_battery.tex
\begin{table}[t]
\centering
\caption{Real MIT/Stanford MATR fast-charging replay ($t_{\text{charge}} \le 11.0$\,min, $N=56$ protocols, $98$ physical cells, retaining all naturally right-censored cells in the pool, exact identifiable $\mathrm{RMST}_{875}$ ground truth, single shared fresh-specimen inventory with zero cross-fidelity reuse, fixed a priori scales, $B=7{,}500$ cycles, 20 seeds, 0 failures). Mean $\mathrm{RMST}_{875}$ log-regret $\pm$ SE ($\downarrow$), Top-5 hit rate, total (init$+$adapt) $S/L$, and feasible negative-cell rate / monotonicity violations. Zero-experiment \texttt{MinMaxC} fails on this constrained pool (\texttt{3.6C(2\%)-4.85C}; $\mathrm{RMST}_{875} = 480.0$ vs.\ $875.0$ cycles; log-regret $0.6004$, $0\%$ Top-5).}
\label{tab:exp4_battery}
\scriptsize\setlength{\tabcolsep}{2.6pt}
\begin{tabular}{@{}lrrrrrr@{}}
\toprule
& \multicolumn{3}{c}{\texttt{MATR\_FastCharge\_dQVar}} & \multicolumn{3}{c}{\texttt{MATR\_FastCharge\_EarlyFade}} \\
\cmidrule(lr){2-4} \cmidrule(lr){5-7}
Method & $\mathrm{RMST}_{875}$ Reg.\ $\pm$ SE & Top-5 ($S/L$) & Neg.\% / MV & $\mathrm{RMST}_{875}$ Reg.\ $\pm$ SE & Top-5 & Neg.\% / MV \\
\midrule
\texttt{MinMaxC} (0 runs) & $0.6004$ (det.) & 0.0\% (0/0) & --- & $0.6004$ (det.) & 0.0\% & --- \\
\texttt{Random} ($c=550$) & $0.4180 \pm 0.0495$ & 5\% (0.0/13.1) & 0.0\% / 0 & $0.4180 \pm 0.0495$ & 5\% & 0.0\% / 0 \\
\texttt{Tobit-EI} ($c=550$) & $0.3329 \pm 0.0188$ & 5\% (0.0/13.0) & 0.0\% / 0 & $\mathbf{0.3329 \pm 0.0188}$ & 5\% & 0.0\% / 0 \\
\texttt{Tobit-UCB} ($c=550$) & $0.3498 \pm 0.0130$ & 0\% (0.0/13.2) & 0.0\% / 0 & $0.3498 \pm 0.0130$ & 0\% & 0.0\% / 0 \\
\texttt{M0\_fixed} ($c=550$) & $0.3511 \pm 0.0275$ & 0\% (0.0/13.6) & 0.0\% / 0 & $0.3511 \pm 0.0275$ & 0\% & 0.0\% / 0 \\
\texttt{M0\_active} (T2 MES) & $0.3542 \pm 0.0472$ & 5\% (0.0/15.2) & 0.0\% / 0 & $0.3542 \pm 0.0472$ & 5\% & 0.0\% / 0 \\
\texttt{M1\_active} (T2 MES) & $\mathbf{0.3074 \pm 0.0583}$ & 10\% (30.1/7.8) & 0.0\% / 0 & $0.5598 \pm 0.0744$ & 0\% & 0.0\% / 0 \\
\midrule
\texttt{M2+A}: Relaxed MES & $0.5335 \pm 0.0746$ & 0\% (58.5/3.0) & \textbf{66.6\% / 25,720} & $1.2055 \pm 0.1318$ & 0\% & \textbf{63.4\% / 25,375} \\
\texttt{M2+B}: Self-KL & $0.5335 \pm 0.0746$ & 0\% (58.5/3.0) & 0.0\% / 0 & $1.2055 \pm 0.1318$ & 0\% & 0.0\% / 0 \\
\texttt{M2+C}: Indep.\ Atom & $0.5335 \pm 0.0746$ & 0\% (58.5/3.0) & 0.0\% / 0 & $1.2291 \pm 0.1281$ & 0\% & 0.0\% / 0 \\
\textbf{\texttt{M2+D}: T2 MES} & $0.4352 \pm 0.0625$ & 5\% (27.6/9.8) & 0.0\% / 0 & $0.6861 \pm 0.0906$ & 0\% & 0.0\% / 0 \\
\textbf{\texttt{M2+E}: T2 JES} & $0.4904 \pm 0.0424$ & 0\% (27.7/9.8) & 0.0\% / 0 & $0.4454 \pm 0.0626$ & 0\% & 0.0\% / 0 \\
\texttt{M2+F1}: Local-Trunc.\ (pair) & $0.3358 \pm 0.0316$ & 10\% (31.8/9.1) & \textbf{3.7\% / 13,354} & $0.5685 \pm 0.0790$ & 5\% & \textbf{3.9\% / 12,355} \\
\texttt{M2+F1}$_{\text{loc}}$: Local-Trunc.\ ($A$) & $0.5005 \pm 0.0486$ & 0\% (28.4/10.2) & \textbf{4.8\% / 17,308} & $0.6725 \pm 0.1015$ & 10\% & \textbf{6.0\% / 17,496} \\
\textbf{\texttt{M2+F2}: T2 PES} & $0.4403 \pm 0.0427$ & 0\% (27.3/9.9) & 0.0\% / 0 & $0.5222 \pm 0.0701$ & 0\% & 0.0\% / 0 \\
\texttt{M2+G}: C-BALD & $0.4809 \pm 0.0395$ & 0\% (5.8/15.6) & 0.0\% / 0 & $0.5078 \pm 0.0392$ & 0\% & 0.0\% / 0 \\
\bottomrule
\end{tabular}
\end{table}

%% file: sec5_related_limitations.tex
\section{Related Work and Discussion}
\label{sec:related}

\paragraph{Information-theoretic BO and marginal mismatch.}
Max-value Entropy Search~\citep{wang2017mes}, Predictive Entropy Search~\citep{hernandezlobato2014pes}, GIBBON~\citep{moss2021gibbon}, and Joint Entropy Search~\citep{hvarfner2022jes,tu2022jes} form the core information-theoretic BO literature for uncensored Gaussian observations.
Two prior works analyze marginal mismatch or negativity in uncensored MES.
\citet{takeno2022cmes} (CMES-IBO, ICML 2022, Lemma~4.1) construct a negative-value example for constrained MES when $C > 5$ black-box constraints accumulate truncated normal factors; their noiseless support-based lower bound (IBO) does not transfer directly to noisy right-censored mixed channels (Appendix~\ref{app:t2}, T2.3B).
\citet{nguyen2022rmes} (RMES, Sec.~3.2) observed marginal mismatch in uncensored MES and substituted the mixture marginal $\bar{Q}$ to restore nonnegativity, attributing the mismatch primarily to finite sampling of $f^*$.
For optimizer-location targets, \citet{nguyen2021tes} (TES, \S4.1) and \citet{russo2018ids} (SampleIR, Algorithm~4) group posterior function draws by optimal action and compute empirical information gain from the resulting shared conditional and marginal distributions; our PES branch recovers this empirical grouping as a special case on a quantized censored output channel.
Our Theorems~\ref{thm:scale}--\ref{thm:n1_neg}, Corollary~\ref{cor:decision_flip}, and Proposition~\ref{prop:disintegration} extend this picture to right-censored channels: marginal inconsistency persists under exact outer integration and unconstrained scalar ($N=1$) event-relaxed MES because omitting the winner atom $\delta_s$ (or enforcing only local truncation in correlated pools) biases failure probabilities ($p \neq q$), breaks coordinate scale invariance ($D(a) = D(1) + (p-q)\log a$), and can reverse action rankings across equivalent log bases even when winning scores stay strictly positive.
Our correlated counterexample ($N=2, r=0.995$) also shows that RMES-style self-consistent KL restores nonnegativity ($+0.06317$\,nats) without recovering the true correlated mutual information.

\paragraph{Censored active learning, reliability, and BO.}
\citet{hutter2013censored} pioneered censored BO for algorithm runtime minimization under adaptive capping, and \citet{tao2025bayesqo} (BayesQO, SIGMOD 2025) select dynamic query timeouts with censored observations; in runtime minimization, timeouts selectively censor poor configurations, opposite to lifetime maximization where censoring selectively hits the best designs.
In structural reliability engineering, threshold-based active learning methods such as AK-MCS~\citep{echard2011akmcs} similarly focus expensive evaluations near failure thresholds.
\citet{huttel2025cbald} introduced C-BALD for BNN active learning under random censoring.
Closest to our work is \citet{karlova2026cobalt} (COBALT, UAI 2026), which derived closed-form mixed-measure Tobit entropy (Lemma~3.1), analytical Censored BALD (\S4), and a Thompson-sampled Censored PES acquisition (\S5, Eqs.~10--12) for fixed censoring bounds.
Without an executable copy of the official COBALT codebase, we evaluate clearly specified COBALT-inspired sampled-optimum local-truncation baselines (\texttt{F1} pair-averaged and \texttt{F1}$_{\text{loc}}$ location-mixed) and do not attribute implementation-specific numbers to external unreleased code.
Our work complements COBALT by: (i)~characterizing how local truncation and finite outer sampling break marginal consistency and scale invariance under right censoring; (ii)~providing a unified shared-sample estimator for MES, JES, and PES with pathwise nonnegativity and cutoff monotonicity; and (iii)~extending censored entropy search to active cutoff selection and multi-fidelity surrogates.

\paragraph{Multi-fidelity BO with unreliable surrogates.}
Multi-fidelity GP bandit optimization~\citep{kandasamy2016mfbo,kandasamy2017mfbo}, multi-fidelity MES~\citep{takeno2020mfmes}, robust MFBO~\citep{mikkola2023rmfbo}, and input-dependent MFBO~\citep{fan2024imfbo} study varying or unreliable low-fidelity sources (including autoregressive discrepancy models $f_1 = \rho f_0 + \delta$) without right censoring or active horizon selection.
Our audit of 180 commercial MATR cells documents an observed subgroup association reversal in early capacity fade alongside natural right-censoring, motivating joint study of censored observation channels and parsimonious multi-fidelity gating.

\paragraph{Limitations and scope.}
Five explicit boundaries define the scope of this work:
(1)~\emph{Score invariants versus optimization regret}: our pathwise nonnegativity, cutoff monotonicity, and fixed-partition convergence theorems certify properties of the information score rather than optimization regret; finite-budget regret (Appendix~\ref{app:t1}, Proposition~3b) is proved specifically for the companion \emph{Width-Guarded iCMF-UCB} policy.
(2)~\emph{Theory-to-implementation scope}: Theorem~\ref{thm:concentration} covers i.i.d.\ draws and fixed partitions, whereas our online loop uses stratified mixture draws, adaptive equal-rank binning ($B=16$), and sample-range output grids ($K=40$).
(3)~\emph{Gate complexity and finite-sample statistical power}: on \texttt{radial\_reversal}, \texttt{MATR\_FastCharge}, and \texttt{Attia}, estimating a 4-parameter linear gate (\texttt{M2}) from $6$--$10$ censored long runs introduces high variance; online model selection across \texttt{M0/M1/M2} and larger replay seed counts ($\ge 60$) are natural next steps.
(4)~\emph{Finite pool and discrete cutoffs}: extending shared-sample consistent ES to continuous domains via inducing points or random Fourier features remains open.
(5)~\emph{Offline replay versus prospective physical testing}: MATR replay evaluates randomized seeds over a fixed 56-protocol historical pool, and Appendix~\ref{app:attia} is a derived semi-synthetic stress test; prospective closed-loop physical testing remains future work.

\section{Conclusion}
\label{sec:conclusion}

Under right censoring, whenever a scale-equivariant conditional approximation alters the induced failure probability ($p \neq q$), subtracting its averaged entropy from the analytic unconstrained marginal loses coordinate scale invariance ($D(a) = D(1) + (p-q)\log a$), can flip the chosen experiment solely when switching between $\ln$ and $\log_{10}$ even when both winning scores are strictly positive, and becomes negative even in an unconstrained single-candidate event-relaxed MES example with exact Gaussian noise convolution.
Evaluating Censored MES, JES, PES, and multi-fidelity surrogates on a common empirical joint distribution with shared posterior draws and nested output grids containing all cutoffs restores deterministic pathwise nonnegativity and cutoff monotonicity without clamping, backed by non-asymptotic fixed-partition convergence bounds.
Across 2,840 strictly causal hard-budget episodes spanning synthetic benchmarks, leak-free active-censored fast-charging MATR replay, and a derived semi-synthetic four-stage (three-input) stress test, restoring probabilistic consistency eliminates all negative acquisition scores and monotonicity violations, delivers Holm-verified gains over \texttt{Tobit-EI} across all four synthetic benchmarks, and provides clear design guidance for scarce censored multi-fidelity regimes where parsimonious constant-$\rho$ or single-fidelity modeling avoids gate overfitting.

%% file: appendices/t2/t2_faces.tex
\subsection*{T2.1. Disintegration on the winning faces}
\paragraph{Experiment.} Work conditionally on the current data, suppressing them in all laws. The target is the latent log-lifetime maximum $S=\max_{k\le N}F_k$ and $A$ is its first attaining index. Given $F$, draw $Y=F_i+\sigma E$ with independent $E\sim\tN(0,1)$, $\sigma>0$. Return $Z_\tau=Y$ for $Y<\tau$ and $\dagger$ otherwise. All information is in nats. Write $\phi,\Phi,\tQ$ for the standard normal density, CDF and survival function, and $\phi_\sigma(v)=\phi(v/\sigma)/\sigma$. Relative to Lebesgue measure below $\tau$ plus one unit mass at $\dagger$, the kernel $K_\tau(u)$ has density $\phi_\sigma(y-u)$ below $\tau$ and mass $\tQ((\tau-u)/\sigma)$ at $\dagger$. It is not a renormalized truncated normal. The latent winner atom and the observation atom are different.

\paragraph{Proposition T2.1.} Let $F\sim\tN(\mu,\Sigma)$ with $\Sigma\succ0$. Write $g_j$ for the marginal density of $F_j$, and define
\begin{align*}
 m_j(s)&=\mu_{-j}+\Sigma_{-j,j}(s-\mu_j)/\Sigma_{jj},&
 V_j&=\Sigma_{-j,-j}-\Sigma_{-j,j}\Sigma_{j,-j}/\Sigma_{jj},\\
 C_j(s)&=\Phi_{N-1}(s\mathbf1-m_j(s);V_j),&
 d_j(s)&=g_j(s)C_j(s).
\end{align*}
Here $\Phi_d(\cdot;V)$ is the centered Gaussian lower-orthant CDF, and $\Phi_0=1$. Then
\[
 p_S(s)=\sum_j d_j(s),\qquad w_j(s)=\tP(A=j\mid S=s)=d_j(s)/p_S(s).
\]
Let $L_{j,s}$ be $\tN(m_j(s),V_j)$ restricted to $(-\infty,s]^{N-1}$ and divided by $C_j(s)$. With $L_{j,s}^{i}$ denoting its coordinate $i\ne j$ in the original indexing,
\[
 \tL(F_i\mid S=s)=w_i(s)\delta_s+\sum_{j\ne i}w_j(s)L_{j,s}^{i}.
\]
The observation law follows by applying $K_\tau$ to each component. Averaging it against $p_S$ recovers exactly the censored $\tN(\mu_i,\Sigma_{ii}+\sigma^2)$ law.

\begin{proof}
Subtracting the linear regression on $F_j$ gives a Gaussian residual uncorrelated with, hence independent of, $F_j$. This gives the kernel $G_{j,s}=\tN(m_j(s),V_j)$. Let $e_j(s,v)$ reinsert $s$ at index $j$. For every nonnegative Borel test function $h$, split by the unique winner (each difference has a density) and use Tonelli:
\[
 \tE h(A,S,F)=\sum_j\int_{\tR} g_j(s)\int \mathbf1_{\{v\le s\mathbf1\}}
 h(j,s,e_j(s,v))\,G_{j,s}(\mathrm dv)\td s .
\]
Kernel measurability follows by writing $v=m_j(s)+V_j^{1/2}U$ with fixed standard Gaussian $U$ and integrating a nonnegative Borel function. Positive definiteness makes each Schur complement positive definite, each $C_j(s)>0$, and $p_S(s)>0$ for finite $s$. Taking $h$ first independent of $F$ and then arbitrary identifies the stated densities and regular conditional laws. Testing with the channel probability of any measurable output event proves marginal consistency. No event of the form $S=s$ was divided by its probability.
\end{proof}

\paragraph{What independence buys.} With diagonal covariance, $d_j=(\prod_k G_k)g_j/G_j$, where $G_k$ here denotes the marginal CDF. The losing coordinate is then an upper truncation of its own marginal. Otherwise, for $i\ne j$ its density is
\[
 \frac{\mathbf1_{u\le s}\,g_{i\mid j}(u\mid s)}{C_j(s)}
 \tP(F_{-\{i,j\}}\le s\mathbf1\mid F_i=u,F_j=s).
\]
For $N=2$ this is a univariate truncated \emph{conditional} Gaussian. For $N\ge3$ the last factor generally varies with $u$. For example, take standard coordinates, with only pair $(1,3)$ correlated by $r\in(0,1)$. For $i=1,j=2$ the extra factor is $\Phi((s-ru)/\sqrt{1-r^2})$. Its log tends to zero at $-\infty$ but is not constant, hence cannot be a quadratic on $(-\infty,s]$ as the log ratio of two Gaussian densities would have to be.

\paragraph{Singular cases.} Positive variances of all differences suffice for no ties, not for a density: $(0,E)$ gives mass $1/2$ at zero. If each coordinate has positive variance and ties are null, the proof works with possibly singular $G_{j,s}$, setting kernels arbitrarily where $C_j=0$ and normalizing weights only $P_S$-almost everywhere. A loser may now have atoms. In full generality replace $g_j(s)\td s$ by $P_{F_j}(\mathrm ds)$, use strict inequalities for indices below $j$ and weak ones above, and take the Radon--Nikodym derivatives of these winning measures with respect to their sum. Each winning measure is finite and dominated by the sum, so these derivatives exist. A deterministic coordinate only requires the conditional kernel at its constant value. If ties have mass, a coordinate not selected as winner can itself equal $S$.

\paragraph{Entropy bookkeeping.} For an output density $q$ with this mixed reference let $H(q)=-\int q\log q$, with $0\log0=0$. Its continuous density is bounded by $D=1/(\sigma\sqrt{2\pi})$. On $q>1$ use $q\log q\le q\log^+D$; on $q\le1$ use $-q\log q\le q y^2+e^{-y^2}/e$, from $-t\log t\le1/e$. The atom contributes at most $1/e$. Thus absolute entropy integrals are integrable on average by the second moment of $Y$. For the local approximations below, a Gaussian of affine mean $m(s)$ and fixed positive scale $v$ truncated at $s$ has second moment
\[
 m(s)^2+v^2-v(m(s)+s)\phi(b)/\Phi(b),\qquad b=(s-m(s))/v,
\]
by integrating $z\phi(z)$ and $z^2\phi(z)$ up to $b$. The ratio is $O(1+|b|)$ by integrating $\phi$ from $b-1/(1+|b|)$ to $b$ when $b<0$. Since $S^2\le\sum_k F_k^2$, the same integrability applies. For consistent mixtures the cross term with the marginal log density is absolutely integrable by Tonelli applied to its absolute value. These facts justify entropy subtraction and Fubini below.

\paragraph{Counterexample T2.1a: even correct weights need not suffice.}
Let $F_1,F_2$ be standard with correlation $0<r<1$. Both true and independent weights are $1/2$. Write $S_r$ for the true maximum. The independent kernel for $F_1$ draws $s$ or $\Phi^{-1}(U\Phi(s))$ with equal probability, $U$ uniform on $(0,1)$. Both are strictly increasing in $s$. Its failure probability $a(s)$ is strictly decreasing for every finite cutoff. Meanwhile
\[
 \tP(S_r\le s)=\tE\big[\Phi((s-\sqrt r\,V)/\sqrt{1-r})^2\big]>\Phi(s)^2,
\]
by a shared standard factor $V$, strict Jensen and the standard marginal. Coupling maxima by a common uniform quantile therefore gives $\tE a(S_r)>\tE a(S_0)=\tP(Y<\tau)$. Even the censoring mass is wrong. Using \emph{both} the independent maximum and its independent conditional law instead gives a consistent but different joint model.

\paragraph{A general sign test.} Write $P$ for the true observation marginal and $Q_t$ for putative conditionals mixed using the true target law. Put $D_0=H(P)-\tE H(Q_t)$, $p=P(Y<\tau)$ and $q=\tE Q_t(Y<\tau)$. Simultaneously scaling all latent values, noise scales and cutoff by $c>0$ leaves the winner and inequalities unchanged. The continuous Jacobian contributes a failure-weighted log factor while the atom is unchanged. Thus for scale-equivariant kernels
\[
 D(c)=D_0+(p-q)\log c.
\]
If $p\ne q$, choosing $c=\exp((-1-D_0)/(p-q))$ gives exactly $-1$ nat. By contrast the true MI is invariant. This is an existence proof, not a claim about every unit system.

\paragraph{Negativity without changing units.} In the pair example take $\sigma=1$ and $\tau\le-10$. For all $r$ sufficiently near one the mismatched difference is negative. To see this, let $p(y)=\phi_{\sqrt 2}(y)$, $d(y)=-\log p(y)$, and
\[
 q_u(y)=u^{-1}\int_{-\infty}^{\Phi^{-1}(u)}\phi(v)\phi(y-v)\td v .
\]
All continuous and atomic entropy contributions are nonnegative at this scale. Since $q_u\le p(y)/u$, restricting to $u\ge e^{-d(y)/2}$ and using Tonelli to integrate $1/u$ gives
\begin{align*}
 \int_0^1 -q_u(y)\log q_u(y)\td u
 &\ge \tfrac12 d(y)p(y)\tE[\min\{-\log\Phi(F_1),d(y)/2\}\mid Y=y]\\
 &\ge p(y)d(y)y^2/32\qquad(y\le\tau).
\end{align*}
Indeed $F_1\mid Y=y\sim\tN(y/2,1/2)$; on the lower half of that law both arguments of the minimum exceed or equal $y^2/8$ by the Gaussian Chernoff bound. Put $J=\int_{-\infty}^\tau p(y)d(y)\td y$. The density $2\phi(s)\Phi(s\sqrt{(1-r)/(1+r)})$ of $S_r$ tends pointwise to $\phi(s)$. Concavity of entropy and Fatou's lemma give a lower limit for the average wrong entropy of at least $\tau^2 J/64$, by retaining only the loser half and changing variables $u=\Phi(s)$. But $H(P)\le J+\tP(Y<\tau)\le(1+1/d(\tau))J<\tau^2J/64$. The strict margin proves the claim with nonsingular covariance. A less extreme numerical example appears below.

\subsection*{T2.2. Censored joint entropy search}
\paragraph{Information chain and equality cases.} For finite $\tau$ and the independent-noise channel,
\[
 0\le I(Z_\tau;S)\le I(Z_\tau;A,S)\le I(Z_\tau;F)=I(Z_\tau;F_i).
\]
The gaps from left to right are zero exactly when $Z_\tau\perp S$, $Z_\tau\perp A\mid S$, and $Z_\tau\perp F\mid(A,S)$, respectively. Indeed the two intermediate differences are conditional mutual informations since $(A,S)$ is a function of $F$. The final identity holds exactly when $Z_\tau\perp F\mid F_i$, automatic here. All are finite by data processing through $Y$ and the Gaussian maximum-entropy bound $I(Y;F_i)\le\frac12\log(1+\tV(F_i)/\sigma^2)$.

For positive definite $\Sigma$, $I(Z_\tau;S)>0$: given $S\le t$, the failure probability is at least $\Phi((\tau-t)/\sigma)\to1$ as $t\to-\infty$, unlike the marginal. For $N>1$ both intermediate inequalities are strict: at fixed $s$ the failure probability when $A=i$ is strictly smaller than that on every losing face, all of positive weight. On a losing face $F_i$ is nonconstant and the failure probability given $F_i$ is strictly decreasing, so the last conditional independence fails too. For $N=1$ the three information targets coincide, not necessarily with zero.

\paragraph{Winner entropy.} With $b=(\tau-s)/\sigma$, the exact winner term is
\[
 H(K_\tau(s))=\Phi(b)\log(\sigma\sqrt{2\pi e})-b\phi(b)/2-\tQ(b)\log\tQ(b).
\]
Use $\int_{-\infty}^b z^2\phi(z)\td z=\Phi(b)-b\phi(b)$ by integration by parts. This removes the inner entropy integral, not the outer integration in $s$. For a loser use the entropy of $\int K_\tau(u)L_{j,s}^i(\mathrm du)$, not the average channel entropy.

\paragraph{Counterexample T2.2a: enforcing optimality only at the query.}
Use the three-coordinate example above. Query $i=1$, retain the true $(A,S)$ law, but, conditional on each other winner, keep only $F_1\le s$ after conditioning on $F_j=s$. On face $3$ the omitted $F_2$ constraint is independent; face $1$ is exact. On face $2$ the true law tilts the local truncation by the strictly decreasing positive factor $a(u)=\Phi((s-ru)/\sqrt{1-r^2})$. The failure function $b(u)=\Phi((\tau-u)/\sigma)$ is also strictly decreasing. Under the local law their covariance is positive: twice the covariance is the expectation of $(a(U)-a(U'))(b(U)-b(U'))$ for independent copies. Thus the true failure probability exceeds the local one by $\tc(a,b)/\tE a>0$ on every such face. Integration gives $p>q$; the sign test above gives a negative entropy difference at a positive scale. This does not assert negativity for a self-consistent KL calculation. With two candidates there is no omitted constraint.

%% file: appendices/t2/t2_estimator.tex
\subsection*{T2.3. A common empirical experiment}
\paragraph{A1: construction.} Let $T$ be $S$, $A$, or $(A,S)$, and $G=Q(T)$ take at most $B$ labels. Draw $M\ge1$ full posterior vectors. In this paragraph they may even be deterministic. Write $u_m=F_i^{(m)}$, $g_m=Q(T^{(m)})$, $n_b=\#\{m:g_m=b\}$, $\pi_b=n_b/M$. Omit empty labels. For a fixed list of marks draw $J$ uniformly on $1,\ldots,M$ and generate $Z$ from $K_\tau(u_J)$. Then
\[
 P_b=n_b^{-1}\sum_{g_m=b}K_\tau(u_m),\qquad
 \bar P=M^{-1}\sum_m K_\tau(u_m)=\sum_b\pi_bP_b .
\]
Noise is integrated out, not resampled. All claims about this experiment hold for arbitrary cross-candidate dependence, including non-Gaussian posteriors.

\paragraph{Proposition T2.3a (pathwise guarantees).} For this single empirical law,
\begin{align*}
 \widehat I_{M,Q}(\tau)&=H(\bar P)-\sum_b\pi_b H(P_b)
 =\sum_b\pi_b\tK(P_b\Vert\bar P)=I(g_J;Z),\\
 0&\le\widehat I_{M,Q}(\tau)\le\min\{H(g_J),I(u_J;Z)\}.
\end{align*}
Equality at zero holds iff all occupied $P_b$ coincide. Increasing the cutoff cannot decrease this information, and refining a partition cannot decrease it either, provided the same samples and the same underlying experiment are used. In particular, no positive lower bound holds for arbitrary samples.

\begin{proof}
Expand the log ratio, whose denominator integrates against $\sum_b\pi_bP_b=\bar P$; integrability follows as in T2.1. The upper bound uses $g_J\to u_J\to Z$ and the discrete entropy bound. For $\tau_1<\tau_2$, replace all revealed values at or above $\tau_1$ by $\dagger$ and keep the existing atom. This deterministic map sends every larger-cutoff kernel to the smaller one. Data processing proves the claim; the gain is $I(g_J;Z_{\tau_2}\mid Z_{\tau_1})$. For nested partitions use the coarsening map on labels. Drawing fresh paths, recomputing unrelated buckets or using unrelated quadrature grids breaks this argument. Information per expected cost need not be monotone.
\end{proof}

\paragraph{What is and is not preserved.} In a joint $(A,S)$ cell with $A=i$, every latent mark is exactly its sampled $s_m$. The cell is a mixture over those marks, not a point at the cell midpoint. Relative frequencies among all draws in an $S$ interval estimate interval-averaged winner probabilities, not pointwise $w_i(s)$. A label containing the winner alone targets PES, not MES. Coarse joint labels need not dominate a finer value-only label unless they refine it. A single singleton cell contributes one pure channel; it does not turn all other cells into singletons. In fact
\[
 I(u_J;Z)-I(g_J;Z)=I(u_J;Z\mid g_J).
\]
For the positive-noise finite-cutoff channel this vanishes iff marks are constant within every occupied cell, since the failure probability is injective. Singleton partitions thus give empirical local BALD, irrespective of the intended global target. With continuous $S$, retaining its exact empirical value usually creates precisely this degeneracy.

\paragraph{Proposition T2.3b (continuous-output sampling error).} Assume independent identically distributed posterior draws and a fixed measurable partition, or one constructed from an independent pilot, conditional on that pilot. Let $U$ be the queried latent coordinate with finite second moment. Put $k_u(z)=\mathrm dK_\tau(u)/\mathrm d\nu(z)$ and
\[
 C=\int\sqrt{\tE k_U(z)^2}\td\nu(z),\quad a_M=\tfrac12 C\sqrt{B/M},\quad
 L_B(d)=d\log B+h_2(d),
\]
where $h_2$ is binary entropy in nats. For $U\sim\tN(\mu,v)$ one may use $C\le 1+(1+2v/\sigma^2)^{1/4}$. Indeed $\phi_\sigma^2=(2\sqrt\pi\sigma)^{-1}\phi_{\sigma/\sqrt2}$; convolve, integrate the square root over the whole real line, then add at most one for the atom. Even without normality the continuous integral is finite: apply Cauchy--Schwarz with weights $1+y^2$ and $(1+y^2)^{-1}$, using the same squared density identity. The uncensored case omits the atom.

Write $I_Q=I(G;Z)$ for the population value, $D_M$ for the total variation distance of the empirical kernel-averaged joint law from the population joint law, and $d_\delta=a_M+\sqrt{\log(1/\delta)/(2M)}$. For $B\ge2$, whenever $d_\delta\le1/2$,
\begin{align*}
 \tP\{|\widehat I_{M,Q}-I_Q|>2L_B(d_\delta)\}&\le\delta,\\
 |\tE\widehat I_{M,Q}-I_Q|&\le2L_B(a_M),\\
 \tV(\widehat I_{M,Q})&\le\min\{4L_B(d_\delta)^2+\delta\log^2 B,\;2M L_B(1/M)^2\}.
\end{align*}
For larger radii use the trivial absolute error $\log B$. The replacement variance bound also holds for $M\ge2$ without a condition on $a_M$; $B=1$ gives zero. All bounds concern sampling error, not surrogate misspecification or quantization bias.

\begin{proof}
At $z$, average the independent vectors $(\mathbf1_{G=b}k_U(z))_{b\le B}$. Their summed coordinate variances are bounded by $\tE k_U(z)^2$. Cauchy--Schwarz on coordinates and expectation, followed by Tonelli, gives
\[
 \tE D_M\le \tfrac12\int\sqrt{(B/M)\tE k_U(z)^2}\td\nu(z)=a_M.
\]
Replacing one path changes the joint law by at most $1/M$ in total variation. McDiarmid's bounded differences inequality gives $\tP(D_M>d_\delta)\le\delta$.

For two joint laws at distance $d$, take the pointwise minimum of densities relative to their sum. Normalizing the common part and each residual gives mixtures with weights $1-d,d$ (endpoints by omission). Revealing the binary component index reduces $H(G\mid Z)$ by between zero and $h_2(d)$. The common part cancels and residual conditional entropies lie in $[0,\log B]$, so the difference is bounded by $L_B(d)$. The same argument without $Z$ applies to $H(G)$. Hence the information difference is at most $2L_B(d)$. Concavity and monotonicity on $[0,1/2]$ (concavity on the whole interval) give the probability and mean bounds by Jensen. Bound the second moment about $I_Q$ separately on the good and bad events. Alternatively the Efron--Stein replacement inequality gives $M(2L_B(1/M))^2/2$. These arguments need no lower bound on category probabilities.
\end{proof}

\paragraph{Consistency, including the order of limits.} With fixed $Q$, take $\delta=M^{-2}$ and use Borel--Cantelli. The same proof works along deterministic partitions with $B=B_M$, uniformly bounded $C$, and $B_M\log^2(e B_M)=o(M)$. For example take dyadic probability bins with $B_M=2^{\lfloor(\log_2 M)/3\rfloor}$, optionally crossed with a fixed number of winners (count all joint cells in $B$). For finitely many actions a union bound replaces $\delta$ by $\delta/\#\text{actions}$. The constants can be loose; a large bound is not certification of a ranking.

Population information is nondecreasing along \emph{nested} quantizers generating $\sigma(T)$ modulo null sets, with limit $I(T;Z)$. To prove it, write $P=P_{T,Z}$, $R=P_T\otimes P_Z$ and $L=\mathrm dP/\mathrm dR$ (finite information here by the Gaussian noise bound). On $\mathcal H_k=\sigma(Q_k(T),Z)$ the density ratio is $L_k=\tE_R[L\mid\mathcal H_k]$. Conditional Jensen gives monotonicity of $\tE_R L_k\log L_k$ and an upper bound by the full divergence. Upward martingale convergence gives $L_k\to L$ a.s.; Fatou applied after adding $1/e$ proves equality of the limit. This also covers nested output grids generating $\sigma(Z)$, with a separate censoring symbol. Unrelated $B$ and $B+1$ quantile partitions need not be nested. Fixed-$B$ information is a weak, not necessarily strict, lower bound at population level only.

For same-sample empirical quantiles with fixed $B$ and a continuous CDF strictly increasing at the cut points, the cut points converge almost surely: apply the strong law at countably many bracketing points. The fraction of changed labels relative to population cuts is bounded by empirical mass in shrinking neighborhoods, tending to zero by the same law and continuity. This fraction bounds joint total variation, giving consistency. For growing equal-rank bins and a continuous strictly increasing CDF, the fraction is at most $(B-1)(\sup_s|\widehat F(s)-F(s)|+1/M)$ by counting ranks at each population cut. The Dvoretzky--Kiefer--Wolfowitz inequality bounds the supremum by $\sqrt{\log(2/\delta)/(2M)}$ with probability $1-\delta$. Add this label error to the TV radius (split the failure budget); the dyadic cube-root schedule still works. Ties require an explicit rule; splitting equal $S$ by unrelated latent marks changes the target. Minimum occupancy alone does not imply refinement. Cross-fitting only the cuts preserves the proof within each held-out fold. Subtracting leave-one-out entropies computed under different reference mixtures has no pathwise KL guarantee.

\paragraph{Bias is not one-sided.} If $G$ is independent of a nonconstant $U$, true information is zero, yet empirical information can be positive when the two labels and marks differ in a two-sample experiment. Conversely $M=1$ gives zero for any informative target. More generally empirical local BALD is downward biased relative to population local BALD by concavity of the marginal entropy (the average conditional term is unbiased). A singleton-heavy global estimate can nevertheless badly exceed the global information. Integrating the channel removes conditional simulation variance for each joint mass, not necessarily for the nonlinear plug-in information.

\paragraph{Implementation and complexity.} A dense Gaussian sampler costs $O(N^3+MN^2)$ once per posterior (replace $N$ by the joint dimension). Computing maxima costs $O(MN)$. After grouping, evaluate each mixture on $K$ common output cells by Gaussian CDF differences, including both tails. For $\tau$ at a cell boundary, merge every cell above it into one symbol; use the same fine table for all cutoffs. This is exact for the \emph{quantized output}, not continuous $Z$. Its error separates into sampling error and two population losses:
\begin{align*}
 I(T;Z)-I(Q(T);R(Z))
 &= I(T;Z\mid Q(T))+I(Q(T);Z\mid R(Z)).
\end{align*}
The losses vanish along generating refinements as above. For this categorical channel $C\le\sqrt K$ by Cauchy--Schwarz and $\sum k_U^2\le1$; coarsening also contracts continuous TV. Dense accumulation takes $O(MNK+NBK)$ time after label construction. Prefix sums of cell information contributions plus one collapsed tail per label give all $L$ cutoffs in another $O(NB(K+L))$. Fixed grids and $B\le M$ yield linear post-sampling work in $MN$; sorting once costs $O(M\log M)$ if used. Streaming over candidates reduces memory. Arbitrary quadrature of the continuous entropy is not a proof of a signed floating-point result. Reject invalid mass tables; use stable tail differences and log sums, report tolerances, and never rectify a negative acquisition silently.

\paragraph{B: a variational check.} Let $P_t$ be the real conditional output law and $P$ its true marginal. For normalized kernels $q_t$ on the mixed reference with the indicated log terms integrable,
\[
 \mathcal B(q)=\tE\log\frac{q_T(Z)}{p(Z)}=I(T;Z)-\tE\tK(P_T^{\rm cond}\Vert q_T),
 \qquad P_T^{\rm cond}=P_t\big|_{t=T}.
\]
This follows by adding and subtracting the true conditional log density. Missing conditional support gives $-\infty$. Thus nonnegativity requires and suffices that the average KL error not exceed the target MI. Taking $q_t=P$ yields zero; the oracle interpolation $q_t=(1-\lambda)P+\lambda P_t$ yields at least $\lambda I$ by log concavity, but needs the unknown law. Taking a common wrong $q$ gives $-\tK(P\Vert q)<0$. With positive Gaussian noise every real conditional has positive density below the cutoff and positive mass at the symbol. Truncating the marginal to a proper output support set of mass less than one necessarily discards true mass. The support-normalizer cancellation used for noiseless exclusions therefore supplies no nontrivial bound here.

For fixed $q$, independent exact joint draws give an unbiased sample mean for $\mathcal B(q)$, not for MI, with variance $\tV(\log(q_T(Z)/p(Z)))/M$ when finite; channel integration can only reduce that variance. Reusing training draws to fit and score $q$ does not justify this statement. A general bound need not be monotone: choose the true marginal at a smaller cutoff and a common wrong law at a larger one. Even if $q$ is coherently coarsened, a common wrong output law gives minus a KL that can strictly decrease under refinement. Maximizing over a family containing the marginal ensures a nonnegative population optimum; monotonicity also follows if each coarse ratio $q_t/p$ can be lifted to the fine space by composition with the coarsening map and multiplication by the fine marginal density. Such a lift is normalized and preserves the expected log ratio. None of this proves a universal closed form.

\paragraph{A computable nonnegative alternative.} For one target split $G=\mathbf1_{S\le t}$ and failure indicator $D=\mathbf1_{Y<\tau}$, define $a=\tP(G=1)$, $b=\tP(D=1)$ and $c=\tE[\mathbf1_{S\le t}\Phi((\tau-U)/\sigma)]$. Data processing and Pinsker's inequality give
\[
 I(S;Z_\tau)\ge I(G;D)=\sum_{g,d}p_{gd}\log\frac{p_{gd}}{p_{g+}p_{+d}}\ge 8(c-ab)^2,
\]
where the table entries are $c,a-c,b-c,1-a-b+c$. The TV distance from independence is $2|c-ab|$. This is a population bound without a hard exclusion. With the same empirical averages it bounds \emph{empirical} information only. Unlike a nested output table, retaining just the moving binary flag need not be monotone: its entropy tends to zero at both extremes.

%% file: appendices/t2/t2_transfer.tex
\subsection*{T2.4. Comparing fidelities on the same target}
\paragraph{One experiment, two channels.} Draw paths $(F_0,F_1)$ jointly, compute $S=\max_k F_{1k}$ and $A$ once per path, and freeze one partition. In T2.3 use either $K_\tau(F_{1i})$ or the uncut $\tN(F_{0i},\sigma_0^2)$ with independent noise. The same labels, masses, logarithm and proof give nonnegative information about the same target. The high channel is ordered by cutoff; low and high are not generally ordered. Cost division gives nats per unit of cost, not a theorem about the best budgeted policy. Different output resolutions can still cause different losses, and common labels do not eliminate finite-sample overfitting or posterior error.

A proxy $\sum_k \tP(A=k)I(Y_0;F_{1k})$ computed from unconditional Gaussian pairwise correlations is not generally $I(Y_0;S)$. To see this, let $F_{11}=X$, $F_{12}=-X$ with standard normal $X$ and $Y_0=X+\epsilon$ for independent nondegenerate Gaussian noise. The proxy equals $I(Y_0;X)$; the true target is $|X|$ and loses strictly positive conditional sign information. The issue is the target, not a conversion between units.

\paragraph{When does a negative association help?} If $(Y_0,F_1)$ is jointly Gaussian with $\tV(Y_0)>0$, and $G$ determines a split $\{S\le t\}$ of probability strictly between zero and one, then
\[
 I(Y_0;G)>0\quad\Longleftrightarrow\quad
 \tc(Y_0,F_{1k})\ne0\ \text{for some }k
\]
for $G$ a measurable function of $F_1$. Indeed zero cross-covariance gives independence. Otherwise the conditional mean of that coordinate tends to $+\infty$ in one tail of $Y_0$, and its conditional variance is constant (possibly zero). Consequently $\tP(S\le t\mid Y_0=y)\le\tP(F_{1k}\le t\mid Y_0=y)$ tends to zero in that tail. It cannot equal its positive marginal almost everywhere because each tail has positive probability. The sign selects the tail, not the presence of information. In a fixed gate $F_{1i}=\rho_i F_{0i}+\Delta_i$ with nondegenerate $F_{0i}$ and independent residual and noise, a negative gate suffices. Merely knowing a fitted sign does not: a constant label carries zero information; with a dependent residual $\Delta_i=-\rho_iF_{0i}+W$ for independent $W$, even a negative structural coefficient gives no marginal dependence in a one-point pool. The theorem concerns the continuous $Y_0$, not every coarse output grid.

\paragraph{A symmetric gate before any high observations.} In a one-point pool let $X=F_0\sim\tN(0,v)$, $R\sim\tN(0,r^2)$, $\Delta\sim\tN(0,d^2)$ and $\epsilon\sim\tN(0,e^2)$ be independent, all variances positive. Put $H=S=RX+\Delta$, $Y_0=X+\epsilon$. Then
\begin{align*}
 \tE[H\mid Y_0]&=0,\qquad \tc(Y_0,H)=0,\\
 \tV(H\mid Y_0=y)&=d^2+r^2\left(\frac{ve^2}{v+e^2}+\frac{v^2 y^2}{(v+e^2)^2}\right),\\
 \tc(Y_0^2,H^2)&=r^2\tV(X^2)=2r^2v^2>0.
\end{align*}
The first two lines follow by Gaussian regression of $X$ and conditioning first on $X$; the last follows from conditional independence given $X$. Thus $I(Y_0;S)>0$ even though a moment-matched joint Gaussian gives zero. For the sign split $\tP(H\le0\mid X)=1/2$, so this quantized MI is exactly zero. For any finite $t\ne0$, $\Phi(t/\sqrt{d^2+r^2X^2})$ is strictly on one side of $1/2$ but its conditional average given $Y_0=y$ tends to $1/2$ as $|y|\to\infty$: represent $X$ by its affine conditional mean plus fixed Gaussian residual and use bounded convergence. Hence every such split carries positive information. This is an example, not a universal multi-point guarantee.

For a general symmetric gate the zero conditional mean requires the corresponding independence and centered residual assumptions, not merely the absence of high data. Draw the shared gate first and then conditional paths; after marginalization the pool need not be Gaussian. The empirical results apply to these draws, whereas the Gaussian face formulas apply conditionally, with gate weights updated by the conditioning event. With an independent gate and low observation,
\[
 I(Y_0;G)=I(Y_0;G\mid R)-I(Y_0;R\mid G).
\]
In general add $I(Y_0;R)$ to the right. This is the chain rule for finite terms, not equality of average gate-specific MI and mixture MI. An additional expectation over histories depends on their sampling law. A positive finite-sample estimate at a null split is not evidence of transfer.

\subsection*{Numerical checks and scope}
\paragraph{Reproducible diagnostics.} The companion script compares Schur conditioning with independent one-factor quadrature for $N=2,3$. It integrates the observation density on the winning faces including the atom at the query, then recovers the censoring mass by subtraction. For the symmetric $N=2$ mismatch at $r=0.995$, $\tau=-2$, $\sigma=1$, orders 170 and 280 agree to $10^{-9}$: excess failure mass $0.05865$, mismatched difference $-0.10894$ nats, self-consistent surrogate information $0.06317$ nats. The latter is not the true information. These are quadrature checks, not interval proofs.

For $N=10,20$, set $F_i=\sqrt{0.45}V+\sqrt{0.55}V_i$ with independent standard factors, $\sigma=0.65$. Use nested population quantiles for $S$ and half-unit output boundaries from $-3$ to $2$ with tail cells. The independent reference integrates $p(y)\tP(S\le s\mid Y=y)$ by conditioning first on the common factor, then differencing at bin boundaries. At $\tau=1$, $B=16$, the mean signed sampling errors over 40 replications for candidate one are:
\begin{center}
\begin{tabular}{crrrrr}
\toprule
$N$ & Grid MI & $M=64$ & $256$ & $1024$ & $4096$\\\midrule
10 & 0.14957 & 0.10602 & 0.02561 & 0.00500 & 0.00142\\
20 & 0.14037 & 0.10682 & 0.02193 & 0.00663 & 0.00265\\\bottomrule
\end{tabular}
\end{center}
These errors exclude quantization. For example at $N=20$, $B=16$, $\tau=2$, continuous-output quadrature gives $0.15183$ versus $0.14933$ on the grid. The executable also checks nonnegativity and cutoff ordering on common samples. No latency or optimization-performance guarantee follows from these tests.

\clearpage\subsection*{Literature boundaries and reporting conventions}
Takeno et al., \emph{Sequential- and Parallel- Constrained Max-value Entropy Search via Information Lower Bound} (ICML 2022, Lemma 4.1 and Appendix F.3, arXiv:2102.09788), give a negative-value construction for a constrained approximation with more than five constraints. Their support-based lower bound is not the noisy mixed-output calculation above. Nguyen, Low and Jaillet, \emph{Rectified Max-Value Entropy Search} (2022, Fig. 2 and Eqs. 7--11, arXiv:2202.13597), already discuss marginal mismatch and use a consistent mixture. Our counterexamples concern even exact outer integration under a misspecified conditional. Moss et al., \emph{GIBBON} (JMLR 2021, Theorem 2, arXiv:2102.03324), study Gaussian conditioning under threshold inequalities; this is not conditioning on an attained finite maximum.

Hvarfner, Hutter and Nardi, \emph{Joint Entropy Search for Maximally-Informed Bayesian Optimization} (NeurIPS 2022, Sec. 3, arXiv:2206.04771), already incorporate an attained optimum and approximate the remaining constraints locally. T2.2 isolates a consequence of that locality in a finite censored experiment, not a claim about their reported runs. Tu et al. (NeurIPS 2022, arXiv:2210.02905) develop a multi-objective joint target. Karlov\'a et al., \emph{COBALT} (2026, Secs. 4, 5 and 6.3, Eqs. 10--12), treat both active learning and censored predictive entropy search for the optimizer, including an approximation using sampled optima. The relevant comparisons are therefore location, value and joint targets, not local BALD alone. None of these distinctions establishes exhaustive priority. No regret bound for the empirical information policy is asserted.

\paragraph{Controlled ablation design implemented in Section~\ref{sec:exp}.} A negative marginal-minus-conditional difference is not a negative mutual information. To distinguish a support error from a denominator error, our experiments in Section~\ref{sec:exp} hold fixed the posterior, likelihood, action costs, grids, tie rule, and recommendation rule while toggling (i) the event relaxation with the analytic marginal (\texttt{A}), (ii) the same conditional approximation with its own mixture marginal (\texttt{B}), (iii) an independent-pool winner mixture (\texttt{C}), and (iv) the correlated joint-sample experiment (\texttt{D/E/F2}). The first contrast changes consistency, the second changes the conditional model, and the last changes the dependence model and discretization. A self-consistent approximation may be nonnegative and still optimize the wrong experiment.

\paragraph{A practical finite-sample diagnostic.} For a fixed $Q$ and output grid, let $r_i$ be a simultaneous error radius from T2.3b. If fixed denominators $c_i>0$ are used, the empirical winner $j$ can be certified for that population grid if its lower score exceeds all competing upper scores:
\[
 (\widehat I_j-r_j)/c_j>\max_{i\ne j}(\widehat I_i+r_i)/c_i .
\]
This is a sufficient condition, not a necessary one. If costs are estimated, use simultaneous positive cost intervals and interval division instead. If repeated sample-size looks are allowed, allocate the error budget across looks or evaluate at a prespecified final size. An inconclusive comparison is not a proof of equivalence. In particular, the general-purpose TV bound can be vacuous at practical sample sizes.

%% file: appendices/t1/foundation.tex
\noindent\textbf{Scope.} The objective is to maximize the latent mean log lifetime, not to minimize runtime. We write $f_k=f_1(x_k)$ when indexing candidates, $\fmax=\max_{k\le N}f_k$, $\Q=1-\Phi$, and use natural logarithms. We distinguish exact information from the entropy difference obtained by relaxing the maximum event. Proposition 3b concerns a specified confidence policy, not the entropy heuristic.

\paragraph{Experiment and conditioning.}
Let $\cX=\{x_1,\ldots,x_N\}$, $1\le N<\infty$. The independent centered Gaussian vectors $\mathbf f_0,\boldsymbol\delta$ have strictly positive definite covariance matrices $K_0,K_\delta$. Set $f_1(x)=\rho(x)f_0(x)+\delta(x)$. For 1a the gate is fixed or independent of these vectors; for 1c it is an independent centered GP. At each round, an action (including any cutoff) is a measurable function of recorded history and, optionally, fresh independent randomization. Its conditional kernel given that history does not depend on the unknown latent variables. Conditional on the latent variables, past and action, the new standardized noise is fresh $\cN(0,1)$. Stopping decisions use only recorded history and such randomization. These assumptions also cover repeated measurements on fresh specimens, not unmodeled continuation on a surviving specimen.

\paragraph{Why this qualification matters.}
Independence of $\tau_j$ and $\varepsilon_{1,j}$ given only the past and $x_j$ does not by itself justify ignoring the action law: an oracle setting $\tau_j=\ind\{f_1(x_j)>0\}$ satisfies that independence but reveals the sign. Likewise marginal Gaussian priors alone do not give a Gaussian prior conditional on a dependent gate. For example $\rho(x)=\ind\{|f_0(x)|>1\}$ at one point gives disconnected conditional support when $\rho(x)=1$. We use the non-anticipating experiment above and a Gaussian conditional prior in 1a.

\prp{1a}{Conditional curvature, MAP and exact evidence bound}
\noindent\textbf{Claim.} Fix all kernel and noise parameters, $\sigma_0,\sigma_1>0$, and the gate at every distinct high-fidelity input. Stack $\zv=(\mathbf f_0,\boldsymbol\delta)$ at unique inputs and let $K=\operatorname{diag}(K_0,K_\delta)$. Let $b_k$ be candidate $k$'s coordinate vector, $d_{0k}=(b_k,0)$ and $d_{1k}=(\rho(x_k)b_k,b_k)$ as stacked columns. Write $d_j$ for the row's chosen column and $\cD_m$ for the indices of fidelity $m$. For any finite valid history the negative log posterior is strongly convex with modulus at least
\[
 m_{\cD}=\lambda_{\min}\!\left(K^{-1}+\sum_{j\in\cD_0}\frac{d_jd_j^\top}{\sigma_0^2}
 +\sum_{j\in\cD_1:e_j=1}\frac{d_jd_j^\top}{\sigma_1^2}\right)
 \ge \lambda_{\max}(K)^{-1}>0.
\]
It has a unique global minimizer. The exact ELBO defined below is a lower bound with equality precisely at the posterior.

\begin{proof}
For a high-fidelity row the conditional law puts Gaussian density on $y<\tau_j$ and probability $\Phi((d_j^\top\zv-\tau_j)/\sigma_1)$ at the censoring atom, as shown in 1b. The event of exact equality has probability zero. The sequential joint law factors into the prior, the action kernels and the conditional observation kernels. As reference law for each finite transcript use the same action kernels followed by Lebesgue measure for a low row and the mixed measure of 1b for a high row. Iterated integration of nonnegative functions (Tonelli) gives density $L(\zv)$ equal to the product of these observation densities; the reference is $\sigma$-finite by restricting continuous observations to bounded intervals, each atom having unit mass. For a stopped transcript take the countable union over finite lengths with the same stopping rule. Thus no conditioning on the entire future design as if exogenous is needed. The likelihood is positive and bounded above by a finite product of $\max\{1,1/(\sqrt{2\pi}\sigma_m)\}$. Its prior integral is finite and strictly positive, so Bayes' density exists.

For $u=(d_j^\top\zv-\tau_j)/\sigma_1$ put $b(u)=\phi(u)/\Phi(u)$. Differentiating ordinary smooth functions gives
\[
 (-\log\Phi)'(u)=-b(u),\qquad (-\log\Phi)''(u)=b(u)[u+b(u)]>0,
\]
since $u\Phi(u)+\phi(u)=\int_{-\infty}^u(u-v)\phi(v)\dd v>0$ by $\phi'=-v\phi(v)$ and the vanishing Gaussian tail. Each censored Hessian is this positive scalar times $d_jd_j^\top/\sigma_1^2$. Gaussian rows contribute exactly the two sums above. Adding the prior Hessian yields $\nabla^2 F\succeq m_{\cD}I$ for the negative log posterior $F$. Integration twice on the segment from zero to $\zv$ gives
\[
 F(\zv)\ge F(0)+\nabla F(0)^\top\zv+\tfrac12m_{\cD}\|\zv\|^2.
\]
The right side diverges at infinity. Continuity yields attainment on some closed ball; strict convexity excludes two minimizers. Repeated rows share latent coordinates, not observation noise. Fixing only inducing values need not fix $d_j$.

For the ELBO write $P$ for the prior on the unknowns $\theta$, $m=\int L\dd P=p(\cD)$ and $P_D$ for the posterior. These symbols may all be conditional on $\rh$; alternatively include the random gate in $\theta$ and use its joint prior. The same positive likelihood bound applies. Then $\mathrm dP_D/\mathrm dP=L/m>0$ almost surely. For $q\ll P$ with $\KL(q\|P)<\infty$ and $\E_q|\log L|<\infty$, the chain rule for densities gives $\mathrm dq/\mathrm dP_D=(\mathrm dq/\mathrm dP)m/L$ $q$-a.s. The negative part of $\log(\mathrm dq/\mathrm dP)$ under $q$ is integrable because $-t\log t\le1/e$ for $0<t\le1$ under $P$. Thus every subtraction below is legitimate:
\begin{align*}
 \mathcal L(q)&=\sum_{j\in\cD_0}\E_q\log\cN(y_j^{(0)}\mid f_0(x_j),\sigma_0^2)
 +\sum_{j\in\cD_1}\E_q\ell_{\mathrm{Tobit},j}-\KL(q\|P)\\
 &=\log m-\KL(q\|P_D)\le\log m .
\end{align*}
Here $x_j$ in a row denotes its queried input, with repetitions allowed. Nonnegativity and equality iff $q=P_D$ follow by integrating $t\log t-t+1\ge0$ against $P_D$. The posterior itself satisfies the conditions since $t|\log t|$ is bounded on the bounded likelihood range, with value zero at zero.

For a concrete integrability check, when $u<0$, $\Phi(u)\ge\int_{u-1}^u\phi(v)\dd v\ge\phi(u-1)$, and for $u\ge0$, $\Phi(u)\ge1/2$. Therefore the absolute row log densities are bounded by constants times one plus the squared predictor. Finite second moments suffice at fixed gates; for random gates finite fourth moments of $\rho,f_0$ and second moments of $\delta$ suffice by Cauchy--Schwarz. With infinite prior KL or infinite negative log-likelihood expectation the extended ELBO is $-\infty$ (the positive log-likelihood part is bounded); singular $q$ has infinite posterior KL by equivalence of $P,P_D$.
\end{proof}
\noindent\textit{Numerics.} A Monte Carlo or Gauss--Hermite evaluation need not itself bound the evidence. Gaussian moment matching does not turn a product of Gaussian processes into an exact Gaussian posterior.

\prp{1b}{Mixed entropy and monotonicity of true information}
Let $Y^*\sim\cN(\mu,\nu^2)$, $\nu>0$, $a=(\tau-\mu)/\nu$, and $Z_\tau=(\min(Y^*,\tau),\ind\{Y^*\le\tau\})$. Identify the labeled atom $(\tau,0)$ with $\tau$ and the continuous part with $(-\infty,\tau)$, up to a null event. With $\nu_\tau=\mathrm{Leb}|_{(-\infty,\tau)}+\delta_\tau$,
\[
 H(Z_\tau)=\tfrac12\ln(2\pi e\nu^2)\Phi(a)-\tfrac12a\phi(a)-\Phi(-a)\ln\Phi(-a).
\]
For any jointly distributed target $U$, $I(Z_\tau;U)\in[0,\infty]$ is reference-invariant and nondecreasing in $\tau$ for a fixed joint law.
\begin{proof}
For each Borel set $A$ the event splits into uncensored values in $A$ and censored mass if $\tau\in A$. Hence
\[
 P(Z_\tau\in A)=\int_{A\cap(-\infty,\tau)}\nu^{-1}\phi((y-\mu)/\nu)\dd y+\ind_A(\tau)\Q(a).
\]
This identity for every $A$ provides the Radon--Nikodym density $p$ relative to the stated $\sigma$-finite measure: the Gaussian density below $\tau$ and $\Q(a)$ at the atom. Its log is absolutely integrable under the law by the Gaussian second moment and $0<\Q(a)<1$. Substitution $v=(y-\mu)/\nu$ yields
\[
 -\int p\ln p\dd\nu_\tau=\tfrac12\ln(2\pi\nu^2)\Phi(a)+\tfrac12\int_{-\infty}^a v^2\phi(v)\dd v-\Q(a)\ln\Q(a).
\]
Integrating $v^2\phi(v)=\phi(v)-(v\phi(v))'$ on finite intervals and taking the lower endpoint to $-\infty$ gives $\Phi(a)-a\phi(a)$ by integrability and $v\phi(v)\to0$. The claimed entropy follows. The two limits are $0$ and $\tfrac12\ln(2\pi e\nu^2)$, respectively, since $a\phi(a)\to0$ and $t\ln t\to0$ at zero.

Set $P=P_{Z_\tau,U}$, $Q=P_{Z_\tau}\otimes P_U$. If $P\not\ll Q$ define $I=+\infty$; otherwise $I=\int h\ln h\dd Q$ for $h=\mathrm dP/\mathrm dQ$. The negative part is bounded as in 1a and $h\ln h-h+1\ge0$. This definition uses neither component scale. In a dominated density computation multiplying the reference by $\alpha_1,\alpha_2>0$ on the respective pieces divides both joint and product densities by the same factor. Entropy alone shifts by $\Phi(a)\ln\alpha_1+\Q(a)\ln\alpha_2$. Finiteness cannot be required for arbitrary $U$: $U=Y^*$ puts positive joint mass on the uncensored diagonal, a product-null set by Tonelli and atomlessness.

For $\tau_1<\tau_2$, keep an uncensored value $y\le\tau_1$ and otherwise report $(\tau_1,0)$. This measurable map sends $Z_{\tau_2}$ to $Z_{\tau_1}$. Applied with identity on $U$ it pushes the two joint and product laws to their lower-threshold counterparts. If the larger KL is infinite there is nothing to prove. Otherwise the pushed likelihood ratio pulled back is $\E_Q[h\mid\sigma(\text{map})]$ by testing inverse images. Conditional Jensen for $t\ln t$ (integrable by finite KL and the negative-part bound) gives the inequality. Independence gives equality. More sharply, $U=\ind\{Y^*\le\tau_0\}$ is recovered for every $\tau\ge\tau_0$; information then stays at its positive binary entropy while cost strictly increases by Proposition 2.
\end{proof}

\prp{1c}{The scope of zero-mean gating}
Under the independent centered GP gate with finite point variances, low-only data give $\E[f_1(x)\mid\cD_0]=0$. With a high-fidelity history, only a predictive average identity holds in general.
\begin{proof}
Cauchy--Schwarz bounds $\E|\rho(x) f_0(x)|$ by the product of the second-moment square roots; $\delta(x)$ is integrable. A low-only transcript is generated by $f_0$, low noises and independent policy coins. Its joint likelihood has no gate or residual factor. Thus conditioning additionally on $f_0$ leaves $\rho,\delta$ centered, and iterated expectation gives zero. For a finite adaptive low-only branch the same conclusion follows by the likelihood factorization in 1a. For any history and integrable $f_1(x)$, the nesting $\sigma(\cD)\subseteq\sigma(\cD,Y_0)$ and the tower property give
\[
 \E_{Y_0\mid\cD}\big[\E[f_1(x)\mid\cD,Y_0]\big]=\E[f_1(x)\mid\cD]\quad\text{a.s.}
\]
The inner expectation is integrable by conditional Jensen. A randomized next design can be included in the new transcript. The displayed predictive notation uses regular conditional laws on the standard Borel observation spaces.

Take independent standard normals $F,R,\Delta,\varepsilon_0,\varepsilon_1$, $H=RF+\Delta$, $Y_1=H+\varepsilon_1$, $Y_0=F+\varepsilon_0$. Then $\Cov(F,H)=\E[R]\E[F^2]+\E[F\Delta]=0$ but $H\mid F=u\sim\cN(0,u^2+1)$. Conditional on $F=u$, the covariance of $H,Y_1$ is $u^2+1$ and $\Var(Y_1\mid F=u)=u^2+2$. Subtracting $(u^2+1)Y_1/(u^2+2)$ from $H$ gives a centered Gaussian residual independent of $Y_1$ by zero covariance. Thus, using the continuous conditional density version at $Y_1=1$,
\[
 m(u)=\E[H\mid Y_1=1,F=u]=\frac{u^2+1}{u^2+2},\qquad
 w(u)=\frac{\exp[-u^2/2-1/(2(u^2+2))]}{\sqrt{u^2+2}}.
\]
Bayes' rule gives density proportional to $w$ before the low observation and $w(u)e^{-(y_0-u)^2/2}$ afterwards; both normalizers are finite and positive by Gaussian domination. At $y_0=0$, $m$ strictly increases with $|u|$ and the additional weight strictly decreases. Their covariance is strictly negative: twice the covariance is the expectation of the product of their differences at two independent draws from the normalized $w$, strictly negative almost surely and bounded. Thus the weighted mean strictly drops. The means are continuous in the readings by dominated convergence (on compact reading intervals a constant times $e^{-u^2/2}$ dominates all numerator and denominator integrands). Hence disagreement holds on an event of positive probability, not just at one null value. Numerical integrals give $0.609127$ before and $0.573214,0.653972$ at $y_0=0,2$, respectively; the sign proof uses no quadrature.

Finally $(\rho,\delta)\mapsto(\rho+h,\delta-hf_0)$ preserves both predictors and hence the conditional observation likelihood wherever admissible, not necessarily the prior or integrated law. The gate is a regression coefficient, not a correlation.
\end{proof}

%% file: appendices/t1/maximum.tex
\prp{1d}{Conditioning on a maximum and a negative relaxed entropy difference}
\noindent\textbf{Statement.} In this proposition only, assume an independent pool $f_k\sim\cN(\mu_k,s_k^2)$, $s_k>0$, and let $S=\fmax$. At candidate $i$ take $Y^*=f_i+\varepsilon$, $\varepsilon\sim\cN(0,\sigma^2)$ independent of the pool, $\sigma>0$. Write $F_k(s)=\Phi((s-\mu_k)/s_k)$, $p_k=F_k'$, and
\[
 r_k(s)=\frac{p_k(s)}{F_k(s)}=\frac{\phi((s-\mu_k)/s_k)}{s_k\Phi((s-\mu_k)/s_k)},\qquad
 w_i(s)=\frac{r_i(s)}{\sum_k r_k(s)}.
\]
Here $r_k$ is a reverse hazard, not a correlation. A regular conditional distribution is
\[
 P_{f_i\mid S=s}=w_i(s)\delta_s+(1-w_i(s))\,\mathcal{TN}(\mu_i,s_i^2;-\infty,s].
\]
It gives finite, nonnegative information nondecreasing in $\tau$. Replacing this law by its truncated component alone can give a strictly negative entropy difference, even with exact observation convolution. In particular this occurs for $N=1$, $\mu_1=0$, $s_1=\sigma=1$, and every finite $\tau\le-6$.

\begin{proof}[Proof of the conditional law]
Ties have probability zero because every pairwise difference has positive Gaussian variance. Let $A$ denote the maximizing index. Independence gives $P(S\le s)=\prod_kF_k(s)$, so $p_S(s)=(\prod_kF_k(s))\sum_k r_k(s)>0$. For every nonnegative Borel test function $g$, partitioning according to $A$ and integrating the independent densities by Tonelli gives
\begin{align*}
 \E[g(f_i,S)\ind\{A=i\}]&=\int g(s,s)p_i(s)\prod_{k\ne i}F_k(s)\dd s,\\
 \E[g(f_i,S)\ind\{A=j\}]&=\int p_j(s)\prod_{k\notin\{i,j\}}F_k(s)
 \left(\int_{-\infty}^s g(u,s)p_i(u)\dd u\right)\dd s,\quad j\ne i.
\end{align*}
The first outer weight is $p_S(s)w_i(s)$; in the second line divide the inner integral by $F_i(s)>0$ and multiply outside by $F_i(s)$ to obtain outer weight $p_S(s)w_j(s)$. Summing proves the disintegration. The formula defines a measurable probability kernel for every finite $s$ by measurability of parameter integrals; conditional laws are unique only $P_S$-a.e. No ratio of probabilities of null events is used.

Write $K_\tau(u,\cdot)$ for the mixed observation kernel of 1b with mean $u$ and scale $\sigma$. Integrating this kernel against the displayed law gives the exact conditional density $p_s(z)$ relative to $\nu_\tau$. In particular, for $y<\tau$ its density is
\[
 w_i(s)\phi_\sigma(y-s)+(1-w_i(s))\frac{\int_{-\infty}^s\phi_\sigma(y-u)p_i(u)\dd u}{F_i(s)},
 \qquad \phi_\sigma(v)=\phi(v/\sigma)/\sigma.
\]
At the censoring atom replace $\phi_\sigma(y-u)$ by $\Phi((u-\tau)/\sigma)$, including $u=s$ in the first term. The latent winner atom is distinct from this observation atom. Tonelli for the nonnegative kernels and the disintegration give $\int p_s(z)p_S(s)\dd s=p(z)$ for $\nu_\tau$-a.e. $z$, where $p$ is the marginal density of 1b with $\nu^2=s_i^2+\sigma^2$.

\paragraph{Entropy integrability.}
For any such conditional observation density $q$, its continuous part is bounded by $D=(\sqrt{2\pi}\sigma)^{-1}$. On $q>1$, $q\log q\le q\log^+D$; on $q\le1$,
\[
 -q(y)\log q(y)\le q(y)y^2+e^{-y^2}/e
\]
by applying $-t\log t\le1/e$ to $t=q(y)e^{y^2}$. The atom contributes at most $1/e$. Thus the expected absolute log-density integral is finite by Tonelli and $\E[(Y^*)^2]<\infty$. For the relaxed kernel the conditional second moment of the latent variable is $\mu_i^2+s_i^2-s_i(\mu_i+s)b((s-\mu_i)/s_i)$, by the first two truncated Gaussian integrals in 1a--1b. Here $b(v)=O(1+|v|)$: for $v<0$, integrate $\phi$ over $[v-1/(1+|v|),v]$ to bound $\Phi(v)\ge e^{-3/2}\phi(v)/(1+|v|)$; for $v\ge0$ use $\Phi(v)\ge1/2$. The expected relaxed second moment is finite since $S^2\le\sum_k f_k^2$. This also verifies finiteness of the relaxed entropy average. Finally $\int\!\int p_s|\log p|\dd\nu_\tau\dd P_S=\int p|\log p|\dd\nu_\tau<\infty$ by Tonelli and 1b. Since $p>0$ on the reference support, Fubini now gives
\[
 H(Z_\tau)-\E_S H(Z_\tau\mid S=s)=\int\KL(P_{Z_\tau\mid S=s}\|P_{Z_\tau})\dd P_S(s)\ge0.
\]
Monotonicity follows from 1b. For correlated pools the losing component generally depends on the winner's value and the other inequalities; the independent-pool weights do not apply.
\end{proof}

\begin{proof}[Proof of strict negativity at ordinary unit scales]
Let $F,\varepsilon$ be independent standard normals and $Y=F+\varepsilon$. With $N=1$ the maximum is $F$ itself. In the relaxed integral the outer threshold $s$ is integrated against a standard normal law, while the inner distribution is that of $F$ truncated at the fixed number $s$. Put $u=\Phi(s)$, so the outer measure becomes uniform on $(0,1)$. For $y<\tau$ write
\[
 p(y)=\frac{e^{-y^2/4}}{\sqrt{4\pi}},\quad d(y)=-\ln p(y),\qquad
 q_u(y)=\frac1u\int_{-\infty}^{\Phi^{-1}(u)}\phi(v)\phi(y-v)\dd v .
\]
These are the original and relaxed continuous densities, not normalized conditional-on-failure densities. We have $0<q_u(y)\le\min\{1/\sqrt{2\pi},p(y)/u\}<1$. Consequently all continuous entropy integrands are nonnegative and each discrete entropy contribution is nonnegative. For $u\ge e^{-d(y)/2}$, $-\ln q_u(y)\ge d(y)/2$. Tonelli and direct integration of $1/u$ yield
\begin{align*}
 \int_0^1 -q_u(y)\ln q_u(y)\dd u
 &\ge \frac{d(y)}2\int_{e^{-d(y)/2}}^1q_u(y)\dd u\\
 &=\frac{d(y)}2 p(y)\,\E\left[\min\{-\ln\Phi(F),d(y)/2\}\mid Y=y\right].
\end{align*}
Indeed, for each latent $v$ the lower limit becomes $\max\{\Phi(v),e^{-d(y)/2}\}$, and $\phi(v)\phi(y-v)/p(y)$ is the conditional density by positivity of $p$. Completing the square gives $F\mid Y=y\sim\cN(y/2,1/2)$. With conditional probability $1/2$, $F\le y/2$. For $y\le-6$ on this event,
\[
 -\ln\Phi(F)\ge y^2/8,\qquad d(y)/2\ge y^2/8.
\]
The first inequality uses $\Phi(-t)\le e^{-t^2/2}$ for $t\ge0$, obtained by Markov's inequality on the standard normal exponential with parameter $t$. The expected minimum is therefore at least $y^2/16$. Thus the averaged relaxed continuous entropy density is at least $p(y)d(y)y^2/32\ge(9/8)p(y)d(y)$. Let $P_-=\Pr(Y<\tau)>0$ and $A=\int_{-\infty}^\tau p(y)d(y)\dd y$. With the same mixed reference as 1b,
\begin{align*}
 \widetilde I_{\mathrm{relax}}(\tau)
 &\le A-(1-P_-)\ln(1-P_-)-\tfrac98 A\\
 &\le P_- - A/8 \le P_-[1-d(\tau)/8]<0.
\end{align*}
Here $-t\ln t\le1-t$, $d(y)\ge d(\tau)>8$ for $y\le\tau\le-6$, and all entropies are finite by the preceding bounds. This proof uses neither a zero-noise limit nor numerical quadrature.
\end{proof}

\paragraph{What fails.} Let $Q_s$ be the relaxed law and $\bar Q=\int Q_s\dd P_S$. Jensen still gives $H(\bar Q)\ge\E H(Q_s)$, not the inequality with $H(P_{Z_\tau})$. Indeed for $N=1$ the averaged relaxed latent density is $\phi(v)[-\ln\Phi(v)]$ by Tonelli, not $\phi(v)$. Under the unit example the relaxed failure probability is strictly greater than the original one: for every finite $s$, conditioning on $F\le s$ strictly increases the expectation of the strictly decreasing function $\Phi(\tau-F)$. Thus even component rescaling can change the relaxed difference. Translating the latent mean at a fixed cutoff changes the censoring mass; a simultaneous translation of observation and cutoff does not. A quadrature implementation of the correct mixture is not itself guaranteed nonnegative.

%% file: appendices/t1/cost_calibration.tex
\prp{2}{Expected cost and cutoff optimization}
For the predictive law $Y^*\sim\cN(\mu_1,\nu^2)$ with $\nu>0$, $L=e^{Y^*}$ and $c=e^\tau>0$,
\[
 \Cbar(c)=\fix+\run\left[e^{\mu_1+\nu^2/2}\Phi\!\left(\frac{\tau-\mu_1-\nu^2}{\nu}\right)
 +c\Phi\!\left(\frac{\mu_1-\tau}{\nu}\right)\right].
\]
This is exact for that law, not automatically for a moment-matched approximation to a non-Gaussian predictive law.
\begin{proof}
Split $\min(L,c)=L\ind\{Y^*\le\tau\}+c\ind\{Y^*>\tau\}$. The first term integrates using
\[
 y-\frac{(y-\mu_1)^2}{2\nu^2}=\mu_1+\frac{\nu^2}2-\frac{(y-\mu_1-\nu^2)^2}{2\nu^2}.
\]
Integrating up to $\tau$ gives the first summand; integrating over the full line also proves $\E L=e^{\mu_1+\nu^2/2}<\infty$. The second term gives the stated survival probability. Smoothness on $(0,\infty)$ follows from the formula. For fixed $c>0$ the difference quotients of $\min(L,c)$ in $c$ are bounded in absolute value by one and converge to $\ind\{L>c\}$ except on the null set $L=c$. Dominated convergence gives
\[
 \Cbar'(c)=\run\Pr(L>c)>0,\qquad
 \frac{\mathrm d}{\mathrm d\tau}\Cbar(e^\tau)=\run e^\tau\Pr(L>e^\tau).
\]
At zero use $0\le\min(L,c)\le c$; at infinity use domination by integrable $L$ and pointwise convergence. The two cost limits are $\fix$ and $\fix+\run e^{\mu_1+\nu^2/2}$. The latter need not hold for a product-GP law: for independent standard normals $R,F$, Tonelli and Gaussian integration give $\E e^{RF}=\E e^{F^2/2}=\infty$.
\end{proof}

\paragraph{Optimization claim and correction.}
Let $l=\tau_{\min}<u=\tau_{\max}$, $C(\tau)=\Cbar(e^\tau)>0$, and $g=I/C$ be finite continuous on $[l,u]$. The extreme value theorem gives attainment. At a differentiable interior maximum Fermat's rule yields
\[
 0=C(\tau)^2g'(\tau)=I'(\tau)C(\tau)-I(\tau)C'(\tau).
\]
If $g'_+(l)>0$ and $g'_-(u)<0$, then nearby points to the right of $l$ and left of $u$ have strictly higher values than those endpoints, by the definitions of the derivatives. Every maximizer is then strictly inside. This need not be a \emph{strict local maximum}: on $[0,3]$, $g(t)=1-(1-t)_+^2-(t-2)_+^2$ satisfies those signs but is flat on $[1,2]$ (here $v_+=\max(v,0)$). Strict concavity in addition gives a unique strict global maximum, since two maxima would have a strictly better midpoint. Alternatively, a positive-to-negative derivative crossing suffices locally by the mean value theorem. Without the signs, both endpoints must be checked: the binary target of 1b gives the left endpoint on $[\tau_0,u]$; even $I=C^2$ gives the right endpoint under the stated functional assumptions. A singleton interval needs no derivative condition. On a discrete cutoff set compare all admissible values.

\prp{3a}{Fisher information and fixed-cutoff calibration}
For fixed $\sigma_1>0$ and finite $a=(\tau-f)/\sigma_1$, the information about the scalar location $f$ satisfies
\[
 J(f)\sigma_1^2=\Phi(a)-a\phi(a)+\frac{\phi(a)^2}{\Q(a)}>\Phi(a),\qquad
 \lim_{a\to+\infty}J(f)\sigma_1^2=1.
\]
\begin{proof}
Use the fixed support and mixed density of 1b. With $V=(Y^*-f)/\sigma_1$ and $h(a)=\phi(a)/\Q(a)$, the score times $\sigma_1$ equals $V$ if $V\le a$ and $h(a)$ otherwise. This is direct differentiation of each log density; no differentiation under an integral is used. It has mean $-\phi(a)+\Q(a)h(a)=0$ and finite second moment. Integrating its square gives the formula by 1b. The excess over $\Phi(a)$ is $\phi(a)[h(a)-a]>0$ since
\[
 \phi(a)-a\Q(a)=\int_a^\infty(v-a)\phi(v)\dd v>0.
\]
The atom itself contributes $\phi(a)^2/\Q(a)>0$. By Cauchy--Schwarz this term is at most $\int_a^\infty v^2\phi(v)\dd v$, tending to zero by domination by the integrable second-moment density. The continuous contribution tends to one by the same argument. Moreover the normalized score is $\E[V\mid Z_\tau]$, so conditional Jensen also gives $J(f)\sigma_1^2\le1$.
\end{proof}

\paragraph{Calibration claim.} Work conditionally on fixed finite $f_k=f_1(x_k)$ with common known $\sigma_1$. At a fixed finite validation cutoff $\tau_0$, use fresh independent observations chosen before their noise is seen. For each arm realize an infinite independent validation stream with success (failure-event) probability $p_k=\Phi((\tau_0-f_k)/\sigma_1)\in(0,1)$. Only its prefixes may be used, not retrospectively selected outcomes. For $n\ge1$ let
\[
 \bar e_{k,n}=n^{-1}\sum_{j=1}^n e_{k,j},\quad
 \hat p_{k,n}=\operatorname{clip}(\bar e_{k,n},\epsilon_n,1-\epsilon_n),\quad
 \hat f_{k,n}=\tau_0-\sigma_1\Phi^{-1}(\hat p_{k,n}),
\]
where $0<\epsilon_n<1/2$ and $\epsilon_n\to0$. At budget $B$ use $n=n_k(B)$ for each $k$ and suppress $n$ in hats. Break ties by smallest index. If $\min_k n_k(B)\to\infty$ almost surely, then
\[
 \max_k|\hat f_k-f_k|\longrightarrow0,\qquad
 0\le\fmax-f_1(\hat x_B)\le2\max_k|\hat f_k-f_k|\longrightarrow0\quad\text{a.s.},
\]
where $\hat x_B$ maximizes $\hat f_k$. The statement concerns this recommendation, not an arbitrary surrogate maximizer.
\begin{proof}
The strong law applies to each bounded i.i.d. stream. The intersection of its $N$ probability-one events and the divergence event has probability one. On it any random prefix lengths tending to infinity preserve convergence pathwise. Since $p_k$ is interior, clipping eventually leaves the mean unchanged and the inverse normal CDF is continuous there. Finiteness of $N$ gives uniform convergence. For a true maximizing index $k^*$ and recommended $\hat k$,
\[
 f_{k^*}-f_{\hat k}=(f_{k^*}-\hat f_{k^*})+(\hat f_{k^*}-\hat f_{\hat k})+(\hat f_{\hat k}-f_{\hat k}),
\]
whose middle term is nonpositive. For random latent values the conditional probability-one conclusion integrates to one whenever the divergence assumption holds almost surely, by disintegration.
\end{proof}

\paragraph{A simultaneous finite-sample bound.}
For $0<\eta<1$ define
\[
 b_n=\sqrt{\frac{\ln(2Nn(n+1)/\eta)}{2n}},\qquad
 d_k=\min(p_k,1-p_k)=\Phi(-t_k),\qquad t_k=|f_k-\tau_0|/\sigma_1.
\]
With probability at least $1-\eta$, for all $k,n\ge1$ with $\epsilon_n\le d_k$ and $b_n\le d_k/2$,
\begin{equation}\label{eq:cal}
 |\hat f_{k,n}-f_k|\le\frac{\sigma_1 b_n}{\phi(\Phi^{-1}(d_k/2))}
 \le 2\sqrt{2\pi}\,\sigma_1 e^{t_k^2/2} b_n .
\end{equation}
\begin{proof}
For each fixed prefix, two-sided Hoeffding for independent $[0,1]$ observations gives failure probability at most $2e^{-2nb_n^2}=\eta/[Nn(n+1)]$. Sum over $k,n$ using $\sum_{n\ge1}1/[n(n+1)]=1$. No conditioning on a data-dependent count occurs. On this event clipping onto an interval containing $p_k$ cannot increase its distance from $p_k$. The segment between $p_k$ and $\hat p_{k,n}$ lies in $[d_k/2,1-d_k/2]$. The inverse function theorem gives derivative $1/\phi(\Phi^{-1}(v))$; symmetry and unimodality put its maximum at the endpoints. The mean value theorem proves the first inequality. Put $z=-\Phi^{-1}(d_k/2)>t_k$. Since $h'(v)=h(v)(h(v)-v)>0$ by the positive integral above,
\[
 \phi(z)=h(z)d_k/2\ge h(t_k)d_k/2=\phi(t_k)/2.
\]
This proves the second inequality. For $t_k\ge1$, $\phi(t_k)t_k/(1+t_k^2)\le d_k\le\phi(t_k)/t_k$: integrate $\Q(t)=\phi(t)/t-\int_t^\infty\phi(v)/v^2\dd v$ by parts (the upper boundary vanishes), then bound the integral by $\Q(t)/t^2$. Thus the sufficient condition $n\ge2\ln(2Nn(n+1)/\eta)/d_k^2$ includes a factor of order $t_k^2e^{t_k^2}$. This is a cost of the Hoeffding argument, not a minimax lower bound. The actual probability of zero failures in a fixed prefix is $(1-p_k)^n$, at least $1-np_k$ by the union bound. This already explains poor resolution when $f_k\gg\tau_0$.
\end{proof}
For small prefixes the same event always gives a finite bound: apply the increasing clipping map to $\bar e_{k,n}\in[p_k-b_n,p_k+b_n]$, transform both endpoints by the decreasing inverse link, and take the larger absolute error relative to $f_k$. Equation~\eqref{eq:cal} is the sharper interior statement. If an arm has no observations the estimator is undefined; collect one validation per arm before using this recommendation.

%% file: appendices/t1/ucb.tex
\prp{3b}{Finite-budget guarantees for a width-guarded iCMF-UCB}
\noindent\textbf{Restriction.} A model and an acquisition name do not specify a policy. We give an explicit companion algorithm. Its confidence sets use a constrained Tobit fit, not posterior standard deviations from a variational fit. The determinant below controls a design matrix, not the mutual information of a censored GP. The construction follows the optimism and self-normalization ideas of \cite{gpucb,linear}; we supply the concentration argument to account for the observation channel and adaptive stopping.

\paragraph{Assumptions and representation.}
For fixed known columns $b_{mk}\in\R^p$ suppose $f_m(x_k)=b_{mk}^\top\theta_*$, $m=0,1$. Put $x_{mk}^{\rm sc}=b_{mk}/\sigma_m$ and $L_x=\max_{m,k}\|x_{mk}^{\rm sc}\|_2>0$. This scaled design vector is not the recipe $x_k$. For known gates take $p=2N$, $b_{mk}=K^{1/2}d_{mk}$ from 1a and $\theta_*=K^{-1/2}\zv$. Assume known $S_0>0$, $M>0$ such that
\[
 \theta_*\in\Theta=\{\theta:\|\theta\|_2\le S_0,\ |b_{1k}^\top\theta|\le M\text{ for all }k\}.
\]
We work conditionally on this fixed truth, not under a falsely bounded Gaussian prior. For the whitened known-gate Gaussian prior one may use $S_0=\sqrt{2p\ln(2p/\eta_0)}$ and $M=S_0\max_k\|b_{1k}\|_2$ for $0<\eta_0<1$: a Gaussian tail bound and union over coordinates give failure probability at most $\eta_0$. Integrating the conditional theorem then costs an additional $\eta_0$ in failure probability. This does not truncate the observation noises.

Let $\cC\subset(0,\infty)$ be finite nonempty, $\tau_{\min}=\min_{c\in\cC}\ln c$, $\tau_{\max}=\max_{c\in\cC}\ln c$. For a high action at log cutoff $\tau$, put
\begin{equation}\label{eq:curv}
 a_-(\tau)=\frac{\tau-M}{\sigma_1},\qquad
 \kappa_{\min}(\tau)=\frac{h'(a_-(\tau))}{\sigma_1^2},\qquad
 \omega= h'(a_-(\tau_{\min})),\qquad h(a)=\frac{\phi(a)}{\Q(a)}.
\end{equation}
We show below that $0<\omega<1$. At a fixed largest cutoff the uniform standardized curvature is instead $h'((\tau_{\max}-M)/\sigma_1)$. Using this larger constant for arbitrary smaller cutoffs is not justified.

\paragraph{Budget convention.}
For realized costs $C_t$ in Section~\ref{sec:setup} define
\[
 C_{\min}=\min\{\lambda_0,\fix\}>0,\qquad
 C_{\max}=\max\{\lambda_0,\fix+\run\max\cC\}.
\]
The policy continues exactly while the remaining budget is at least $C_{\max}$; it then charges only actual cost, leaving a possible final reserve. This conservative rule permits all actions at each started round. Write $T=T(B)$ for the completed count. Define $n_-=\lfloor B/C_{\max}\rfloor$, $n_+=\lfloor B/C_{\min}\rfloor$. We state the nontrivial result for $B\ge C_{\max}$; for smaller budgets any recommendation incurs at most $2M$ and there are no rounds under this rule.

\paragraph{Estimator and policy.}
Fix $\lambda\ge L_x^2$ with $\lambda>0$, confidence error $0<\eta<1$, and guard $G\ge\sigma_1$. After $t$ completed rounds let $X_j=x_{m_j k_j}^{\rm sc}$, $\ell_j(\theta)$ the row log likelihood at $b_{m_j k_j}^\top\theta$, and
\begin{align*}
 V_t&=\lambda I_p+\sum_{j\le t}X_jX_j^\top,\qquad D_t=\ln\frac{\det V_t}{\det(\lambda I_p)},\\
 \hat\theta_t&=\arg\min_{\theta\in\Theta}\left\{F_t(\theta):=\frac{\lambda}{2}\|\theta\|_2^2-\sum_{j\le t}\ell_j(\theta)\right\},\\
 \beta_t&=\frac{\sqrt{D_t+2\ln(1/\eta)}+\sqrt\lambda S_0}{\omega},\qquad
 W_t(k)=\normm{b_{1k}}{V_t^{-1}},\quad \normm{v}{A}=\sqrt{v^\top A v}.
\end{align*}
At round $t$ select the smallest maximizing index
\[
 k_t\in\arg\max_k\left\{b_{1k}^\top\hat\theta_{t-1}+\beta_{t-1}W_{t-1}(k)\right\}.
\]
At that same candidate, choose a fidelity and (if high) cutoff predictably, subject to
\begin{equation}\label{eq:guard}
 W_{t-1}(k_t)\le G\normm{X_t}{V_{t-1}^{-1}}.
\end{equation}
High fidelity always qualifies since $b_{1k}=\sigma_1 x_{1k}^{\rm sc}$. For example, among eligible actions maximize the predicted curvature-weighted squared width per estimated cost: use weights $1$ for low and $h'(a_-(\ln c))$ for high, widths $\|X_t\|_{V_{t-1}^{-1}}$, and positive predicted costs (or worst-case costs), with fixed tie breaking. The theorem needs only predictability and \eqref{eq:guard}, not accuracy of the cost estimate. Compactness and strict convexity give a unique fit. It is measurable: minimize over a growing finite prefix of a countable dense subset of $\Theta$ with fixed ties; continuity and compactness make every subsequential limit the unique minimizer. The limit of these measurable fits is measurable.

\paragraph{Guarantee.}
Record the pre-query certificate $q_t=2\beta_{t-1}W_{t-1}(k_t)$. Recommend $\hat x_B=x_{k_{t_*}}$, $t_*=\min\arg\min_{1\le t\le T} q_t$. Define the gap of a query at either fidelity against the high-fidelity objective as $\Delta_t=\fmax-f_1(x_{k_t})$. With probability at least $1-\eta$, simultaneously for all completed prefixes of the policy, hence at the random count $T$,
\begin{align}
 R_T:=\sum_{t=1}^T\Delta_t&\le 2G\beta_T\sqrt{2TD_T}, &
 r_B:=\fmax-f_1(\hat x_B)&\le 2G\beta_T\sqrt{2D_T/T}.\label{eq:reg}
\end{align}
In particular, set $D_+=p\ln(1+n_+L_x^2/(p\lambda))$ and $\beta_+=(\sqrt{D_++2\ln(1/\eta)}+\sqrt\lambda S_0)/\omega$. Then
\begin{align*}
 R_T&\le 2G\beta_+\sqrt{2n_+D_+},\qquad
 r_B\le\min\{2M,2G\beta_+\sqrt{2D_+/n_-}\},\\
 \sum_{t=1}^T C_t\Delta_t&\le C_{\max}R_T.
\end{align*}
For fixed problem constants these bounds are $O(\sqrt B\log B)$ and $O(\log B/\sqrt B)$ for cumulative and simple regret. The simple bound is for the stated observable certificate rule, not an unobservable best true value or a final posterior-mean rule.

\begin{proof}
\textit{Step 1: sharp worst-row curvature.} For a high row let $a=(\tau-f)/\sigma_1$. An exact failure contributes $-\partial_f^2\ell=1/\sigma_1^2$; the censored log probability is $\ln\Q(a)$ and contributes $h'(a)/\sigma_1^2$. We give a proof of strict increase of $h'$, needed to locate its infimum. If $V$ is standard normal and $W$ has law $V-a$ given $V>a$, truncated Gaussian integration gives
\[
 \E W=h(a)-a,\quad \Var(W)=1+ah(a)-h(a)^2=1-h'(a)>0.
\]
Indeed $\int_a^\infty v\phi(v)\dd v=\phi(a)$ and $\int_a^\infty v^2\phi(v)\dd v=\Q(a)+a\phi(a)$, with vanishing boundary terms. Since $h'(a)=h(a)(h(a)-a)>0$, its survival function $S_W(v)=\Q(a+v)/\Q(a)$ has strictly increasing hazard $h(a+v)$. For $u,v>0$ integrate the hazard over $[u,u+v]$ and $[0,v]$ to obtain $S_W(u+v)<S_W(u)S_W(v)$. Tonelli applied to nonnegative tail integrals yields
\[
 \tfrac12\E W^2=\int_0^\infty\!\int_0^\infty S_W(u+v)\dd u\dd v
 <\left(\int_0^\infty S_W(u)\dd u\right)^2=(\E W)^2.
\]
The quantities are finite by Gaussian tails. Thus $\Var(W)<(\E W)^2$; differentiating the explicit quotient twice gives $h''(a)=h(a)[(h(a)-a)^2-\Var(W)]>0$. This proves \eqref{eq:curv} for the infimum over all outcomes and $|f|\le M$. In particular if $b=(M-\tau_{\max})/\sigma_1\to+\infty$, then
\[
 \sigma_1^2\kappa_{\min}(\tau_{\max})=\frac{\phi(b)}{\Phi(b)}\left(b+\frac{\phi(b)}{\Phi(b)}\right)\sim b\phi(b).
\]
This is observed worst-case curvature, not expected Fisher information. Standardizing the designs, for all $\theta\in\Theta$ we have $\nabla^2F_t(\theta)\succeq\lambda I_p+\omega\sum_{j\le t}X_jX_j^\top\succeq\omega V_t$.

\medskip\noindent\textit{Step 2: conditional score tails.} Let $\mathcal F_{j-1}$ contain all completed history and any policy coins for the next action (one can pre-sample the independent coins). The design and cutoff are known before the independent standardized noise $V_j$ is drawn. At the truth, $\nabla\ell_j(\theta_*)=X_j\xi_j$, where $\xi_j=V_j$ for low or an observed failure, and $\xi_j=h(a_j)$ for a censoring atom at the true $a_j$. By the tail integral above this is the conditional expectation of $V_j$ given $\mathcal F_{j-1}$ and the observed row. The cost is also determined by that row and the action. Thus for each real $u$, by conditional Jensen and the Gaussian moment generating function,
\[
 \E[e^{u\xi_j}\mid\mathcal F_{j-1}]\le\E[e^{uV_j}\mid\mathcal F_{j-1}]=e^{u^2/2}.
\]
This holds also at any finite predictable $u$ by the conditional Gaussian kernel (or localization to bounded $u$). For fixed test vectors below these arguments are bounded since the designs are finite.

\medskip\noindent\textit{Step 3: simultaneous confidence.} Analyze the unrestricted sequence before imposing the budget, or extend the stopped sequence by zero design and zero score. Put $S_t=\sum_{j\le t}X_j\xi_j$. For fixed $v\in\R^p$,
\[
 M_t(v)=\exp\{v^\top S_t-\tfrac12v^\top(V_t-\lambda I_p)v\}
\]
is a nonnegative supermartingale starting at one by Step 2 with $u=v^\top X_j$. Mix against $\cN(0,\lambda^{-1}I_p)$; conditional Tonelli applies by joint measurability and nonnegativity, and the mixture has expectation at most one. Completing the square in the positive definite Gaussian integral gives
\[
 M_t=\left(\frac{\det(\lambda I_p)}{\det V_t}\right)^{1/2}
 \exp\{\tfrac12\normm{S_t}{V_t^{-1}}^2\}.
\]
If $\zeta$ is the first $t$ with $M_t\ge1/\eta$, then $\E M_{\zeta\wedge n}\le1$: sum the integrable increments up to $n$ multiplied by the predictable indicators $\ind\{\zeta\ge j\}$. Hence $\Pr(\zeta\le n)\le\eta$ by nonnegativity. Continuity from below as $n\to\infty$ gives, with probability at least $1-\eta$, simultaneously for all $t$,
\[
 \normm{S_t}{V_t^{-1}}\le\sqrt{D_t+2\ln(1/\eta)}.
\]
No fixed-time confidence statement is evaluated at a random count without this step.

\medskip\noindent\textit{Step 4: from scores to confidence sets.} Write $v_t=\hat\theta_t-\theta_*$. The segment between the two points lies in convex $\Theta$. Integration of the continuous Hessian on this segment and the constrained first-order condition $v_t^\top\nabla F_t(\hat\theta_t)\le0$ yield
\begin{align*}
 \omega\normm{v_t}{V_t}^2
 &\le v_t^\top[\nabla F_t(\hat\theta_t)-\nabla F_t(\theta_*)]
 \le v_t^\top(S_t-\lambda\theta_*)\\
 &\le\normm{v_t}{V_t}\left(\normm{S_t}{V_t^{-1}}+\sqrt\lambda S_0\right).
\end{align*}
The last line uses matrix Cauchy--Schwarz and $V_t\succeq\lambda I_p$. Dividing if the norm is positive, and taking the zero case directly, gives $\normm{v_t}{V_t}\le\beta_t$. Thus each high predictor error is at most $\beta_t W_t(k)$ on the same event.

\medskip\noindent\textit{Step 5: optimism and accumulation.} At round $t$, the optimal true value is bounded by its upper confidence index, hence by the selected upper index. Subtracting the selected lower index gives $0\le\Delta_t\le q_t\le 2G\beta_{t-1}u_t$ where $u_t=\normm{X_t}{V_{t-1}^{-1}}\le L_x/\sqrt\lambda\le1$. By the determinant lemma,
\[
 \sum_{t=1}^T u_t^2\le 2\sum_{t=1}^T\ln(1+u_t^2)=2D_T,
\]
using $z\le2\ln(1+z)$ on $[0,1]$ by differentiation. Thus $D_t$ and $\beta_t$ are nondecreasing. Cauchy--Schwarz bounds $\sum q_t$ by $2G\beta_T\sqrt{2TD_T}$. The recommended gap is at most $\min_t q_t\le T^{-1}\sum q_t$, proving \eqref{eq:reg}.

\medskip\noindent\textit{Step 6: hard budget.} The decision to start a round is predictable. Pathwise, $TC_{\min}\le\sum C_t\le B$ and $B-\sum C_t<C_{\max}$, whence $T>B/C_{\max}-1$ and $n_-\le T\le n_+$. The eigenvalue arithmetic--geometric mean inequality gives $D_T\le p\ln(1+TL_x^2/(p\lambda))\le D_+$. Substitute these inequalities in the simultaneous bounds. The weighted claim follows because each gap is nonnegative. Neither independence between costs and outcomes nor an exchange of a random sum with expectation was used.
\end{proof}

\paragraph{Limits and an optional refinement.}
One may replace $\omega$ in each $\beta_t$ by the minimum standardized curvature seen among high cutoffs through $t$ (include 1 in the minimum). It is predictable for the next action and nonincreasing, so Steps 4--5 still apply. More sharply, for each row let $w_j=1$ for low or exact observations and $w_j=h'(a_-(\tau_j))$ for censored observations. Set $A_t=\lambda I_p+\sum_{j\le t}w_jX_jX_j^\top$ and $\omega_t=\lambda_{\min}(V_t^{-1/2}A_tV_t^{-1/2})$. The running minimum of $\omega_t$ also works by the same Hessian inequality; no outcome-dependent weights enter the score supermartingale. If only a subset of high queries uses $\tau_{\max}$, a design coverage condition, not a mere count, is needed to replace the worst cutoff by a larger curvature.

\paragraph{Unknown gates and non-transfer.}
Unknown M1/M2 coefficients times unknown low values are bilinear, not a fixed linear design. Conditioning on a data-fitted gate is not the known-gate theorem. A conservative finite-pool alternative takes $\theta_*=(\mathbf f_0,\mathbf f_1)$ and fixed coordinate selectors, with a valid norm bound (e.g., $S_0=\sqrt{N(M_0^2+M^2)}$ when $|f_0|\le M_0$). This retains the bound but does not prove a gain from transfer. A bound on $\rho$ alone does not bound Gaussian residuals. Without a guard or other coverage rule, even a known zero gate and two candidates with high means $(a,0)$ or $(0,a)$, $0<a\le M$, give identical low-only transcripts for the same low means. The two expected simple regrets sum to $a$ for any low-only recommendation, and the two expected query regrets sum to $a\lfloor B/\lambda_0\rfloor$ if all affordable low queries are used. Thus one cannot infer vanishing regret from the observation model alone, nor a speedup from \eqref{eq:reg}.

%% file: appendices/app_exp_details.tex
\section{Experimental Details, Runtime Profile, and Reproducibility}
\label{app:exp_details}

\paragraph{Implementation, tests, and reproducibility entry point.}
All algorithms are implemented in NumPy/SciPy (with an optional PyTorch quadrature helper for exact C-BALD) inside \texttt{code/D8\_iCMFBO/icmfbo/}.
Complete installation, data-provenance, experiment, auto-table, and PDF compilation commands are documented in \texttt{REPRODUCE.md} (using environment variable \texttt{D8\_DATA\_ROOT} rather than hardcoded paths).
All 42 automated \texttt{pytest} tests verify: (i)~strict convexity of the fixed-$\beta$ Tobit MAP objective and autograd gradient/Hessian agreement; (ii)~4th-order extreme-tail inverse Mills asymptotics ($z < -30$); (iii)~pathwise nonnegativity and cutoff monotonicity of \texttt{T2} MES/JES/PES; (iv)~zero-covariance positive MI under symmetric mixture gates (Proposition~\ref{prop:mf_transfer}); (v)~joint permutation across mixture components in the posterior sampler; (vi)~exact mixture expected cost equality; (vii)~location-marginalized vs.\ pair-averaged local-truncation ordering; (viii)~strictly causal anytime interpolation and hard budget feasibility; and (ix)~MATR policy parsing (including \texttt{4C(31\%)-5} $\to C_2=5.0$\,C) and exact $\mathrm{RMST}_{875}$ fast-charging pool identifiability.
Independent pure-SciPy scripts \texttt{check\_proofs.py} and \texttt{check\_t2.py} verify all analytical counterexamples and T2 convergence curves without importing \texttt{icmfbo}.

\paragraph{Hyperparameters, prior conventions, and measured wall times.}
In the synthetic data generator (Sections~\ref{sec:exp_sf}--\ref{sec:exp_mf}), latent functions use RBF kernels with lengthscale $0.35$, outputscales $(1.0, 0.35)$ for $(f_0, \delta)$, and observation noise $\sigma_0 = 0.15, \sigma_1 = 0.40$.
In the fitted GP models (\texttt{FinitePoolCensoredModel} defaults), both $k_0$ and $k_\delta$ use lengthscale $0.35$ and unit outputscale ($1.0$) with gate prior $\sigma_\beta = 1.0$; note that \texttt{M0} uses effective high-fidelity prior variance $2.0$ (standard deviation $\sqrt{2}$) rather than literally fixing $\rho=0$ inside \texttt{M1}'s prior, and \texttt{M2} applies box bounds and numerical Hessian eigenvalue clipping on $\beta$.
For \texttt{T2}, $M=256$ stratified jointly permuted draws, $B=16$ equal-rank bins (MES), up to $B_{\mathrm{sub}}=4$ within-winner sub-bins capped at $\lfloor n_a / 6 \rfloor$ (JES), and $K=40$ shared output grid edges plus exact cutoff insertions are used; \texttt{F1} and \texttt{F1}$_{\text{loc}}$ draw $K_{\mathrm{TS}}=64$ paths from the matching Gaussian $\cN(\mu_1, \Sigma_1)$ with 48-point Gauss--Legendre quadrature per cutoff.
Measured per-step mean wall times from our v2 runs (single BLAS thread per worker, $N=30, L=4$ cutoffs) are:
\emph{Single-fidelity (\texttt{M0})}: model fit $5.5$--$7.3$\,ms, \texttt{G: C-BALD} $3.7$\,ms, \texttt{A/B/C} $24.2$--$25.0$\,ms, \texttt{T2} MES/JES/PES $47.6$--$52.3$\,ms, \texttt{F1} pair $61.5$\,ms, \texttt{F1}$_{\text{loc}}$ $65.4$\,ms.
\emph{Multi-fidelity (\texttt{M2}, $R=3$, 7-node cubature)}: model fit $119$--$168$\,ms, \texttt{T2 MES} $83.2$\,ms, \texttt{A} $111.7$\,ms, \texttt{F1} pair $143.6$\,ms, \texttt{F1}$_{\text{loc}}$ $145.5$\,ms.

\paragraph{Complete paired statistics for Experiment 1 (40 fresh seeds \texttt{1000--1039}) and Cross-Setting \texttt{Tobit-EI} Family.}
Within the single pre-specified 12-comparison Holm family against \texttt{D: T2 MES} ($0.7296 \pm 0.1164$, excluding decision-identical \texttt{A} clip-0), Table~\ref{tab:exp1_sf} lists exact $p_{\mathrm{raw}}$ and $p_{\mathrm{Holm}}$ for every baseline.
Selected paired mean differences ($\Delta = \text{baseline} - \texttt{D}$, 95\% bootstrap CI, wins/ties/losses):
vs.\ \texttt{Random}: $+0.3977$ $[+0.177, +0.649]$, 26W/5T/9L, $p_{\mathrm{Holm}}=0.0406$;
vs.\ \texttt{Tobit-EI}: $+0.4119$ $[+0.173, +0.667]$, 26W/4T/10L, $p_{\mathrm{Holm}}=0.0406$;
vs.\ \texttt{Tobit-UCB}: $+0.3438$ $[+0.137, +0.569]$, 24W/8T/8L, $p_{\mathrm{raw}}=0.0050, p_{\mathrm{Holm}}=0.0503$;
vs.\ \texttt{A: Relaxed}: $+0.3673$ $[+0.111, +0.641]$, 24W/6T/10L, $p_{\mathrm{raw}}=0.0169, p_{\mathrm{Holm}}=0.1523$;
vs.\ \texttt{C: Indep.\ Atom}: $+0.0060$ $[-0.246, +0.246]$, 19W/5T/16L, $p_{\mathrm{raw}}=0.8779, p_{\mathrm{Holm}}=1.0000$;
vs.\ \texttt{F1}: $+0.0221$ $[-0.194, +0.258]$, 14W/10T/16L, $p_{\mathrm{raw}}=0.7457, p_{\mathrm{Holm}}=1.0000$.
In the separate pre-specified 2-step mechanism family: \texttt{A$\to$B} ($+0.1691$ $[-0.021, +0.353]$, 22W/6T/12L, $p_{\mathrm{raw}}=0.0696, p_{\mathrm{Holm}}=0.0958$) and \texttt{B$\to$C} ($+0.1922$ $[+0.026, +0.378]$, 21W/9T/10L, $p_{\mathrm{raw}}=0.0479, p_{\mathrm{Holm}}=0.0958$).
To answer directly how every consistent \texttt{T2} configuration compares against the simplest strong baseline across all eight experimental settings, Table~\ref{tab:tobit_ei_family} reports a dedicated Holm--Bonferroni family with fixed-cutoff \texttt{Tobit-EI} as the common reference.

\input{tables/tab_tobit_ei_family}

\paragraph{MATR natural right-censoring ledger and fast-charging pool accounting.}
Across all 180 audited physical cells (4 batches), 1 cell is a documented faulty channel (\texttt{2018-04-12\_c37}), 172 cells reached 80\% SOH (84 assigned $\mathrm{max\_cycle}+1$ when halting at $0.880$--$0.885$\,Ah), and 7 cells are naturally right-censored ($Q_{\mathrm{end}} > 0.885$\,Ah; documented as removable in \texttt{severson\_LoadData.m}):
Batch \texttt{2017-05-12}: \texttt{c08} (\texttt{5.4C(40\%)-3.6C}, 878 cyc, $0.9690$\,Ah, $11.21$\,min), \texttt{c10} (\texttt{5.4C(50\%)-3C}, 905 cyc, $0.9610$\,Ah, $11.73$\,min), \texttt{c12} (\texttt{5.4C(50\%)-3.6C}, 901 cyc, $0.9131$\,Ah, $10.65$\,min), \texttt{c13} (\texttt{5.4C(50\%)-3.6C}, 896 cyc, $0.9231$\,Ah, $10.74$\,min), \texttt{c22} (\texttt{6C(30\%)-3.6C}, 890 cyc, $0.9633$\,Ah, $11.43$\,min);
Batch \texttt{2018-04-12}: \texttt{c23} (\texttt{4.8C(80\%)-4.8C}, 2,189 cyc, $0.9370$\,Ah, $11.04$\,min) and \texttt{c32} (\texttt{4.8C(80\%)-4.8C}, 2,237 cyc, $0.9739$\,Ah, $11.04$\,min).
Under the physical fast-charging filter $t_{\mathrm{charge}} \le 11.0$\,min ($N=56$ protocols, 98 cells), both naturally right-censored cells belonging to that constraint set (\texttt{2017-05-12\_c12/c13}) are retained with exact $\mathrm{RMST}_{875} = \log 875$, and realized censoring events are logged separately as natural early stops (0--1 per 20 seeds), active cutoff hits (23--119 per 20 seeds), and observed failures (39--198 per 20 seeds).

%% file: tables/tab_tobit_ei_family.tex
\begin{table}[ht]
\centering
\caption{Cross-setting comparison against fixed-cutoff \texttt{Tobit-EI} as common reference (one Holm--Bonferroni family per setting across all consistent \texttt{T2} policies). Negative $\Delta = \text{policy} - \texttt{Tobit-EI}$ indicates improvement over \texttt{Tobit-EI}; bold Holm $p$-values mark $p_{\text{Holm}}<0.05$ (significant improvements on all four synthetic benchmarks; no \texttt{T2} policy improves significantly on any of the four battery settings, whereas 4-parameter \texttt{M2} gates significantly underperform on four battery comparisons).}
\label{tab:tobit_ei_family}
\scriptsize\setlength{\tabcolsep}{3.0pt}
\begin{tabular}{@{}lrrrrp{4.7cm}@{}}
\toprule
Setting & \texttt{Tobit-EI} & Best \texttt{T2} (Mean) & $\Delta$ vs.\ EI & Best $p_{\text{raw}}$ / $p_{\text{Holm}}$ & All Holm-sig.\ vs.\ EI ($p_{\text{Holm}}<0.05$) \\
\midrule
SF Synth ($n=40$) & 1.1414 & \texttt{F2: T2-PES} (0.6738) & $-0.4676$ & $<0.0001$ / \textbf{0.0002} & \texttt{M0\_fixed} (0.0293); \texttt{D: T2-MES} (0.0074); \texttt{E: T2-JES} (0.0004); \texttt{F2: T2-PES} (0.0002) \\
MF Rotated ($n=30$) & 0.9844 & \texttt{M2+F2} (0.2815) & $-0.7029$ & $<0.0001$ / \textbf{$<0.0001$} & \texttt{M2+D} ($<0.0001$); \texttt{M2+E} ($<0.0001$); \texttt{M2+F2} ($<0.0001$) \\
MF Radial ($n=30$) & 1.0094 & \texttt{M0\_act} (0.6780) & $-0.3314$ & 0.0096 / \textbf{0.0480} & \texttt{M0\_act} (0.0480) \\
MF Aligned ($n=30$) & 1.0949 & \texttt{M2+E} (0.3083) & $-0.7866$ & 0.0003 / \textbf{0.0017} & \texttt{M0\_act} (0.0087); \texttt{M1\_act} (0.0081); \texttt{M2+D} (0.0187); \texttt{M2+E} (0.0017); \texttt{M2+F2} (0.0087) \\
MATR dQVar ($n=20$) & 0.3329 & \texttt{M1\_act} (0.3074) & $-0.0254$ & 0.4203 / 0.8147 & \texttt{M2+E} worse (0.0142) \\
MATR EarlyFade ($n=20$) & 0.3329 & \texttt{M0\_act} (0.3542) & $+0.0213$ & 0.4073 / 0.6279 & \texttt{M1\_act} worse (0.0131); \texttt{M2+D} worse (0.0012) \\
Attia Aligned ($n=15$) & 0.1103 & \texttt{M1\_act} (0.0640) & $-0.0463$ & 0.0348 / 0.1210 & \texttt{M2+E} worse (0.0131) \\
Attia C1-Rev. ($n=15$) & 0.1103 & \texttt{M1\_act} (0.1066) & $-0.0037$ & 0.3621 / 0.3621 & \texttt{M2+D} worse (0.0336) \\
\bottomrule
\end{tabular}
\end{table}

%% file: appendices/app_attia_sim.tex
\section{Derived Semi-Synthetic Four-Stage (Three-Input) Stress Test on the Attia et al. (2020) Landscape}
\label{app:attia}

To stress-test our framework at higher pool cardinality and multi-stage design structure ($N=75$, four-stage fast-charging protocols with three independent model inputs), we construct a \textbf{derived semi-synthetic stress test} on the physics-simulated cycle-life landscape of \citet{attia2020battery} (\emph{Nature} 2020, \texttt{policies\_lifetimes\_sim.csv}).
We explicitly classify this benchmark as a \emph{derived semi-synthetic test}---not an independent raw physical validation---because the $m=0$ early proxy is synthetically generated from the simulated lifetimes and the high-fidelity noise ($\sigma_1 = 0.18$ in log-space, loosely motivated by the 164-cycle total noise/prediction scale noted in \texttt{attia\_sim\_with\_seed.py}) is idealized log-normal.

\paragraph{Unbiased setup (zero EOL peeking).}
From the 224 four-step fast-charging policies $(C_1, C_2, C_3, C_4)$ (where $C_4$ is determined by $(C_1, C_2, C_3)$ via the 10-minute charging constraint; deterministic EOL in $[573, 1208]$ cycles), we draw an \emph{unbiased} $C_1$-stratified random subset of $N=75$ policies without inspecting true EOL values (subset seed \texttt{2026}).
Log-lifetimes are centered at fixed a priori $\log 850$ (zero full-pool median leakage) and inputs $(C_1, C_2, C_3)$ are normalized by fixed design bounds $[3.6, 8.0]$C.
Active cutoffs are $\cC = \{450, 650, 850, 1000\}$ cycles (fixed $750$ cycles), budget $B = 10{,}000$ cycles ($\lambda_0=100, \lambda_{\mathrm{fix}}=50, \lambda_{\mathrm{run}}=1$), over 15 fresh seeds (\texttt{4000--4014}, 420 episodes, 0 failures; zero unused initial short runs for \texttt{M0}) across two synthetic early-proxy regimes: (i)~\texttt{Attia\_SemiSynth\_Aligned} ($\rho \approx 0.86$) and (ii)~\texttt{Attia\_SemiSynth\_C1Reversal} (sign reversal across $C_1 = 5.2$C).

\input{tables/tab_app_attia}

\begin{figure}[ht]
  \centering
  \includegraphics[width=0.96\textwidth]{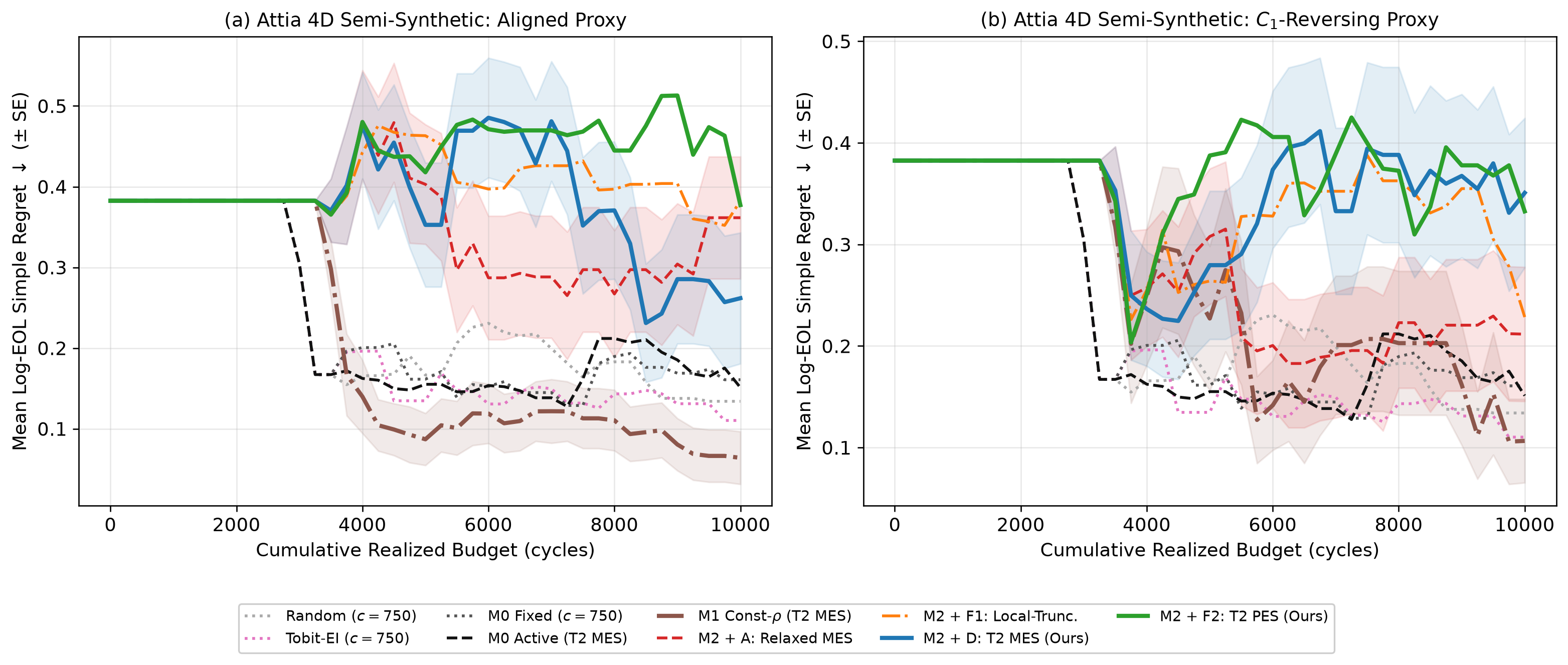}
  \caption{Strictly causal anytime regret ($\pm$ SE bands) on the derived semi-synthetic four-stage (three-input) \citet{attia2020battery} stress test (unbiased $C_1$-stratified $N=75$ subset, $B=10{,}000$ cycles, 15 seeds). Parsimonious \texttt{M1\_active + T2 MES} achieves the lowest regret across both regimes ($86.7\%$ and $53.3\%$ Top-5), while 4-parameter \texttt{M2} gates suffer finite-sample variance.}
  \label{fig:app_attia}
\end{figure}

\paragraph{Key observations.}
Table~\ref{tab:app_attia} and Figure~\ref{fig:app_attia} reinforce both themes of the main paper:
(1)~Even after fixing the mixture-sampling consistency of \texttt{F1}, mismatched entropy approximations exhibit severe probability violations at $N=75$: \texttt{M2+A: Relaxed MES} turns negative on $77.0\%$--$77.1\%$ of cells ($>74{,}000$ monotonicity violations), and \texttt{M2+F1}/\texttt{M2+F1}$_{\text{loc}}$ turn negative on $10.1\%$--$16.9\%$ of cells ($17{,}061$--$21{,}830$ violations), whereas all \texttt{T2} policies maintain $0.0\%$ negatives and $0$ violations.
(2)~Parsimonious \texttt{M1\_active + T2 MES} attains the lowest mean regret across both regimes ($0.0640 \pm 0.0327$, $86.7\%$ Top-5 on \texttt{Aligned}; $0.1066 \pm 0.0412$, $53.3\%$ Top-5 on \texttt{C1Reversal}), though neither difference over fixed-cutoff \texttt{Tobit-EI} ($0.1103$) reaches Holm significance at 15 seeds (Table~\ref{tab:tobit_ei_family}).
(3)~\emph{Quantified negative search return of 4-parameter \texttt{M2} gates}: across both regimes, every \texttt{M2} variant has higher final mean regret than \texttt{Random} ($0.1341$).
Specifically, on the reversing-proxy regime (Figure~\ref{fig:app_attia}b), the regret of \texttt{M2+D} and \texttt{M2+F2} stays between $0.31$ and $0.42$ for most of the second half of the budget---worse than \texttt{Random} at \textbf{100\%} of second-half budget points (and exceeding the $B=0$ initial-design regret of $0.383$ on $28.6\%$ and $47.6\%$ of second-half points; $38.1\%$ and $95.2\%$ on \texttt{Aligned}).
With a misspecified or overparameterized 4-parameter gate under scarce censored long runs, multi-fidelity search can perform worse than no search (in the \texttt{Tobit-EI} family of Table~\ref{tab:tobit_ei_family}, \texttt{M2+E} on \texttt{Aligned} and \texttt{M2+D} on \texttt{C1Reversal} significantly underperform \texttt{Tobit-EI}, $p_{\mathrm{Holm}} \le 0.0336$; within the 13-comparison \texttt{M2+D} family on \texttt{C1Reversal}, \texttt{M2+D} vs.\ \texttt{Tobit-EI} has $p_{\mathrm{raw}}=0.0067, p_{\mathrm{Holm}}=0.087$).

%% file: tables/tab_app_attia.tex
\begin{table}[ht]
\centering
\caption{Derived semi-synthetic 4D stress test on the \citet{attia2020battery} physics landscape (unbiased $C_1$-stratified random subset $N=75$, synthetic early proxy, fixed a priori scale $\log 850$, $B=10{,}000$ cycles, 15 fresh seeds, 0 failures). Mean log-EOL regret $\pm$ SE ($\downarrow$), Top-5 hit rate, total $S/L$, and negative-cell rate / monotonicity violations.}
\label{tab:app_attia}
\scriptsize\setlength{\tabcolsep}{2.8pt}
\begin{tabular}{@{}lrrrrrr@{}}
\toprule
& \multicolumn{3}{c}{\texttt{Attia\_SemiSynth\_Aligned}} & \multicolumn{3}{c}{\texttt{Attia\_SemiSynth\_C1Reversal}} \\
\cmidrule(lr){2-4} \cmidrule(lr){5-7}
Method & Log-Reg.\ $\pm$ SE & Top-5 ($S/L$) & Neg.\% / MV & Log-Reg.\ $\pm$ SE & Top-5 & Neg.\% / MV \\
\midrule
\texttt{Random} ($c=750$) & $0.1341 \pm 0.0327$ & 40.0\% (0.0/12.4) & 0.0\% / 0 & $0.1341 \pm 0.0327$ & 40.0\% & 0.0\% / 0 \\
\texttt{Tobit-EI} ($c=750$) & $0.1103 \pm 0.0235$ & 33.3\% (0.0/12.3) & 0.0\% / 0 & $0.1103 \pm 0.0235$ & 33.3\% & 0.0\% / 0 \\
\texttt{M0\_fixed} ($c=750$) & $0.1608 \pm 0.0240$ & 20.0\% (0.0/12.7) & 0.0\% / 0 & $0.1608 \pm 0.0240$ & 20.0\% & 0.0\% / 0 \\
\texttt{M0\_active} (T2 MES) & $0.1511 \pm 0.0277$ & 26.7\% (0.0/12.8) & 0.0\% / 0 & $0.1511 \pm 0.0277$ & 26.7\% & 0.0\% / 0 \\
\texttt{M1\_active} (T2 MES) & $\mathbf{0.0640 \pm 0.0327}$ & 86.7\% (53.1/6.0) & 0.0\% / 0 & $\mathbf{0.1066 \pm 0.0412}$ & 53.3\% & 0.0\% / 0 \\
\midrule
\texttt{M2+A}: Relaxed MES & $0.3615 \pm 0.0756$ & 33.3\% (68.6/4.0) & \textbf{77.0\% / 77,731} & $0.2117 \pm 0.0661$ & 46.7\% & \textbf{77.1\% / 74,238} \\
\texttt{M2+B}: Self-KL & $0.3615 \pm 0.0756$ & 33.3\% (68.6/4.0) & 0.0\% / 0 & $0.2117 \pm 0.0661$ & 46.7\% & 0.0\% / 0 \\
\texttt{M2+C}: Indep.\ Atom & $0.3615 \pm 0.0756$ & 33.3\% (68.3/4.1) & 0.0\% / 0 & $0.1967 \pm 0.0672$ & 53.3\% & 0.0\% / 0 \\
\textbf{\texttt{M2+D}: T2 MES} & $0.2618 \pm 0.0812$ & 53.3\% (36.3/9.1) & 0.0\% / 0 & $0.3508 \pm 0.0736$ & 26.7\% & 0.0\% / 0 \\
\textbf{\texttt{M2+E}: T2 JES} & $0.4487 \pm 0.0825$ & 26.7\% (39.1/9.0) & 0.0\% / 0 & $0.3388 \pm 0.0848$ & 33.3\% & 0.0\% / 0 \\
\texttt{M2+F1}: Local-Trunc.\ (pair) & $0.3825 \pm 0.0873$ & 40.0\% (51.8/7.1) & \textbf{12.5\% / 17,061} & $0.2285 \pm 0.0748$ & 53.3\% & \textbf{10.1\% / 20,535} \\
\texttt{M2+F1}$_{\text{loc}}$: Local-Trunc.\ ($A$) & $0.3647 \pm 0.0855$ & 40.0\% (49.8/7.5) & \textbf{16.9\% / 18,841} & $0.3311 \pm 0.0821$ & 33.3\% & \textbf{13.1\% / 21,830} \\
\textbf{\texttt{M2+F2}: T2 PES} & $0.3772 \pm 0.0855$ & 40.0\% (40.9/8.7) & 0.0\% / 0 & $0.3326 \pm 0.0825$ & 33.3\% & 0.0\% / 0 \\
\texttt{M2+G}: C-BALD & $0.3435 \pm 0.0788$ & 26.7\% (10.6/13.5) & 0.0\% / 0 & $0.2674 \pm 0.0646$ & 33.3\% & 0.0\% / 0 \\
\bottomrule
\end{tabular}
\end{table}